\documentclass{article} 
\usepackage[T1]{fontenc}
\usepackage{iclr2027_conference,times}

\usepackage{amsmath,amsfonts,bm}

\def\eqref#1{equation~\ref{#1}}

\def\1{\bm{1}}

\def\eps{{\epsilon}}

\DeclareMathAlphabet{\mathsfit}{\encodingdefault}{\sfdefault}{m}{sl}
\SetMathAlphabet{\mathsfit}{bold}{\encodingdefault}{\sfdefault}{bx}{n}

\newcommand{\E}{\mathbb{E}}

\usepackage{amssymb,amsthm,mathtools,mathrsfs}
\usepackage{algorithm}
\usepackage{algpseudocode}
\usepackage{booktabs,longtable,array}
\usepackage{xcolor}
\usepackage{enumitem}
\usepackage{hyperref}
\usepackage{url}
\usepackage{xurl}

\usepackage{float}
\usepackage{wrapfig}
\usepackage{tikz}
\usepackage{algorithm}
\usepackage{algpseudocode}

\newtheorem{theorem}{Theorem}[section]
\newtheorem{lemma}[theorem]{Lemma}

\newtheorem{corollary}[theorem]{Corollary}
\newtheorem{definition}[theorem]{Definition}

\newtheorem{remark}[theorem]{Remark}

\providecommand{\E}{\mathbb E}
\providecommand{\Prb}{\mathbb P}
\providecommand{\1}{\mathbf 1}
\providecommand{\calA}{\mathcal A}
\providecommand{\calE}{\mathcal E}
\providecommand{\calB}{\mathcal B}

\providecommand{\Lap}{\mathrm{Lap}}

\providecommand{\eps}{\varepsilon}
\providecommand{\Alg}{\ensuremath{\mathrm{PrivDaS}}}
\providecommand{\EAP}{\ensuremath{\mathrm{PrivEAP}}}
\providecommand{\BSC}{\ensuremath{\mathrm{PrivBSC}}}
\providecommand{\HTINF}{\ensuremath{\mathrm{HTINF}}}
\providecommand{\SVT}{\ensuremath{\mathrm{AboveThreshold}}}
\providecommand{\BatchRelease}{\ensuremath{\mathrm{BatchRelease}}}
\providecommand{\StageRelease}{\ensuremath{\mathrm{StageRelease}}}

\providecommand{\clip}[1]{[#1]_{0}^{1}}
\providecommand{\View}{\operatorname{View}}
\providecommand{\ConComp}{\operatorname{ConComp}}
\usepackage{multirow}

\title{Best-of-Both-Worlds Bandits under Global Differential Privacy}

\author{%
\normalfont
\begin{tabular}[t]{@{}l@{\hspace{2.6em}}l@{}}
\textbf{Keqin Chen}
    & \textbf{Yulian Wu}\thanks{Corresponding author} \\
Institute of Data Science
    & Department of Mathematics \\
National University of Singapore
    & National University of Singapore \\
\texttt{keqin.chen@u.nus.edu}
    & \texttt{yulian.wu@nus.edu.sg} \\[1.5em]
\textbf{Canzhe Zhao}
    & \textbf{Vincent Y. F. Tan} \\
Department of Mathematics 
    & Department of Mathematics \\
National University of Singapore    & Department of Electrical and Computer Engineering \\
\texttt{canzhezhao@nus.edu.sg}
    & National University of Singapore \\
    & \texttt{vtan@nus.edu.sg}
\end{tabular}%
}

\iclrfinalcopy 

\begin{document}
\maketitle
\begin{abstract}

Best-of-both-worlds bandit algorithms exploit stochastic losses while retaining worst-case guarantees against adversarial losses, without knowing the environment in advance. Achieving this adaptivity under differential privacy requires balancing efficient learning and adversarial robustness within a fixed privacy budget. We introduce Private Detect-and-Switch (PrivDaS), which extends the detect-and-switch approach of Bubeck and Slivkins (COLT 2012) to private bandit learning. PrivDaS combines private successive elimination with tests for consistency with stochastic losses, continues to sample and monitor eliminated arms, and switches to a private adversarial algorithm when a test fails. Our construction controls the privacy cost across elimination, monitoring, and switching. For $K$ arms over $T$ rounds, PrivDaS satisfies pure global $\epsilon$-differential privacy and has expected regret
\[
O\bigg((\log^2 T)\sqrt{\frac{KT}{\epsilon}}+\frac{1}{\epsilon}\bigg)
\quad\text{and}\quad
O\bigg(
\sum_{i:\Delta_i>0}
\frac{(\log T)\bigl(1+\log(1/\Delta_i)\bigr)}
{\min\{\Delta_i,\epsilon\}}
\bigg)
\]
against oblivious adversaries and in stochastic environments, respectively, where $\epsilon$ is the privacy parameter and $\Delta_i$ is the suboptimality gap of arm $i$. These bounds recover, up to  additional logarithmic factors in the inverse gaps and the horizon, the gap-dependent stochastic guarantee of Azize and Basu (NeurIPS 2022) and the adversarial guarantee of Asi, Raman, and Talwar (ICML 2025), previously obtained by algorithms designed separately for the two environments. To our knowledge, PrivDaS is the first bandit algorithm to achieve best-of-both-worlds regret guarantees under global differential privacy.

\end{abstract}
\section{Introduction}\label{sec:introduction}
Multi-armed bandits model sequential decisions made with limited feedback:
at each round, a learner selects an arm and observes only the loss of that
arm. This restriction creates a tradeoff between gathering information and
choosing actions that appear favorable. Whereas pure exploration focuses on
identifying a desirable arm, regret minimization evaluates the cumulative
cost of decisions made throughout the learning process
\citep{lattimore2020}. The attainable regret depends on the assumptions imposed on the losses.
Under stationary stochastic losses, repeated observations allow a learner to
identify suboptimal arms and obtain logarithmic, gap-dependent regret.
Against an oblivious adversary, these statistical regularities are absent,
and the learner instead seeks a worst-case guarantee relative to the best
fixed arm in hindsight. Best-of-both-worlds algorithms provide both types of
guarantee without knowing which environment generates the observations
\citep{bubeck2012,seldin2014,zimmert2021,orabona2019modern}. This adaptivity is relevant when
stationarity is a useful working assumption but cannot be guaranteed.

Privacy introduces a further constraint. Although a learner does not
explicitly publish its observations, its subsequent actions depend on them
and can reveal information about individual losses. Differential privacy
limits this dependence by requiring similar distributions of observable
outputs on neighboring inputs \citep{dwork2006,dwork2014}. We study pure
global differential privacy: raw observations are available within a trusted
agent, while the entire action sequence must protect the loss vector of
any single round. This model permits aggregation before release and differs
from local privacy, in which observations are privatized before reaching the
learner.

Private algorithms tailored to stochastic and adversarial bandits achieve
substantially different regret guarantees. For bounded stochastic losses,
\citet{azize2022} obtain a regret upper bound of order
$O(\sum_{i:\Delta_i>0}\frac{\log T}{\min\{\Delta_i,\epsilon\}})$.
For oblivious adversarial losses, \citet{asi2025} give a private batching
construction with an upper bound of order
$O(\sqrt{\frac{KT}{\epsilon}}+\frac{1}{\epsilon})$ in the regime $\frac{1}{T} \leq \epsilon \leq 1$.
Private best-of-both-worlds learning has also been studied through \textbf{local}
privatization and heavy-tailed bandit methods \citep{zheng2020,cheng2024}.
These developments motivate the following question: can a single \textbf{globally}
private learner retain the favorable guarantees of algorithms designed
separately for stochastic and adversarial environments?

We address this   with Private Detect-and-Switch (\Alg).
The learner begins with a private elimination procedure and monitors whether
the observations remain compatible with stochastic behavior. Active arms
are checked using private estimates and cumulative-loss certificates.
Eliminated arms still retain positive sampling probability and are monitored by
private tests for revival relative to a   reference. A failed
active-arm certificate or sufficiently many eliminated-arm alarms triggers
an irreversible switch to a private adversarial learner. The construction
builds on the detect-and-switch approach \citep{bubeck2012} and the private
adversarial conversion of \citet{asi2025}.

Two issues make this construction nontrivial. First, stage releases,
monitoring queries, and the switching time all depend on previous private
outputs. The privacy analysis must therefore cover their interleaving and the
resulting adaptive action sequence. Second, eliminating an arm cannot justify
discarding it permanently: an oblivious loss sequence can make an arm improve
after an initially unfavorable period. Monitoring every eliminated arm too
aggressively would, however, destroy the desired stochastic regret. Our
construction uses aggregate releases and monitoring
phases that trade sampling effort against evidence of improvement.

\paragraph{Contributions.} To the best of our knowledge, we initiate the study of best-of-both-worlds
bandits under global differential privacy.
We propose \Alg, which adapts the detect-and-switch framework
\citep{bubeck2012, auer2016} through private successive elimination,
stochasticity certificates, continued monitoring of eliminated arms,
and a private adversarial fallback.
We prove that its regret bounds recover, up to additional logarithmic
factors, the best-known guarantees of private algorithms tailored to
stochastic or adversarial environments.
Experiments comparing \Alg\ with \textsc{AdaP-UCB}
\citep{azize2022} and \textsc{PrivateConversion} \citep{asi2025},
respectively, further demonstrate its ability to adapt to the unknown
environment while remaining competitive with algorithms designed
for each regime.

\section{Related Work}\label{sec:related_work}

\paragraph{Best-of-both-worlds bandits.}
The best-of-both-worlds objective asks a single policy to adapt to stochastic losses while retaining a worst-case adversarial guarantee. \citet{bubeck2012} introduced a detect-and-switch approach, and \citet{auer2016} refined it to obtain a stochastic pseudo-regret bound depending on the individual suboptimality gaps. A complementary approach establishes stochastic adaptivity directly for an adversarial algorithm. In particular, Tsallis-INF achieves adversarial expected regret of order $O(\sqrt{KT})$ and stochastic pseudo-regret of order $O(\sum_{i:\Delta_i>0}\frac{\log T}{\Delta_{i}})$ when the optimal arm is unique \citep{zimmert2021}. Our construction follows the detect-and-switch approach: elimination is accompanied by continued monitoring, and failed certificates trigger an adversarial fallback. Privacy requires both the estimates and these adaptive decisions to be analyzed jointly.

\newpage
\paragraph{Differential privacy and interactive composition.}
Differential privacy controls how much an output distribution changes when one input record is replaced \citep{dwork2006,dwork2014}. In bandits, the protected input and observable output must be specified explicitly; local and global privacy impose different restrictions on the learner's access to feedback \citep{basu2019,azize2025}. Our analysis uses the Laplace mechanism, online AboveThreshold, and post-processing. Since private audits remain active while the controller interacts with other mechanisms, their composition is concurrent, which means we may interleave our interaction with multiple mechanisms, instead of following a sequential order. \citet{vadhanwang2021} establish composition guarantees for interleaved interactive mechanisms, including the pure-DP case used here. Subsequent work extends interactive composition to further privacy notions and adaptive privacy parameters \citep{lyu2022,haney2023}. The additional task in our analysis is to account for the limited set of mechanisms that can access any changed record.

\paragraph{Private stochastic and adversarial bandits.}
For stochastic bandits, private stopping and elimination provide gap-dependent regret guarantees \citep{sajed2019}. \citet{azize2022} develop private index policies using arm-dependent episodes and obtain the bounded-loss benchmark $O(\sum_{i:\Delta_i>0}\frac{\log T}{\min\{\Delta_{i},\epsilon\}})$. \citet{azize2025} sharpen the instance-dependent characterization and obtain asymptotically optimal guarantees for Bernoulli bandits. For oblivious adversarial bandits, \citet{asi2025} privatize batch averages and combine them with a learner that tolerates unbounded noisy feedback, obtaining $O(\sqrt{\frac{KT}{\epsilon}}+\frac{1}{\epsilon})$ for $\epsilon\in[\frac{1}{T},1]$. 

\paragraph{Private best-of-both-worlds guarantees.}
There are existing works on private best-of-both-worlds bandits under \textbf{local} differential privacy (LDP). \citet{zheng2020} give a reduction yielding simultaneous stochastic and adversarial guarantees under approximate LDP, and \citet{cheng2024} obtain pure-LDP guarantees with high probability through a heavy-tailed detect-and-switch construction. These results protect each feedback value before the learner receives it. Our work instead permits raw observations inside trusted mechanisms and protects the released output transcript under pure global DP. This distinction enables aggregation before noise addition and changes the attainable dependence on $\epsilon$. The contribution is therefore the global-DP construction and its simultaneous regret guarantees; the broader private best-of-both-worlds objective and detect-and-switch methodology have precedents. Appendix~\ref{apx:extended_related_works} provides further comparisons.

\section{Problem setting}\label{sec:problem_setting}
Let $K\ge2$ be the number of arms, let $T\ge K$ be a known horizon, and
write $[K]=\{1,\ldots,K\}$. At round $t\in[T]$, a policy
$\pi$ selects $I_t\in[K]$ using its internal randomness and past bandit
feedback, incurs loss $\ell_{t,I_t}\in[0,1]$, and observes only this
selected loss. The policy is \textbf{not} informed whether the environment is
stochastic or adversarial.

\paragraph{Stochastic environment.}
A stochastic instance is a collection
$\nu=(P_1,\ldots,P_K)$ of distributions on $[0,1]$. Conditional on
choosing arm $i$, the learner observes a fresh independent sample from
$P_i$. Write $\mu_i=\E_{X\sim P_i}[X]$,
$\mu_\star=\min_{i\in[K]}\mu_i$, and
$\Delta_i=\mu_i-\mu_\star$. We assume a unique
optimal arm. Let $N_i^{\rm pull}(T)=\sum_{t=1}^T\1\{I_t=i\}$.
The expected stochastic pseudo-regret is
\begin{equation}\label{eq:main-sto-regret}
R_T^{\rm sto}(\pi,\nu)
=\E_{\pi,\nu}\!\left[\sum_{t=1}^T\Delta_{I_t}\right]
=\sum_{i:\Delta_i>0}\Delta_i\E_{\pi,\nu}[N_i^{\rm pull}(T)].
\end{equation}
The expectation is taken with respect to both the policy's randomness and the sampled losses.

\paragraph{Oblivious adversarial environment.}
The environment fixes a table
$L=(\ell_1,\ldots,\ell_T)\in[0,1]^{T\times K}$ before the
interaction begins. For a   table, regret relative to the best arm in
hindsight is
\begin{equation}\label{eq:main-adv-regret}
R_T(\pi;L)
 =\E_{\pi,L} \left[\sum_{t=1}^T\ell_{t,I_t}\right]
-\min_{i\in[K]}\sum_{t=1}^T\ell_{t,i},\qquad
R_T^{\rm adv}(\pi) =\sup_L R_T(\pi;L).
\end{equation}
Here the expectation is over the learner's randomness.

}%
\begingroup
\providecommand{\PrivDaSLink}[2]{#2}%
\definecolor{pdInk}{HTML}{162D41}%
\definecolor{pdBlue}{HTML}{14659F}%
\definecolor{pdOrange}{HTML}{AD500B}%
\definecolor{pdAmber}{HTML}{D97716}%
\definecolor{pdSea}{HTML}{077563}%
\definecolor{pdRed}{HTML}{B12F3A}%
\definecolor{pdPlum}{HTML}{594187}%
\definecolor{pdLine}{HTML}{AFBFC9}%
\definecolor{pdGray}{HTML}{516272}%
\definecolor{pdPale}{HTML}{EAF0F4}%
\definecolor{pdLav}{HTML}{F1EEF8}%
\def\pdFace{\fontfamily{phv}\fontsize{9.6}{11}\selectfont}%
\def\pdBold{\pdFace\bfseries}%
\def\pdMark#1#2#3{\fill[#3] (#1,#2) circle (1.55bp);}%
\def\pdPass#1#2{%
 \draw[line width=1.15bp,pdSea] (#1-2.8,#2-.1) -- (#1-.6,#2+2.1) -- (#1+3.15,#2-2.45);}%
\def\pdFail#1#2{%
 \draw[line width=1.2bp,pdRed] (#1-2.45,#2-2.45) -- (#1+2.45,#2+2.45)
  (#1-2.45,#2+2.45) -- (#1+2.45,#2-2.45);}%
\def\pdLock#1#2#3{%
 \begin{scope}[shift={(#1,#2)}]
  \draw[#3,line width=.85bp] (-2,0)--(-2,-2) arc[start angle=180,end angle=0,
      x radius=2bp,y radius=2bp] --(2,0);
  \fill[#3,rounded corners=.65bp] (-3.15,-.8) rectangle (3.15,3.9);
  \fill[white] (0,1.4) circle (.65bp);
 \end{scope}}%
\begin{tikzpicture}[x=1bp,y=-1bp,line join=round,line cap=round,
  every node/.style={inner sep=0pt,outer sep=0pt,font=\pdFace,text=pdInk},
  pdtitle/.style={font=\pdBold},pdleft/.style={anchor=west},
  pdsep/.style={draw=pdLine,line width=.5bp},
  pdtest/.style={line width=.68bp,dash pattern=on 2bp off 1.7bp}]
\path[use as bounding box] (0,0) rectangle (396,208);
\pdLock{4.2}{7.4}{pdBlue}
\node[pdleft,pdtitle,text=pdBlue] at (12,7.5)
 {\PrivDaSLink{algorithm.2}{BatchRelease}};
\node[pdleft] at (85,7.5) {$b$ pulls of one arm};
\draw[pdGray,->,line width=.75bp] (166,7.4)--(181,7.4);
\node at (213,7.5) {Total loss $X_r$};
\draw[pdGray,->,line width=.75bp] (245,7.4)--(260,7.4);
\node at (328,7.5) {$Y_r^{\mathrm A}=X_r/b+\mathrm{Lap}\!\left(1/(b\epsilon_{\mathrm A})\right)$};
\def\pdFirst{44}
\def\pdStep{5.5}
\def\pdSwitch{330}
\fill[pdBlue!9] (0,19) rectangle (\pdSwitch,34);
\fill[pdLav] (\pdSwitch,19) rectangle (396,89);
\fill[pdPlum!14] (\pdSwitch,19) rectangle (396,34);
\node[pdtitle,text=pdBlue] at (165,26.6) {Stochastic mode};
\node[pdtitle,text=pdPlum] at (363,26.6) {Adversarial};
\node at (82.5,43) {Both active};
\node at (162.25,43) {Audit phase 1};
\node at (242,43) {Audit phase 2};
\node at (305.25,43) {Audits};
\node[text=pdPlum] at (363,43) {$r>\kappa_{\mathrm{sw}}$};
\node[pdtitle,pdleft,text=pdBlue] at (1,55) {Arm 1};
\node[pdtitle,pdleft,text=pdOrange] at (1,67) {Arm 2};
\node[pdtitle,pdleft] at (1,80.2) {\PrivDaSLink{algorithm.5}{PrivBSC}};
\foreach \arm [count=\n from 0] in {
 1,2,1,1,2,2,1,2,1,2,2,1,1,2,%
 2,1,1,2,1,1,2,1,1,2,1,1,1,2,1,%
 1,1,1,2,1,1,1,1,1,2,1,1,1,2,%
 1,1,2,1,1,2,1,2,1,%
 1,2,1,2,2,1,2,1,1,2,2,1}{
  \pgfmathsetmacro{\xx}{\pdFirst+(\n+.5)*\pdStep}
  \ifnum\arm=1 \def\firstcol{pdBlue}\def\secondcol{pdPale}%
  \else \def\firstcol{pdPale}\def\secondcol{pdAmber}\fi
  \fill[\firstcol,rounded corners=.48bp] (\xx-2.25,50.5) rectangle (\xx+2.25,59.5);
  \fill[\secondcol,rounded corners=.48bp] (\xx-2.25,62.5) rectangle (\xx+2.25,71.5);
    \ifnum\n<51
    \draw[pdSea,line width=.76bp] (\xx-1.65,80.1)--(\xx-.4,81.5)--(\xx+1.68,78.9);
  \fi
}
\pdFail{326.8}{80.2}
\foreach \xx/\cc in {121/pdOrange,203.5/pdSea,280.5/pdRed,330/pdPlum}{
  \draw[\cc,line width=.58bp,dash pattern=on 2bp off 1.6bp] (\xx,35)--(\xx,87.7);
}
\draw[->,pdGray,line width=.6bp] (44,88.5)--(394,88.5);
\foreach \xx/\cc in {121/pdOrange,203.5/pdSea,280.5/pdRed,330/pdPlum}
 \fill[\cc] (\xx,88.5) circle (2.05bp);
\node[pdleft,text=pdGray] at (1,96.6) {Batch $r$};
\node[pdtitle,text=pdOrange] at (121,96.6) {Eliminate arm 2};
\node[pdtitle,text=pdSea] at (203.5,96.6) {Clean};
\node[pdtitle,text=pdRed] at (280.5,96.6) {Fire};
\node[pdtitle,text=pdPlum] at (330,96.6) {Switch};
\draw[pdsep] (0,106)--(396,106);
\draw[pdsep] (111,111)--(111,184) (280,111)--(280,184);
\node[pdtitle] at (54,116) {\PrivDaSLink{algorithm.4}{ActiveUpdate}};
\pdLock{18}{130}{pdBlue}
\node[pdtitle,text=pdBlue] at (60,130)
 {\PrivDaSLink{algorithm.3}{StageRelease}};
\node at (54,143) {$q_m$ batches per arm};
\foreach \x/\y/\i/\cc in {27/166/1/pdBlue,81/166/2/pdOrange}{
   \draw[\cc,line width=1bp] (\x-19,\y)--(\x+19,\y)
         (\x-19,\y-3)--(\x-19,\y+3) (\x+19,\y-3)--(\x+19,\y+3);
   \fill[\cc] (\x,\y) circle (2bp);
   \node[text=\cc] at (\x,\y-10) {$\hat\mu_{\i,m}$};
}
\node at (54,179) {$\mathrm{lcb}_2>u_m^{\mathrm{elim}}+2d_m$};
\node[pdtitle] at (195.5,116) {\PrivDaSLink{algorithm.6}{PrivEAP}: \PrivDaSLink{algorithm.6}{AboveThreshold}};
\pdLock{124.5}{115.8}{pdBlue}
\node[pdtitle,text=pdSea] at (154.75,130) {Clean};
\node[pdtitle,text=pdRed] at (236.25,130) {Fire};
\fill[pdSea!7] (118,138) rectangle (191.5,160);
\fill[pdRed!6] (199.5,138) rectangle (273,160);
\draw[pdtest,pdSea] (121,146)--(189,146);
\draw[pdtest,pdRed] (202,146)--(270,146);
\draw[line width=1.05bp,pdSea] (124,155)--(139,152)--(155,155)--(170,153)--(186,155);
\foreach \x/\y in {124/155,139/152,155/155,170/153,186/155}
 \pdMark{\x}{\y}{pdSea}
\draw[line width=1.05bp,pdRed] (205,155)--(236,150)--(267,141);
\foreach \x/\y in {205/155,236/150,267/141}
 \pdMark{\x}{\y}{pdRed}
\draw[pdRed,line width=.8bp] (267,141) circle (3bp);
\node[text=pdSea] at (154.75,167.5) {$p_0\to p_0/2$};
\node[text=pdSea] at (154.75,179.5) {$N_0\to 2N_0$};
\node[text=pdRed] at (236.25,167.5) {$p_0/2\to p_0$};
\node[text=pdRed] at (236.25,179.5) {$2N_0\to N_0$};
\node[pdtitle] at (338,116) {\PrivDaSLink{algorithm.5}{PrivBSC}};
\pdPass{294}{130}
\pdPass{294}{143}
\pdFail{294}{156}
\node[pdleft] at (304,130) {Coherence};
\node[pdleft] at (304,143) {Comparator};
\node[pdleft,pdtitle,text=pdRed] at (304,156) {Cumulative loss};
\draw[pdtest,pdRed] (303,171)--(391,171);
\node[text=pdRed] at (294,171) {$\Gamma_r$};
\draw[pdRed,line width=1bp] (304,181)--(320,179)--(337,181)--(354,176)--(371,174)--(389,165);
\foreach \x/\y in {304/181,320/179,337/181,354/176,371/174,389/165}
 \pdMark{\x}{\y}{pdRed}
\fill[pdLav] (0,190) rectangle (396,208);
\node[pdleft,pdtitle,text=pdPlum] at (5,199) {Switch:};
\node[pdleft] at (45,199) {PrivBSC fails or arm 2 accumulates $E_0$ fires};
\draw[pdPlum,->,line width=.9bp] (242,199)--(268,199);
\pdLock{281}{199}{pdPlum}
\node[pdtitle,text=pdPlum] at (341,199)
 {\PrivDaSLink{cite.asi2025}{PrivateConversion}};
\end{tikzpicture}
\endgroup%
\PrivDaSSelect{%
  \caption{Two-arm example of $\mathrm{PrivDaS}$ with arm~1 optimal. Each colored block represents $b$ pulls of one arm; locks mark private mechanisms. After elimination, arm~2 is still audited. A clean phase halves the audit probability and doubles the scheduled phase length. The next phase fires, reversing both changes. A later failure of the cumulative-loss test triggers the switch.}
  \label{fig:demo}
  \end{figure}
}{%

\paragraph{Pure global differential privacy.}
The definition of differential privacy is imposed on every deterministic loss table,
independently of the stochastic or adversarial assumptions used in the
  analysis.
\begin{definition}[Neighboring loss tables]\label{def:main-neighbors}
Two tables $L,L'\in[0,1]^{T\times K}$ are neighboring, denoted as
$L\sim L'$, if there exists $t_\star\in[T]$ such that
$\ell_t=\ell_t'$ for every $t\ne t_\star$. 
\end{definition}
For a policy $\pi$ and table $L$, let $\mathbb M_{\pi,L}$ be the
probability measure on action sequences $I_{1:T}\in[K]^T$ induced by the interaction between the learner $\pi$ and the environment with loss table $L$.
\begin{definition}[Pure global differential privacy, \cite{dwork2014}]\label{def:main-dp}
A policy $\pi$ is pure $\eps$-globally differentially private if, for
every pair $L\sim L'$ and every $E\subseteq[K]^T$,
\begin{equation}\label{eq:main-dp}
\mathbb M_{\pi,L}(E)\le e^\eps\mathbb M_{\pi,L'}(E).
\end{equation}
\end{definition}

\section{Methodology}\label{sec:methodology}
We introduce Private Detect-and-Switch (\Alg), which initially
uses a stochastic learning strategy and switches irreversibly to a private
adversarial learner when a certificate fails. We state a sketch of \Alg \ in Algorithm~\ref{alg:main} and the exact pseudocode in Algorithm \ref{alg:main-full}. Appendix~\ref{sec:algorithm} specifies all
subroutines and constants.

\paragraph{Batches and private feedback.}
Instead of making arm-pull decisions at each round, we divide the entire horizon of $T$ rounds into batches of size $b=\lceil\frac{2}{\min\{\epsilon, 1\}}\rceil$. We let $H=\lfloor \frac{T}{b} \rfloor$ denote the number of batches.
For each complete batch $B_r=\{(r-1)b+1,\ldots,rb\}$, the learner
selects one arm $J_r$ and plays it throughout the batch. Let
$X_r=\sum_{t\in B_r}\ell_{t,J_r}$. Let $\epsilon_{A}=\epsilon_{S}=\frac{1}{2}\min\{\epsilon,1\}$. Every complete batch produces the private release
$Y_r^A=\frac{X_{r}}{b}+\Lap(\frac{1}{b\epsilon_{A}})$.
This stream, formally described in Algorithm~\ref{alg:batchrelease}, supports the stochasticity certificates before switching and
the adversarial learner afterward. 
A second private channel (Algorithms~\ref{alg:stagerelease} and~\ref{alg:eap}) supplies active-stage aggregates and eliminated-arm
monitoring responses during stochastic mode. For a completed active stage
with batch-index set $C$, it releases
$Y_C^S=\sum_{r\in C}X_r+\Lap(\frac{1}{\epsilon_{S}})$,
which is used to compute empirical means and perform elimination of arms that are deemed sub-optimal.
By adding Laplace noises to batch aggregates instead of to each individual observation, we reduce the frequency as well as scale of Laplace noise injection.

\paragraph{Private elimination.}
At batch $r$, the learner maintains active arms $\calA$ and eliminated arms
$\calB=[K]\setminus\calA$. At stage $m\ge0$, the target confidence
scale is $d_m=2^{-m}$ and the stage quota is
$q_m=\nobreak\left\lceil288\left(\frac{L_H}{bd_m^2}
+\frac{L_H}{b\eps_S d_m}\right)\right\rceil\vee1$,
where $L_{H}=\log(\frac{18KT^{2}}{\beta})$ and $\beta=\frac{1}{T}$ (in our analysis, it suffices that $\beta=O(\frac{1}{T})$).
When every active arm has collected at least
$q_m$ batches in stage $m$, we declare that it is complete, and the learner forms a private empirical mean from the
first $q_m$ batches of each arm. For $n$ observations, we define
the confidence radius as
$\rho(n)=\sqrt{\frac{L_{H}}{n}}+\frac{L_{H}}{\epsilon_{S}n}$.
At completion of stage $m$, we compute its confidence bounds
$\mathrm{lcb}_{i}=[\hat{\mu}_{i,m}-\rho(bq_{m})]^{1}_{0}, \quad \mathrm{ucb}_{i}=[\hat{\mu}_{i,m}+\rho(bq_{m})]^{1}_{0}$.
Write
$u_m^{\rm elim}=\min_{j\in\calA}\operatorname{ucb}_j$.
An arm is eliminated if
$\operatorname{lcb}_i>u_m^{\rm elim}+2d_m$, indicating sub-optimality. A non-increasing benchmark $u_r$ takes the minimum of the current pull-based upper
bounds, importance-weighted upper bounds, and the previous benchmark
(see (\ref{eq:running-benchmark})). If arm $i$ is eliminated at batch $\tau_{i}$, the algorithm
stores $\widetilde\ell_i^{\rm ref}=\mathrm{lcb}_{i}$ and
$\widetilde\Delta_i=\frac{1}{2}(\operatorname{lcb}_i-u_m^{\rm elim})$. These parameters are used to instantiate eliminated arm processing for arm $i$ subsequently. The pseudocode for updating private statistics and performing eliminations is stated as Algorithm~\ref{alg:activeupdate}.

\paragraph{Basic stochasticity certificates.}
The private stochasticity check, with pseudocode stated as Algorithm~\ref{alg:bsc}, compares pull-based estimates
with importance-weighted estimates for an arm $i\in\calA$:
\[
\widehat L^A_{r,i}
=\sum_{s\le r}\frac{\1\{J_s=i\}Y_s^A}{p_{s,i}},
\qquad
\widehat\nu^A_{r,i}=\frac{\widehat L^A_{r,i}}{r},
\qquad
\widehat G_r=\sum_{s\le r}Y_s^A.
\]
\algrenewcommand{\algorithmicindent}{0.8em}

\begin{wrapfigure}[26]{r}{0.48\columnwidth}
  \begin{minipage}{\linewidth}
    \setlength{\intextsep}{0pt} 
    \begin{algorithm}[H]
          \small 
      \caption{\Alg: Algorithm sketch}
      \label{alg:main}
      \begin{algorithmic}[1]
\Require $K\ge2$, $T\ge K$, $\eps>0$.
\State Initialize parameters as in Appendix~\ref{apx:calibration}.
\For{$r=1,\ldots,H$}
  \If{the algorithm is in adversarial mode}
    \State Run \textsc{PrivateConversion}
      (Alg.~1 of \citet{asi2025}).
  \Else
    \State Draw $J_r \sim p_r$ defined in
      (\ref{eq:sampling-simple}).
    \State Play $J_r$ throughout $B_r$ and compute $Y_r^A$.
    \For{$i\in\mathcal{A}$}
      \State Update $\widehat L^A_{r,i},\widehat\nu^A_{r,i},\widehat G_r$.
    \EndFor
    \For{$i\in\mathcal{B}$}
      \State Run \EAP{($i,r,J_r$)}
        (Algorithm~\ref{alg:eap}).
    \EndFor
    \If{an \EAP{} fire counter reaches $E_0$}
      \State Switch to adversarial mode.
    \Else
      \State Run $\mathrm{ActiveUpdate}(r)$
        (Algorithm~\ref{alg:activeupdate}).
      \State Run $\BSC(r)$
        (Algorithm~\ref{alg:bsc}).
      \If{$\BSC(r)=\mathsf{fail}$}
        \State Switch to adversarial mode.
      \EndIf
    \EndIf
  \EndIf
\EndFor
\State Play arm $1$ on any remaining rounds.
 \end{algorithmic}
    \end{algorithm}
  \end{minipage}
\end{wrapfigure}
Here $p_{s,i}$ denotes the probability of selecting arm $i$ in batch $s$.
For an active arm, the importance-weighted increments estimate its
batch losses in conditional expectation. The associated confidence width
is $w_A(r)=16(\sqrt{\frac{KL_{H}}{r}}+\frac{KL_{H}}{r})$.
The check has three components. The coherence test (Algorithm~\ref{alg:bsc}) requires
$\widehat\nu^A_{r,i}$ to lie within the active arm's confidence
interval expanded by $2w_A(r)$. The active-comparator test (Algorithm~\ref{alg:bsc}) requires
$ru_r-\widehat L^A_{r,i}\le5rw_A(r)$ for every active arm.
Finally, the cumulative-loss test (Algorithm~\ref{alg:bsc}) requires
$\widehat G_r-ru_r\le\Gamma_r$, where $\Gamma_r$ is defined in
Appendix~\ref{sec:algorithm}. A failure of any
test provides evidence of adversarial behavior of active arms and triggers the adversarial mode. In a stochastic instance, the probability of failure is small as shown in Lemma~\ref{lem:bsc-stochastic-safety}.

\paragraph{Monitoring eliminated arms.}
An arm that appears suboptimal early in an oblivious loss sequence can later
become favorable. Therefore, even after an arm is eliminated during stochastic mode, we still assign positive sampling probability to it. Subsequent samples of an eliminated arm are used by private eliminated-arm processing (Algorithm~\ref{alg:eap}) to check for potential revivals. For an arm that is just eliminated, we initialize its sampling probability as
$p_{i}=p_i^{\rm init}
=\min\left\{\frac12,\frac1{4K}+\frac{n_i^{\rm elim}}{4H}\right\}$,
where $n_i^{\rm elim}$ is the total number of batches allocated to it before
elimination. The sum of these probabilities is at most $1/2$, so the eliminated arms will never dominate the sampling procedure.
Monitoring takes place in phases with sampling probability $p_i$ and
scheduled duration $N_i$, initialized as $N_i^{\rm init}=\lceil \frac{M_i}{p_i^{\rm init}}\rceil$.
The expected number of audited batches is
$M_i=\left\lceil2048\left(
\frac1{b\widetilde\Delta_i^2}
+\frac{1+\log(512/\widetilde\Delta_i)}{b\epsilon_S\widetilde\Delta_i}
+\frac1{\widetilde\Delta_i}
\right)\right\rceil\vee1$.

Within a phase, the learner accumulates
$\widetilde\ell_i^{\rm ref}-\frac{X_{r}}{b}$ whenever arm $i$ is sampled.
At prescribed checkpoints, we apply
the \SVT{} mechanism to test this cumulative residual against
$\theta_{i,\ell}=\frac{1}{4}p_i\widetilde\Delta_iN_i$, a threshold computed by parameters used to initialize the phase.
The mechanism has sensitivity $1/b$ and privacy budget $\eps_S$, and by \citet{dwork2014} is $\epsilon_{S}$-DP.
A positive response, or reaching a public cap on the number of audits,
ends the phase with a \emph{fire}. A phase that reaches its scheduled
duration without a fire is \emph{clean}. After a clean phase, $p_i$ is
halved and $N_i$ is doubled. After a fire, we start a new phase where $p_i$ doubles up to its initial
value and $N_i$ halves down to its initial value. Intuitively, this process keeps comparing bandit feedback of an arm after elimination with a private reference frozen at elimination. A phase fire suggests that the arm is incurring loss that is too low as compared to when it is active, providing evidence of revival, while a clean phase indicates consistent performance before and after elimination. Thus, we increase monitoring upon a phase fire, while clean phases progressively reduce monitoring. A counter records fires for each arm; reaching a threshold
$E_0=\Theta(\log T)$ triggers the adversarial mode. By our design, in a stochastic instance, the probability of any single phase fire occurrence is no larger than $\frac{1}{256}$, proven in Lemma~\ref{lem:eap-stochastic-fire}, and Lemma~\ref{lem:eap-counter-safety} establishes that the probability of a single arm accumulating $\Theta(\log T)$ phase fires is small. Together with the guarantee of low failure probability for basic stochasticity certificates in stochastic environments, this makes the probability of the learner falsely switching to adversarial mode small.

\paragraph{Sampling and adversarial mode.}
During stochastic mode, eliminated arms receive their current audit
probabilities and the remaining probability is divided equally among
active arms:
\[
p_{r,i}=
\begin{cases}
p_i, & i\in\calB,\\
(1-\sum_{j\in\calB}p_j)/|\calA|, & i\in\calA.
\end{cases}
\] See (\ref{eq:sampling-simple}).
The total eliminated-arm probability remains at most $1/2$, so an active
arm always has probability at least $1/(2K)$.
Upon switching, the algorithm erases unfinished stochastic records and
starts \textsc{PrivateConversion}
\citep{huang2022,asi2025}. The adversarial learner is initialized with privacy
budget $\eps_A$ and batch length $b$. The final incomplete batch plays an arbitrarily fixed arm and contributes less
than $b$ regret.

\begin{theorem}[Privacy of \Alg]\label{main:privacy}
For every $K\ge2$, $T\ge K$, and $\eps>0$, \Alg{} satisfies pure
$\eps$-global
differential privacy, under Definition~\ref{def:main-dp}.
\end{theorem}

The proof of Theorem \ref{main:privacy} is deferred to Appendix~\ref{sec:privacy-analysis}. Figure~\ref{fig:demo} illustrates how \Alg{} monitors an eliminated arm and switches to adversarial mode on a two-arm instance.

\section{Main results}\label{sec:main_results}
\Alg{} achieves both bounds below without knowing whether the environment is stochastic or adversarial. We give the proofs in Appendix~\ref{sec:regret-proofs}.

\begin{theorem}[Best-of-both-worlds regret]\label{main:regret}
For every oblivious loss table $L\in[0,1]^{T\times K}$, $\Alg$ satisfies
\begin{equation}\label{eq:main-adv-bound} 
R_T^{\rm adv}(\Alg)
\le O\!\left((\log^{2}T)\sqrt{\frac{KT}{\eps}}+\frac1{\eps}\right).
\end{equation}
For every stochastic instance $\nu$ with a unique optimal arm, $\Alg$ satisfies
\begin{equation}\label{eq:main-sto-min-bound}
R_T^{\rm sto}(\Alg,\nu)
\le O\!\left(
(\log T)\sum_{i:\Delta_i>0}
\frac{1+\log(1/\Delta_i)}{\min\{\Delta_i,\eps\}}
\right).
\end{equation}
\end{theorem}

For $0<\eps\le1$, the adversarial guarantee matches the
$O(\sqrt{KT/\epsilon}+1/{\epsilon})$ upper bound of
\citet{asi2025}, with an additional $O(\log^2 T)$ factor on the square-root
term. In the stochastic setting, \Alg \ retains the
$(\log T)/\Delta_i$ non-private contribution and incurs a privacy term
$(\log T)(1+\log(1/\Delta_i))/\eps$ per suboptimal arm. Relative to
\citet{azize2022}, the additional logarithmic dependence is in the gap,
rather than an additional polynomial dependence on $T$ or $1/\eps$.

\subsection{Proof sketches}
Appendix~\ref{apx:regret} supplies the   concentration, monitoring,
and regret arguments. In Appendix~\ref{subsec:good_events}, we define several good events and subsequently argue that they occur with probability $1-\beta$, where $\beta$ denotes the probability of failure and can be chosen by us. Since we incur at most regret $T$ over $T$ rounds by assumption of $[0,1]$-bounded loss, by choosing  $\beta=\frac{1}{T}$, we can absorb the regret incurred upon failure of good events, and condition on the occurrence of the good events.

\paragraph{Stochastic regret.}
The stochastic core event controls private active-stage estimates,
calendar-time estimates, realized losses, and adaptive batch counts.
On this event, Lemma~\ref{lem:elim-calibration} shows that the optimal arm remains active and an eliminated arm's
frozen gap is comparable to its true gap:
$\frac{7}{16}\Delta_i\le\widetilde\Delta_i\le\frac12\Delta_i$.
A monitoring phase need only have constant conditional reliability.
Lemma~\ref{lem:eap-stochastic-fire} bounds its fire probability by
$\frac{1}{256}$ after conditioning on its start history and calibrated frozen
parameters. The counter-amplification argument then controls the
probability that any arm reaches $E_0$ fires. Together with the
cumulative-loss certificate, this yields a stochastic safety event
$\mathcal G_{\rm safe}^{\rm sto}$ of probability at least $1-\beta$
on which the adversarial fallback is never wrongly invoked
(Theorem~\ref{thm:stochastic-safety}).

For a suboptimal arm $i$, decompose its total pulls into the following:
\[
N_i^{\rm pull}(T)=
N_i^{\rm act}(T)+N_i^{\rm audit}(T)+N_i^{\rm adv}(T)+N_i^{\rm rem}(T),
\]
where $N_i^{\rm act}$ denotes pulls of $i$ when it is still active, $N_i^{\rm audit}$ denotes pulls of $i$ after it is eliminated by the stochastic mode learner, $N_i^{\rm adv}$ denotes pulls of $i$ during adversarial mode, and $N_i^{\rm rem}$ denotes pulls of $i$ for the final incomplete batch (if any). 
On the safety event, $N_i^{\rm adv}(T)=0$. Stage quotas and geometric
elimination scales imply
\[
N_i^{\rm act}(T)
=O\!\left(L_H\left[\frac1{\Delta_i^2}
+\frac1{\eps\Delta_i}\right]\right).
\]
There are at most $P_H=O(L_H)$ activated monitoring phases per arm, and
each phase processes at most $5(M_i+1)$ audits. Gap calibration therefore
gives
\[
\Delta_iN_i^{\rm audit}(T)
=O\!\left(L_H\left[\frac1{\Delta_i}
+\frac{1+\log(1/\Delta_i)}{\eps}\right]\right).
\]
The incomplete-batch contribution is at most $b=O(1/\eps)$ and is
absorbed by the arm sum. Summing the regret contributions and bounding
the loss on the complement of the safety event by $T$ proves
the stochastic bound~(\ref{eq:main-sto-min-bound}).

\paragraph{Adversarial regret.}
Fix an oblivious table and a comparator arm $i$.
Let $\kappa_{\rm sw}$ be the batch that declares a switch, with
$\kappa_{\rm sw}=H+1$ if no switch occurs, and let
$\tau_{\rm fb}=\min\{\kappa_{\rm sw}+1,H+1\}$.
The stochastic mode period persists for batches $r<\tau_{\rm fb}$. Hence, we know that batches through
$h=\kappa_{\rm sw}-1$ have passed all preceding private stochasticity certificates. We mainly focus on the regret analysis before the switch, since after switching to the adversarial mode \Alg \ reduces to \textsc{PrivateConversion}, Algorithm 1 of \citet{asi2025}, and we can directly invoke their bounds for post-switch regret.

Write $G_h=\sum_{r\le h}g_{r,J_r}$, where $g_{r,J_{r}}=b^{-1}\sum_{t\in B_{r}}\ell_{t,J_{r}}$. We define the pre-switch regret incurred by \Alg \ measured against a fixed comparator arm $i$ as
\[R_{\text{pre-switch}}(i)=\sum_{r\le h}(g_{r,J_r}-g_{r,i}).\]
We analyze by a decomposition using the following terms:
\[
\begin{aligned}
R_{\rm learn}(h)&=G_h-hu_h,
\qquad R_{\rm act}(h,i) =\min(\tau_i,h) u_{\min(\tau_i,h)}-\sum_{r\le\min(\tau_i,h)}g_{r,i},\\
R_{\rm eap}(h,i)
&=\mathbf{1}\{\tau_{i} \leq h\}\sum_{r=\tau_i+1}^{h}(u_{\tau_i}-g_{r,i}).
\end{aligned}
\]

Clearly, if $\tau_{i} > h$, we have $R_{\text{pre-switch}}(i)=R_{\rm learn}(h)+R_{\rm act}(h,i)+R_{\rm eap}(h,i)$. Otherwise, we have
\begin{equation}\label{eq:main-regret-decomposition}
\begin{aligned}
R_{\text{pre-switch}}(i)
={}&R_{\rm learn}(h)+R_{\rm act}(h,i)+R_{\rm eap}(h,i)+h(u_h-u_{\tau_i})\\
\le{}&R_{\rm learn}(h)+R_{\rm act}(h,i)+R_{\rm eap}(h,i),
\end{aligned}
\end{equation}
where the last inequality uses the non-increasing property of $u_r$. Hence, in either case, the decomposition forms an upper bound of $R_{\text{pre-switch}}(i)$.

The remaining work is to control the decomposition terms. Since all private stochasticity certificates pass prior to the switch, Lemma \ref{lem:bsc-lift} shows that $R_{\rm learn}(h)$ is of order $O(\log^{2}T \sqrt{KH})$ and $R_{\rm act}(h,i)$ is of order $O(\log T\sqrt{KH})$. For an eliminated comparator, a stopped-martingale argument bounds each
monitoring phase in terms of its probability of firing and its scheduled
length. The doubling and halving updates yield a telescoping potential, established step by step via Lemmas \ref{lem:eap-margin}, \ref{lem:private-eap-phase}, \ref{lem:eap-telescope} and \ref{lem:eap-initial-scale},
which bounds $R_{\rm eap}(h,i)$ by
$O(\log T\sqrt{KH})$. Combining the above bounds $R_{\text{pre-switch}}(i)$
regret by $O(\log^{2}T\sqrt{KH})$. We let $i=i^{*}$, the best arm in hindsight, to complete the analysis on pre-switch regret.

After switching to the adversarial mode, \textsc{PrivateConversion} suffers batch regret of at most
$208\sqrt{K(H-\tau_{\rm fb}+1)}+2$ against any fixed comparator
(Lemma~\ref{lem:htinf}). Finally, multiplying batch regret by $b$
and adding the incomplete-batch contribution proves the adversarial bound~(\ref{eq:main-adv-bound}).

\begin{remark}[Source of extra multiplicative factors in our bounds]
    In the stochastic case, our bound matches \citet{azize2022} up to an extra factor of $\log(\frac{1}{\Delta_{i}})$, which depends on the inverse of the sub-optimality gap. This factor arises from privately monitoring eliminated arms. Each EAP phase allows \(O(1/\widetilde\Delta_i)\) $\SVT$ queries. Although these queries share a single privacy budget, their noises create multiple opportunities for a false alarm. Controlling these opportunities with constant phase-level failure probability introduces a high-probability bound on the privacy noise perturbation of order $O(\log(1/\widetilde\Delta_i))$. The audit quota is calibrated so that the detection threshold, of order \(\widetilde\Delta_i M_i\), dominates this perturbation. Consequently, using \(\widetilde\Delta_i=\Theta(\Delta_i)\) on the stochastic good event and the fact that $M_{i}=\Theta(\frac{\log(1/\widetilde\Delta_i)}{\Delta_{i}})$ by its definition, summation of the audit costs over $O(\log T)$ phases gives the additional inverse-gap logarithm term in the bound.

    In the adversarial case, our bound matches \citet{asi2025} up to an extra factor of $\log^{2}T$, a poly-logarithmic factor in $T$. This factor arises through the cumulative-loss certificate before switching. To avoid falsely switching on stochastic instances, this certificate must tolerate the cumulative costs of both active learning and eliminated-arm auditing. Its deterministic envelope \(\mathfrak B_H\), defined in (\ref{eq:prefix-envelope-def}), includes confidence-calibrated costs accumulated over logarithmically many active stages, as well as \(O(\log T)\) audit phases. The resulting uniform estimate is $\mathfrak B_H=O(\log^2 T\sqrt{KH})$ by Lemma~\ref{lem:envelope-order}. This term controls \(R_{\mathrm{learn}}\) in Lemma~\ref{lem:bsc-lift}, dominates the pre-switch regret and explains the $\log^{2}T$ factor in the overall adversarial regret bound.
    
\end{remark}

\section{Experiments}\label{sec:experiments}

\begin{figure}[!t]
    \centering
    \includegraphics[width=\textwidth]{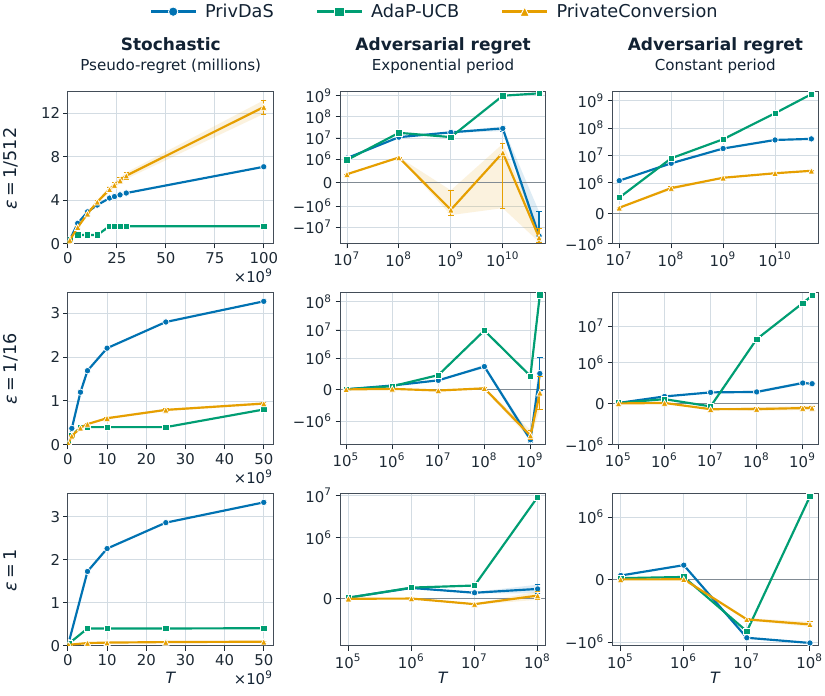}
    \caption{Mean cumulative regret over 200 independent trials. Bands and error bars show $\pm 1$ standard error. The adversarial panels use a symmetric logarithmic scale for regret.}
    \label{fig:experiments}
\end{figure}

We perform empirical comparisons of our algorithm $\Alg$ with \textsc{AdaP-UCB} of \citet{azize2022} and \textsc{PrivateConversion} of \citet{asi2025}. We run our experiments in the following setting for $\epsilon \in \{\frac{1}{512}, \frac{1}{256}, \frac{1}{128}, \frac{1}{16}, \frac{1}{2}, 1\}$:
\paragraph{Stochastic instance.} We let $K=2$. The best arm has loss following $\mathrm{Bernoulli}(0.99825)$, and the sub-optimal arm follows $\mathrm{Bernoulli}(0.999)$.

\paragraph{Adversarial instance.} We let $K=8$ and consider the approach of \citet{zimmert2021} to use a stochastically-constrained adversary for the adversarial experiment. The adversary alternates between two stochastic environments with a pre-specified period. In the first environment, arm $1$ follows $\mathrm{Bernoulli}(\frac{1}{2})$, while the rest follow $\mathrm{Bernoulli}(\frac{3}{4})$. In the second environment, arm $2$ follows $\mathrm{Bernoulli}(\frac{1}{3})$, while the rest follow $\mathrm{Bernoulli}(\frac{2}{3})$. We perform two separate evaluations by different alternating period: The first experiment has alternating period growing exponentially with a power of $1.6$. The second experiment has alternating period constant at $6,250,019$ rounds.

Figure~\ref{fig:experiments} shows three privacy levels ($\epsilon=1/512,1/16,1$). Appendix~\ref{app:experiments-all} (Figure~\ref{fig:experiments-all}) shows all six. The numerical evaluations empirically justify our theoretical results: For all values of $\epsilon$, the average cumulative regret of $\Alg$ is no more than $5$ times of the cumulative regret of \textsc{AdaP-UCB} in the stochastic experiments. The average cumulative regret of $\Alg$ remains comparable to, and in some cases takes empirical advantage over, the regret of \textsc{PrivateConversion} in the adversarial experiments. Note that $\Alg$ and \textsc{PrivateConversion} achieve negative cumulative regret in some adversarial experiments. This is justified because we are measuring our cumulative regret against the \textit{static} policy of always playing the best arm in hindsight. In those settings, \textsc{AdaP-UCB} has been mislead to aggressively commit at early rounds and therefore unable to detect the alternation of the environment and incurs significant regret. On~the~other~hand, $\Alg$ is able to detect the alternation in environment promptly, and subsequently switches to adversarial mode and reduces to running \textsc{PrivateConversion}. The negative regret in the long run indicates that $\Alg$ and \textsc{PrivateConversion} are flexible enough to overcome the optimal static policy. These experiments demonstrate that our best-of-both-worlds guarantees are consistent through both theoretical and empirical lens.

One remark is that at regimes of low privacy constraint, such as $\epsilon\in\{\frac{1}{16}, \frac{1}{2}, 1\}$, \textsc{PrivateConversion} is attaining stochastic regret better than $\Alg$ and in $\epsilon\in\{\frac{1}{2}, 1\}$ even better than \textsc{AdaP-UCB}. This is because \textsc{PrivateConversion} is a meta-algorithm initialized with \textsc{HTINF} from \citet{huang2022}, which is a non-private best-of-both-worlds algorithm. Therefore, despite not discussed in \citet{asi2025}, \textsc{PrivateConversion} inherits a logarithmic stochastic regret from \textsc{HTINF}. We emphasize that it does not undermine the significance of $\Alg$ because the bound of \textsc{HTINF} is away from \citet{azize2022} by a factor of $\frac{1}{\epsilon^{2}}$, which will be highly sub-optimal in high-privacy regimes. We discuss the details in Appendix \ref{apx:storeg}.

\begin{figure}[!t]
    \centering
    \includegraphics[width=\textwidth]{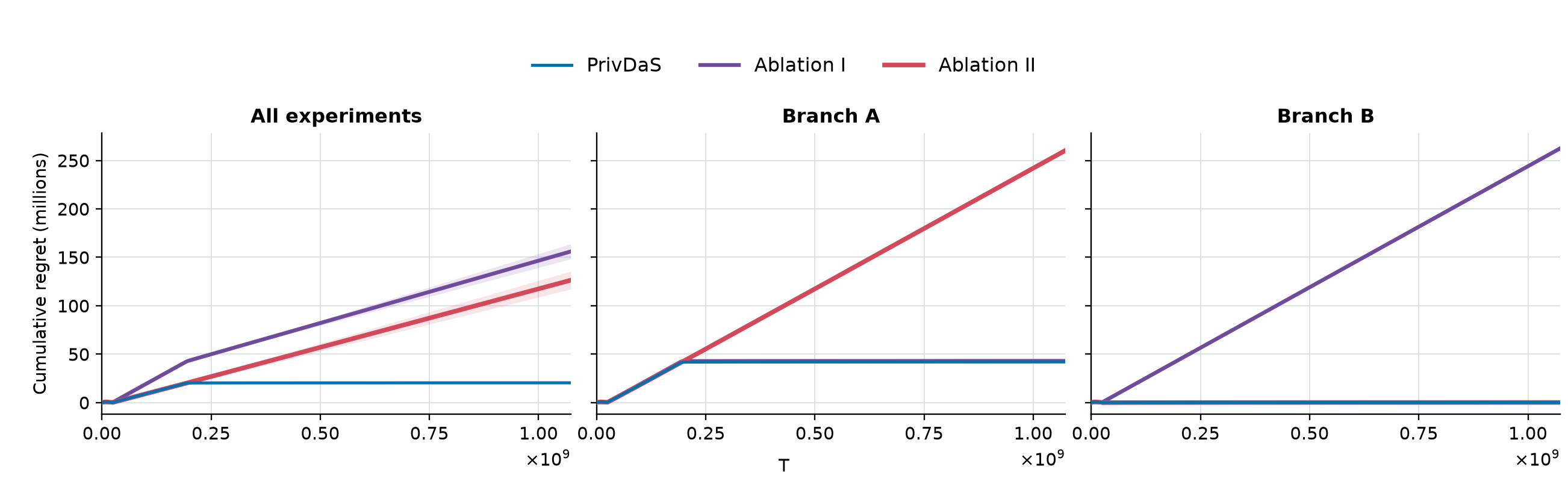}
    \caption{Plots of regret on the ablation study.}
    \label{fig:ablation}
\end{figure}

\paragraph{Ablation study.} Furthermore, to verify that the crucial components of $\Alg$ are both theoretically and empirically meaningful, we conduct an ablation study. In the ablation study, we re-implement two variants of $\Alg$. The first variant, named as \textsc{Ablation I}, has $\EAP$ removed and everything else kept same as $\Alg$. The second variant, named as \textsc{Ablation II}, has $\BSC$ removed and everything else kept same as $\Alg$. We set $T=2^{30}, K=2, \epsilon=\frac{1}{512}$ and consider the following randomized adversary: For the first $2^{23}$ rounds, it sets the loss by sampling from the stochastic environment $(\mathrm{Ber}(\frac{1}{4}),\mathrm{Ber}(\frac{3}{4}))$. After that, it selects either of the two branches with equal probability and samples the remaining loss values from it:
\begin{enumerate}
    \item Branch A: the environment becomes $(\mathrm{Ber}(1),\mathrm{Ber}(\frac{3}{4}))$.
    \item Branch B: the environment becomes $(\mathrm{Ber}(\frac{1}{4}),\mathrm{Ber}(0))$.
\end{enumerate}
Note that the adversary decides which branch to go to by a fair coin toss prior to the start of the experiment, therefore it satisfies our assumption of being oblivious. We run $\Alg$, \textsc{Ablation I} and \textsc{Ablation II} over 200 independent trials with $\pm1$ standard error and plot their average cumulative regret as Figure \ref{fig:ablation}. We could see that removal of either component decreases the performance of $\Alg$ significantly. In the actual trials, 97 trials go to Branch A, and 103 trials go to Branch B. We also plot the regret curves in each of the two cases separately in Figure \ref{fig:ablation}. For trials in Branch A, \textsc{Ablation II} incurs significantly more regret, indicating the cost of removing $\BSC$. For trials in Branch B, \textsc{Ablation I} incurs significantly more regret, indicating the cost of removing $\EAP$. This phenomenon is justified by the design of the adversary: It initially behaves as a stationary environment to provide sufficient stochastic evidence to mislead the stochastic mode of $\Alg$ by making it suppress Arm 2. Subsequently, the adversary perturbs the environment into either branch. Going into Branch A makes the active arm (Arm 1) deteriorate by raising its mean loss from $\frac{1}{4}$ to $1$. Going into Branch B makes the eliminated arm (Arm 2) improve by dropping its mean loss from $\frac{3}{4}$ to $0$. The intuition of $\BSC$ is to detect any adversarial behavior of active arms by comparing their cumulative regret against a certificate of their stochastic regret. If they differ by too much, it indicates that the active arms are incurring too much regret as compared to how much they are expected to incur in a stochastic environment. Therefore, removal of $\BSC$ has made \textsc{Ablation II} unable to capture deterioration of an active arm and perform badly in Branch A. The intuition of $\EAP$ is to detect any revival of an eliminated arm by comparing its post-elimination loss to a certificate of its pre-elimination loss. If it improves by too much, it indicates that an eliminated arm has become too good as compared to its pre-elimination performance. Therefore, removal of $\EAP$ has made \textsc{Ablation I} unable to capture revival of an eliminated arm and perform badly in Branch B. Hence, this ablation study justifies the necessity of both components.

\section{Discussion}\label{sec:discussion}
We studied best-of-both-worlds bandits with global differential privacy. We have designed an algorithm that is globally differentially private and simultaneously matches the best-known bounds, up to logarithmic factors, achieved by private algorithms that are designed specifically for either adversarial or stochastic bandits. We conduct some empirical experiments demonstrating the effectiveness of our approach. Several interesting directions remain open, which we discuss in Appendix~\ref{sec:future_work}.

\clearpage
\subsection*{AI use statement}
Generative AI was used to assist with drafting and editing this manuscript,
organizing the mathematical notations, checking references and numerical computations, facilitating experiments, and preparing the \LaTeX{} source. This disclosure describes the
assistance used in preparing the present version. We verify and take responsibility for the final content of this work,
including text, claims or artifacts produced with the \mbox{aid of generative AI}.

\subsection*{Ethics statement}
This work studies privacy protection in sequential decision making under a
trusted model. The guarantee limits the effect of changing one round's
loss vector on the distribution of the released action sequence. It does not
protect direct access to raw observations or provide user-level privacy when
one individual contributes multiple rounds. Applications must align the
adjacency relation with the intended unit of protection and restrict access to
the learner's internal state. The empirical evaluation uses synthetic losses
and does not require personal data. 

\subsection*{Reproducibility statement}
Appendix~\ref{sec:algorithm} specifies the algorithm, numerical constants,
private release mechanisms, update order, and stopping conventions.
Appendices~\ref{sec:privacy-analysis} and~\ref{apx:regret} provide the privacy
and regret arguments, including the concentration events and the treatment
of adaptive phase boundaries. Section~\ref{sec:experiments} describes our experimental
protocol, experiment results and interpretations. We have provided implementations of all algorithms in our experiments, execution code as well as plot-generating code as a self-contained package as supplementary material.

\subsubsection*{Acknowledgments}
Y.~Wu and V.~Y.~F.~Tan are supported by a Singapore Ministry of Education AcRF Tier~2 grant \mbox{(A-8004062-00-00)}. C.~Zhao and V.~Y.~F.~Tan are supported by a Singapore National Research Foundation Investigatorship \mbox{(NRF-NRFI11-2026-0005)}. We thank the anonymous reviewers and the area chairs for their constructive feedback and thoughtful suggestions, which helped~improve~the~paper.

\clearpage
\bibliography{iclr2027_conference}
\bibliographystyle{iclr2027_conference}

\clearpage
\appendix
\section{Extended Related Work}\label{apx:extended_related_works}

\subsection{Adaptivity across stochastic and adversarial environments}
Stochastic and adversarial bandits differ in the structure available for learning. Stochastic observations permit estimation of fixed arm means, whereas an adversarial guarantee must remain valid when losses vary arbitrarily over time. Standard treatments distinguish cumulative regret minimization from pure exploration, where the objective is to identify a good arm rather than control the losses incurred while learning \citep{lattimore2020}. Our work concerns cumulative regret.

In the detect-and-switch framework, tests support stochastic learning only while their certificates remain valid. The algorithms of \citet{bubeck2012,auer2016} illustrate why eliminating an apparently inferior arm does not justify permanently ignoring it: subsequent losses may make it a favorable comparator. Continued exploration and an adversarial fallback protect against this possibility. Our active-arm certificates and eliminated-arm audits serve these two roles under private feedback.

Tsallis-INF provides a different route by analyzing a regularized adversarial learner in both regimes \citep{zimmert2021}. Its stochastic analysis, and later refinements for self-bounding adversaries and corrupted stochastic environments \citep{masoudian2021}, show that a switch is not necessary for best-of-both-worlds adaptation. Our results address the stochastic and oblivious adversarial endpoints. They do not establish a corruption-dependent interpolation bound.

\subsection{The stochastic global-DP benchmark}
For bounded stochastic losses, the following expressions agree up to constant factors:
\[
 \sum_{i:\Delta_i>0}\frac{\log T}{\min\{\Delta_i,\epsilon\}}
 \quad\text{and}\quad
 \sum_{i:\Delta_i>0}
 \log T\left(\frac{1}{\Delta_i}+\frac{1}{\epsilon}\right).
\]
\citet[Theorem~4.3]{sajed2019} obtain this additive statistical and privacy dependence for sufficiently large horizons through private stopping and successive elimination. The AdaP-UCB guarantee of \citet[Theorem~7]{azize2022} gives the first displayed form using adaptive episodes and fresh private estimates. This benchmark separates the sampling cost of resolving a small gap from the privacy cost associated with releasing an aggregate.

The stochastic bound proved here contains an additional factor $1+\log(\frac{1}{\Delta_{i}})$ in the privacy term. Thus, the comparison retains the dependence on individual gaps and separates the statistical and privacy contributions. The newer bounds of \citet{azize2025} resolve a finer question: their privacy-dependent information quantity gives an asymptotic characterization for \textbf{Bernoulli} instances. 

\subsection{Batching and noisy adversarial feedback}
Early private adversarial bandit algorithms illustrate the use of perturbations to protect online feedback \citep{tossou2017}. The conversion of \citet{asi2025} repeats an action within a batch and perturbs the resulting average. Its privacy sensitivity is inversely proportional to the batch length. Choosing a batch length of order $\frac{1}{\epsilon}$ yields noisy batch observations with constant-scale noise, while reducing the number of decisions. Their HTINF instantiation gives the adversarial upper bound used in this paper; the base learner originates in the heavy-tailed bandit work of \citet{huang2022}.

\subsection{Local privacy and earlier private best-of-both-worlds results}
Local privacy protects observations before they reach the learner. Global privacy permits a trusted learner to access raw observations while restricting the distribution of the released outputs. In the context-free bandit model considered here, a locally private feedback protocol also protects actions obtained by post-processing those messages, but a global-DP policy need not satisfy the local requirement \citep{basu2019,zheng2020}.

The reduction of \citet{zheng2020} instantiates a non-private best-of-both-worlds learner with Gaussian-perturbed feedback and analyzes approximate LDP. \citet[Remark~6 and Appendix~E]{cheng2024} use Laplace-perturbed bounded losses within a heavy-tailed construction to obtain pure-LDP best-of-both-worlds guarantees with high probability. Our result uses the different trust model to aggregate observations inside private mechanisms and obtains the stated pure global-DP bounds.
Consequently, the stronger access restriction has led to larger privacy penalties for locally differentially private models.
For example, stochastic LDP bandits exhibit an $\epsilon^{-2}$ penalty in gap-dependent regret for $0<\epsilon\le1$ \citep{ren2020}. This differs from the additive $\epsilon^{-1}$ term in the global-DP stochastic benchmark. 

\subsection{Composition of the adaptive release streams}
Post-processing protects decisions computed from a private transcript, but proving privacy of that transcript requires accounting for every mechanism that accesses sensitive data. The relevant mechanisms here include one-shot Laplace releases and persistent online $\SVT$ mechanisms \citep{dwork2014}. Because the controller interleaves their queries and uses previous replies to choose subsequent actions, a sequential list of independent, completed releases does not describe the execution.
\citet{vadhanwang2021} analyze concurrent composition of interactive mechanisms. For pure DP, their result supports composition without an additional penalty merely for interleaving the interactions. \citet{lyu2022} develops further interactive composition results, and \citet{haney2023} study adaptive privacy-loss parameters. Our use of this literature is narrower: the budgets are fixed, and the proof tracks which mechanisms can inspect a changed record along a common interaction path. 

\section{Complete algorithm specification}\label{apx:subroutines}\label{sec:algorithm}
This appendix specifies the state, calibration, and subroutines of $\Alg$.
Algorithm~\ref{alg:main-full} gives the complete order of execution underlying
Algorithm~\ref{alg:main}. All logarithms are natural unless a base is indicated,
and $[x]_0^1=\min\{1,\max\{0,x\}\}$ denotes clipping to $[0,1]$.

\subsection{Calibration and batched observations}\label{apx:calibration}

For a target privacy level $\eps>0$, set
\[
        \eps_0=\min\{\eps,1\},
        \qquad
        \eps_A=\eps_S=\eps_0/2,
        \qquad
        b=\left\lceil\frac1{\eps_A}\right\rceil,
        \qquad
        H=\left\lfloor\frac Tb\right\rfloor,
        \qquad
        \beta=\frac{1}{T}.
\]
Let
\[
        L_H=\log\frac{18KT^2}{\beta},
        \qquad C_M=2048,
        \qquad \rho_0=\frac1{256},
        \qquad E_0=\lceil2L_H\rceil.
\]

Batch $r\in[H]$ consists of the rounds
\[
 B_r=\{(r-1)b+1,\ldots,rb\}.
\]
The learner chooses one arm $J_r$ and plays it throughout $B_r$. Write
$X_r=\sum_{t\in B_r}\ell_{t,J_r}$ and
$g_{r,i}=b^{-1}\sum_{t\in B_r}\ell_{t,i}$. 

\subsection{Private loss release subroutines}
The batch-release stream is used in both modes: it supplies the importance-weighted estimates for stochasticity certificates in stochastic mode and the bandit feedback in adversarial mode. Active-stage estimates use a separate private aggregate
stream, released only after every active arm has met the current stage quota.
Algorithms~\ref{alg:batchrelease} and~\ref{alg:stagerelease} specify these two
mechanisms. 

\begin{algorithm}[tbp]
\caption{$\BatchRelease(X_{r})$}
\label{alg:batchrelease}
\small
\begin{algorithmic}[1]
\State Draw $Z_r^A\sim\Lap(\frac{1}{b\epsilon_{A}})$.
\State Release $Y_r^A\gets \frac{X_{r}}{b}+Z_r^A$.
\State \Return $Y_r^A$.
\end{algorithmic}
\end{algorithm}

\begin{algorithm}[tbp]
\caption{$\StageRelease(C)$}
\label{alg:stagerelease}
\small
\begin{algorithmic}[1]
\Require Completed active-stage batch-index set $C$.

\State Compute
$Y_C^{S}=\sum_{r\in C}X_r.$
\State Draw $Z_C^S\sim\Lap(1/\eps_S)$.
\State Set $Y_C^S\gets Y_C^{S}+Z_C^S$.
\State \Return $Y_C^S$.
\end{algorithmic}
\end{algorithm}

\subsection{Stochastic-mode state}\label{apx:algorithm-state}

The stochastic mode maintains
\[
\begin{aligned}
\calA&=\text{active arms},
&\qquad \calB&=[K]\setminus\calA,\\
m&=\text{stage index},
& d_m&=2^{-m}.
\end{aligned}
\]
For each active arm $i$, the learner maintains a FIFO
buffer $Q_i$ of assigned batch records. The pair
$(\operatorname{lcb}_i,\operatorname{ucb}_i)$ contains the monotone private
confidence bounds, and $n_i^{\rm act}$ counts the batches in which arm $i$
is played while active.
Initially,
\[
        \calA=[K],\qquad \calB=\varnothing,\qquad m=0,
        \qquad Q_i=\varnothing,
        \qquad n_i^{\rm act}=0,
        \qquad \operatorname{lcb}_i=0,
        \qquad \operatorname{ucb}_i=1,
\]
\[
        \widehat G_0=0,
        \qquad \widehat L^A_{0,i}=0,
        \qquad \operatorname{ucb}^{A}_{0,i}=1,
        \qquad u_0=1.
\]
The active-stage quota is
\begin{equation}\label{eq:quota}
        q_m=
        \left\lceil 288\left(\frac{L_H}{b d_m^2}+\frac{L_H}{b\eps_S d_m}\right)\right\rceil\vee1 .
\end{equation}

A stage is eligible for release when at least two arms remain active and
every active arm has at least $q_m$ assigned batches. The estimate uses the
first $q_m$ batches of the current buffer; all remaining buffered records are
discarded when the stage ends. Thus observations assigned to an active
aggregate are never reused in a later active stage.

The cumulative-loss certificate uses a deterministic budget computed from
the public parameters; no unknown stochastic gap enters this budget.

Let
\[
        a_{\max}(H)=2+\left\lceil\log_2(\max\{H,2\})\right\rceil,
        \qquad
        \mathcal D_H=\left\{2^{-j}:0\le j\le
        \left\lceil\log_2(\max\{H,1\})\right\rceil\right\},
\]
and, for $\alpha\in\mathcal D_H$,
\[
        m(\alpha)=\left\lceil\log_2\frac8\alpha\right\rceil,
        \qquad
        P_H=a_{\max}(H)+2E_0+1,
        \qquad
        \Lambda_\alpha=1+\log\frac{8192}{7\alpha},
\]
\begin{align}
        \mathfrak A_H(\alpha)
        &=32\sum_{m=0}^{m(\alpha)}d_mq_m+512L_H,
        \label{eq:active-envelope-def}\\
        \mathfrak E_H(\alpha)
        &=5P_H\left[
        2+C_M\left(
        \frac{256}{49b\alpha}
        +\frac{16\Lambda_\alpha}{7b\eps_S}
        +\frac{16}{7}
        \right)\right],
        \label{eq:audit-envelope-def}\\
        \mathfrak B_H
        &=\min\left\{H,
        \min_{\alpha\in\mathcal D_H}
        \left[H\alpha+K\{\mathfrak A_H(\alpha)+\mathfrak E_H(\alpha)\}\right]
        \right\}.
        \label{eq:prefix-envelope-def}
\end{align}

For each eliminated arm, the state includes its
frozen reference $\widetilde\ell_i^{\rm ref}$, certified scale
$\widetilde\Delta_i$, sample target $M_i$,
audit probability $p_i$, phase length $N_i$, phase index $\ell_i$, calendar
clock $c_i$, and fire counter $E_i$. The audit count is $A_i^{\rm eap}$,
the audit count at the latest checkpoint is $A_i^{\rm last}$, and the number
of submitted queries is $j_i^{\rm AT}$. 
\subsection{Active-arm update and elimination}

Algorithm~\ref{alg:activeupdate} releases stage estimates only when the quota
condition holds. An arm is eliminated when its lower confidence bound exceeds
the smallest active upper bound by more than $2d_m$. The arm with the smallest
current private stage estimate is protected from elimination, with ties broken
by index, so the active set is always nonempty. For the analysis, let $\tau_i$ be arm $i$'s elimination batch and define
$\widetilde v_i=u_{\tau_i}$ using the benchmark after updating the active set.
The private-aggregate confidence radius is
\begin{equation}\label{eq:rho}
 \rho(n)=\sqrt{\frac{L_H}{n}}+\frac{L_H}{\eps_Sn}.
\end{equation}

\begin{algorithm}[tbp]
\caption{$\mathrm{ActiveUpdate}(r)$}
\label{alg:activeupdate}
\small
\begin{algorithmic}[1]
\If{$|\calA|\ge2$ and $|Q_i|\ge q_m$ for every $i\in\calA$}
    \For{each $i\in\calA$}
        \State Choose the first $q_m$ assigned batch indices and denote that index set by $C_{i,m}$.
        \State Release
        $\widehat\mu_{i,m} \gets \frac{\StageRelease(C_{i,m})}{bq_m}.$
        \State $\operatorname{lcb}_i\gets \max\{\operatorname{lcb}_i,\clip{\widehat\mu_{i,m}-\rho(bq_m)}\}$.
        \State $\operatorname{ucb}_i\gets \min\{\operatorname{ucb}_i,\clip{\widehat\mu_{i,m}+\rho(bq_m)}\}$.
    \EndFor
    \State Let $j_m$ be the smallest index in $\arg\min_{j\in\calA}\widehat\mu_{j,m}$ and define
    $u_m^{\rm elim}\gets\min_{j\in\calA}\operatorname{ucb}_j.$
    \State Define
    $\calE_m= \left\{i\in\calA\setminus\{j_m\}: \operatorname{lcb}_i>u_m^{\rm elim}+2d_m\right\}.$
    \For{each $i\in\calE_m$}
        \State $\widetilde\ell_i^{\rm ref}\gets\operatorname{lcb}_i$;
        $\widetilde\Delta_i\gets(\operatorname{lcb}_i-u_m^{\rm elim})/2$.
        \State $n_i^{\rm elim}\gets n_i^{\rm act}$.
        \State Clear $Q_i$ and move $i$ from $\calA$ to $\calB$.
    \EndFor
    \State Update 
    $u_r\gets\min\left\{u_r, \min_{j\in\calA}\operatorname{ucb}_j, \min_{j\in\calA}\operatorname{ucb}^{A}_{r,j}\right\}.$
    \For{each $i\in\calE_m$}
        \State Initialize eliminated-arm processing using (\ref{eq:pinit-new})--(\ref{eq:eap-online-threshold}).
    \EndFor
    \State Set $Q_j \leftarrow \varnothing$ for $j\in\calA$.
    \State $m\gets m+1$, $d_m\gets2^{-m}$, and update $q_m$ by (\ref{eq:quota}).
\EndIf
\end{algorithmic}
\end{algorithm}

\subsection{Basic stochasticity certificate}

Algorithm~\ref{alg:bsc} checks agreement between the two active-arm estimators,
compares the running benchmark with each active comparator, and controls the
learner's cumulative loss relative to that benchmark. All three tests use
previously privatized quantities and require no additional access to raw
losses. For an arm that is active at batch $r$, define
\[
        \widehat L^A_{r,i}=\sum_{s\le r}
        \frac{\1\{J_s=i\}Y_s^A}{p_{s,i}},
        \qquad
        \widehat\nu^A_{r,i}=\widehat L^A_{r,i}/r .
\]
Set
\[
        w_A(r)=16\left(\sqrt{\frac{K L_H}{r}}+\frac{K L_H}{r}\right),
        \qquad
        \widehat G_r=\sum_{s\le r}Y_s^A.
\]

Maintain batch-wise upper bounds
\begin{equation}\label{eq:calendar-ucb-spec}
 \operatorname{ucb}^A_{r,i}=\min\left\{\operatorname{ucb}^A_{r-1,i},
 \clip{\widehat\nu^A_{r,i}+2w_A(r)}\right\}.
\end{equation}
Before the active update, take the minimum of the preceding benchmark and
the current active upper bounds:
\begin{equation}\label{eq:running-benchmark}
        u_r=\min\left\{u_{r-1},
        \min_{j\in\calA_r}\operatorname{ucb}_j,
        \min_{j\in\calA_r}\operatorname{ucb}^{A}_{r,j}\right\}.
\end{equation}
Consequently,
$(u_r)$ is non-increasing. Define
\begin{align}
        \Lambda_{\rm cmp}(r)&=5r w_A(r),
        \label{eq:lambda-comp-def}\\
        \Lambda_{\rm noise}(r)&=2\sqrt{2rL_H}+2L_H+\sqrt{\frac{rL_H}{b}},
        \label{eq:lambda-noise-def}\\
        \Gamma_r&=\mathfrak B_H+\Lambda_{\rm noise}(r).
        \label{eq:Gamma-safe}
\end{align}

\begin{algorithm}[tbp]
\caption{$\BSC(r)$: private basic stochasticity check}
\label{alg:bsc}
\small
\begin{algorithmic}[1]
\Require Active set $\calA_r$; confidence intervals $(\operatorname{lcb}_{i},\operatorname{ucb}_{i})$; importance-weighted estimates $\widehat\nu^A_{r,i}$; benchmark $u_r$; cumulative learner loss $\widehat G_r$.
\State \textbf{Active-arm coherence test:}
\If{there exists $i\in\calA_r$ such that
$\widehat\nu^A_{r,i}\notin [\operatorname{lcb}_i-2w_A(r),\operatorname{ucb}_i+2w_A(r)]$}
    \State \Return \textsf{fail}.
\EndIf
\State \textbf{Active-comparator certificate:}
\If{there exists $i\in\calA_r$ such that
$r u_r-\widehat L^A_{r,i}>\Lambda_{\rm cmp}(r)$}
    \State \Return \textsf{fail}.
\EndIf
\State \textbf{Cumulative-loss certificate:}
\If{$\widehat G_r-r u_r>\Gamma_r$}
    \State \Return \textsf{fail}.
\EndIf
\State \Return \textsf{pass}.
\end{algorithmic}
\end{algorithm}

\subsection{Eliminated-arm processing}
An eliminated arm remains under observation because its losses may subsequently
decrease. Algorithm~\ref{alg:eap} compares later observations with the private
reference frozen at elimination, using one online $\SVT$ \citep{dwork2014} instance
per audit phase.

When arm $i$ is eliminated, initialize
\begin{equation}\label{eq:pinit-new}
        p_i\gets \min\left\{\frac12,\frac1{4K}+\frac{n_i^{\rm elim}}{4H}\right\},
\end{equation}
\begin{equation}\label{eq:Mi-new}
        \Lambda_i=1+\log\frac{512}{\widetilde\Delta_i},
        \qquad
        M_i=
        \left\lceil C_M\left(
        \frac{1}{b\widetilde\Delta_i^2}
        +\frac{\Lambda_i}{b\eps_S\widetilde\Delta_i}
        +\frac{1}{\widetilde\Delta_i}
        \right)\right\rceil\vee1,
\end{equation}
\begin{equation}\label{eq:eap-phase-new}
\begin{gathered}
        N_i\gets \left\lceil\frac{M_i}{p_i}\right\rceil,
        \qquad \ell_i\gets1,
        \qquad c_i\gets0,
        \qquad E_i\gets0,
        \\
        \qquad A_i^{\rm eap}\gets0,
        \qquad A_i^{\rm last}\gets0,
        \qquad j_i^{\rm AT}\gets0,
        \qquad S_i^{\rm eap}\gets0.
\end{gathered}
\end{equation}
Store $p_i^{\rm init}=p_i$ and $N_i^{\rm init}=N_i$. We use the pair $(i,\ell_i)$ to index an EAP phase, meaning that this is the $\ell_{i}$-th phase of arm $i$. At the start of phase $(i,\ell_i)$, put
\begin{equation}\label{eq:eap-online-threshold}
\begin{aligned}
        m_{i,\ell_i}&=p_iN_i,
        &q_{i,\ell_i}&=\left\lceil
        \frac{\widetilde\Delta_i m_{i,\ell_i}}{64}
        \right\rceil,\\
        U_{i,\ell_i}&=\left\lceil4m_{i,\ell_i}\right\rceil,
        &\theta_{i,\ell_i}&=\frac14\widetilde\Delta_i m_{i,\ell_i}.
\end{aligned}
\end{equation}

The initialization (\ref{eq:pinit-new}) implies
\begin{equation}\label{eq:sum-p-init}
        \sum_{i\in\calB}p_i\le \frac14+\frac1{4H}\sum_{i\in\calB}n_i^{\rm elim}\le \frac12.
\end{equation}
The batches counted at the elimination of distinct arms are disjoint.
Later updates only halve $p_i$ or double it up to
$p_i^{\rm init}$, so (\ref{eq:sum-p-init}) remains true throughout stochastic
mode.

\paragraph{Private checkpoint queries.}
The query index $j$ counts checkpoint submissions, whereas $A_i^{\rm eap}$
counts actual audits. At checkpoint $j$ the query is the cumulative residual
\begin{equation}\label{eq:eap-residual-spec}
 D_{i,\ell_i}(j)=\sum_{r\in\mathcal C_{i,\ell_i}(j)}
 \left(\widetilde\ell_i^{\rm ref}-\frac{X_{r}}{b}\right),
\end{equation}
where $\mathcal C_{i,\ell_i}(j)$ contains all audits of arm $i$ in the phase
through that checkpoint. One persistent
$\SVT$ instance has sensitivity $1/b$, privacy budget $\eps_S$, threshold
$\theta_{i,\ell_i}$, and query cap
$Q^{\rm AT}_{i,\ell_i}=2+\lceil U_{i,\ell_i}/q_{i,\ell_i}\rceil$. It privately tests whether the residual $D_{i,\ell_i}(j)$ exceeds the threshold $\theta_{i,\ell_i}$. It returns a positive signal $\top$ if the threshold is exceeded, and a negative signal $\bot$ otherwise. A phase fires when its $\SVT$ instance returns $\top$ or its public audit count
reaches the cap $U_{i,\ell_i}$.  After a fire, the next phase doubles the audit probability
and halves the scheduled length, subject to their initial bounds. Clean
completion makes the opposite update. All fires increment $E_i$, and reaching $E_0$ triggers the switch to adversarial mode. Completed phases are never activated again. 

\begin{algorithm}[!t]
\caption{$\EAP(i;r,J_r)$}
\label{alg:eap}
\small
\begin{algorithmic}[1]

\If{$c_i=0$}
    \State Set the phase parameters by (\ref{eq:pinit-new})--(\ref{eq:eap-online-threshold}).
    \State Initialize fresh persistent $\mathsf{AT}_{i,\ell_i}$
    with sensitivity $1/b$, budget $\eps_S$,
    threshold $\theta_{i,\ell_i}$, and query cap
    $Q^{\rm AT}_{i,\ell_i}$.
\EndIf

\State $c_i\gets c_i+1$.

\If{$J_r=i$}
    \State $A_i^{\rm eap}\gets A_i^{\rm eap}+1$.
    \State $S_i^{\rm eap}\gets
    S_i^{\rm eap}+\widetilde\ell_i^{\rm ref}-X_r/b$.
\EndIf

\If{$A_i^{\rm eap}>A_i^{\rm last}$ and
    ($q_{i,\ell_i}\mid A_i^{\rm eap}$ or
    $A_i^{\rm eap}=U_{i,\ell_i}$ or $c_i=N_i$)}
    \State $j_i^{\rm AT}\gets j_i^{\rm AT}+1$.
    \State Submit $S_i^{\rm eap}$ to
    $\mathsf{AT}_{i,\ell_i}$ and receive $z\in\{\bot,\top\}$.
    \State $A_i^{\rm last}\gets A_i^{\rm eap}$.
\EndIf

\If{$z=\top$ or $A_i^{\rm eap}=U_{i,\ell_i}$}
    \State $E_i\gets E_i+1$.
    \If{$E_i\ge E_0$}
        \Return \textsf{switch}.
    \EndIf
    \State $p_i\gets\min\{p_i^{\rm init},2p_i\}$;
    $N_i\gets\max\{N_i^{\rm init},N_i/2\}$.
\ElsIf{$c_i=N_i$}
    \State $p_i\gets p_i/2$; $N_i\gets2N_i$.
\Else
    \State \Return
\EndIf

\State $\ell_i\gets\ell_i+1$;
$(c_i,A_i^{\rm eap},S_i^{\rm eap})\gets(0,0,0)$.

\end{algorithmic}
\end{algorithm}

\subsection{Sampling distribution in stochastic mode}

At the beginning of a stochastic-mode batch, use the current EAP probabilities for eliminated arms and allocate the remaining probability uniformly among active arms:
\begin{equation}\label{eq:sampling-simple}
        p_{r,i}=p_i\quad(i\in\calB),
        \qquad
        p_{r,i}=\frac{1-\sum_{j\in\calB}p_j}{|\calA|}\quad(i\in\calA).
\end{equation}
By (\ref{eq:sum-p-init}), the eliminated-arm mass is at most $1/2$, so every active arm receives probability at least $1/(2K)$.

\subsection{Adversarial mode}

When the algorithm switches, it discards all unfinished stochastic-mode records and initializes a fresh instance
$\textsc{PrivateConversion}(\eps_A,b)$
of the private batching conversion of \citet{asi2025}, with
\begin{equation}\label{eq:art-fallback-params}
        B=\HTINF(\alpha=2,\sigma=\sqrt6),
        \qquad
        \tau=b=\left\lceil\frac1{\eps_A}\right\rceil,
        \qquad
        \eta=\eps_A.
\end{equation}
In adversarial mode, the \textsc{PrivateConversion} instance chooses $J_r$ for batch $r$,
the learner plays that arm throughout $B_r$, and the instance receives exactly
the private batch aggregate $Y_r^A$ returned by $\BatchRelease$. 

\subsection{Main algorithm}
Algorithm~\ref{alg:main-full} specifies the complete execution of $\Alg$. 

\begin{algorithm}[!t]
\caption{$\Alg(K,T,\eps)$: Complete execution}
\label{alg:main-full}
\small
\begin{algorithmic}[1]
\State Initialize the parameters in Appendix~\ref{apx:calibration} and Appendix~\ref{apx:algorithm-state}.
\State Compute $\mathfrak B_H$ by (\ref{eq:prefix-envelope-def}).
\State Set $\mathsf{mode}\gets\mathsf{STO}$.
\For{$r=1,\ldots,H$}
 \If{$\mathsf{mode}=\mathsf{ADV}$}
  \State Obtain $J_r$ from \textsc{PrivateConversion} and play it throughout $B_r$.
  \State Receive $Y_r^A\gets\BatchRelease(r,J_r)$ and feed it to \textsc{PrivateConversion}.
  \State \textbf{continue}
 \EndIf
 \State Draw $J_r\sim p_r$ by (\ref{eq:sampling-simple}) and play it throughout $B_r$.
 \State Receive $Y_r^A\gets\BatchRelease(r,J_r)$.
 \State $\widehat G_r\gets\widehat G_{r-1}+Y_r^A$.
 \For{each $i\in\calA$}
  \State $\widehat L^A_{r,i}\gets\widehat L^A_{r-1,i}+\1\{J_r=i\}Y_r^A/p_{r,i}$;
  $\widehat\nu^A_{r,i}\gets\widehat L^A_{r,i}/r$.
  \State Update $\operatorname{ucb}^A_{r,i}$ by (\ref{eq:calendar-ucb-spec}).
 \EndFor
 \State Update $u_r$ by (\ref{eq:running-benchmark}).
 \If{$J_r\in\calA$}
  \State $Q_{J_r} \leftarrow Q_{J_r} \cup \{r\}$.
  \State $n_{J_r}^{\rm act}\gets n_{J_r}^{\rm act}+1$.
 \EndIf
 \For{each $i\in\calB$}
  \State Call $\EAP(i;r,J_r)$.
 \EndFor
 \If{some $\EAP$ call returned \textsf{switch}}
  \State Initialize \textsc{PrivateConversion} by (\ref{eq:art-fallback-params}).
  \State $\mathsf{mode}\gets\mathsf{ADV}$; 
  \State \textbf{continue}
 \EndIf
 \State Call $\mathrm{ActiveUpdate}(r)$.
 \If{$\BSC(r)=\textsf{fail}$}
  \State Initialize \textsc{PrivateConversion} by (\ref{eq:art-fallback-params}).
  \State $\mathsf{mode}\gets\mathsf{ADV}$.
 \EndIf
\EndFor
\State If $bH<T$, play arm $1$ on rounds $bH+1,\ldots,T$.
\end{algorithmic}
\end{algorithm}

At the switch, erase every raw value in an active buffer $Q_i$, every EAP
accumulator $S_i^{\rm eap}$, and every unfinished online $\SVT$ instance.
No discarded record in stochastic mode is used in a later release or decision.

For the regret analysis, define the \emph{switch-declaration batch}
\begin{equation}\label{eq:switch-declaration-time}
\begin{aligned}
\kappa_{\rm sw}
&=\inf\Bigl\{r\in[H]:
\begin{array}{l}
\text{PrivEAP returns \textsf{switch}, or}\\[-1mm]
\text{PrivBSC returns \textsf{fail}, at batch }r
\end{array}
\Bigr\},\\
&\hspace{8em}\inf\varnothing=H+1.
\end{aligned}
\end{equation}
The first batch actually run by the adversarial mode is
\begin{equation}\label{eq:fallback-start-time}
        \tau_{\rm fb}=\min\{\kappa_{\rm sw}+1,H+1\}.
\end{equation}

\section{Auxiliary technical tools}\label{sec:tools}\label{app:privacy-tools}

\subsection{Concurrent differential privacy}
The Laplace mechanism and post-processing property can be dated back to \citet{dwork2014}.

\begin{theorem}[Laplace mechanism, \citep{dwork2014}]\label{thm:laplace-tool}
Let $q:X^n\to\mathbb R^d$ have $\ell_1$-sensitivity
\[
        \Delta_1(q)=\sup_{D\sim D'}\|q(D)-q(D')\|_1 .
\]
Then $q(D)+Z$, where the coordinates of $Z$ are independent $\Lap(\Delta_1(q)/\eps)$ variables, is pure $\eps$-DP.
\end{theorem}

\begin{theorem}[Post-processing, \citep{dwork2014}]\label{thm:postprocessing-tool}
If $M$ is $\eps$-DP and $\Phi$ is any randomized map whose conditional law, given $M(D)$, does not otherwise depend on $D$, then $\Phi(M(D))$ is $\eps$-DP.
\end{theorem}

\begin{definition}[Interactive protocol, \citep{vadhanwang2021}]\label{def:vw-protocol}
An interactive protocol is a pair $(\mathcal A,\mathcal M)$ of randomized algorithms.  On private inputs $x_{\mathcal A}$ and $x_{\mathcal M}$, and independent random coins $R_{\mathcal A}$ and $R_{\mathcal M}$, the parties alternately generate messages
\[
\begin{aligned}
 m_{2s}
 &=\mathcal A\bigl(x_{\mathcal A},m_1,m_3,\ldots,m_{2s-1},R_{\mathcal A}\bigr),\\
 m_{2s+1}
 &=\mathcal M\bigl(x_{\mathcal M},m_0,m_2,\ldots,m_{2s},R_{\mathcal M}\bigr),
\end{aligned}
\]
starting with $s=0$ and terminating when either party sends the public symbol $\operatorname{halt}$.  A party's next message may depend on its input, its random coins, and all messages it has received, but not on the other party's hidden input or coins.
\end{definition}

\begin{definition}[View of a party, \citep{vadhanwang2021}]\label{def:vw-view}
In the protocol of Definition~\ref{def:vw-protocol}, the view of $\mathcal A$ is
\[
 \View_{\mathcal A}
 \langle \mathcal A(x_{\mathcal A};R_{\mathcal A}),
          \mathcal M(x_{\mathcal M};R_{\mathcal M})\rangle
 =\bigl(R_{\mathcal A},x_{\mathcal A},m_1,m_3,\ldots\bigr).
\]
Thus the view contains $\mathcal A$'s input and coins and all messages received by $\mathcal A$.  Its sent messages are recoverable from this information and the code of $\mathcal A$. 
\end{definition}

The scheduler's sent messages are determined by its input, random coins, and received replies. Thus its complete command--response transcript can be recovered by replaying the protocol from its view using its random coins. 

\begin{definition}[Interactive differential privacy, \citep{vadhanwang2021}]\label{def:vw-idp}
A randomized interactive mechanism $\mathcal M$ is $(\eps,\delta)$-differentially private if, for every pair of neighboring datasets $D\sim D'$, every (possibly randomized) interacting party $\mathcal A$, and every measurable set $G$ of views,
\[
\mathbb{P}\!\left\{\View\langle\mathcal A,\mathcal M(D)\rangle\in G\right\}
\le
 e^{\eps}
\mathbb{P}\!\left\{\View\langle\mathcal A,\mathcal M(D')\rangle\in G\right\}
+\delta .
\]
The probability is over the independent coins of both parties.  The case $\delta=0$ gives pure interactive differential privacy.
\end{definition}

In our application, the party denoted $\mathcal A$ by \citet{vadhanwang2021} is the bandit controller.  We call it the \emph{scheduler}, to avoid confusion with the oblivious loss adversary.  The scheduler observes mechanism replies and adaptively chooses the next tagged query.

\begin{definition}[Concurrent composition, \citep{vadhanwang2021}]\label{def:vw-concomp}
Let $\mathcal M_0,\ldots,\mathcal M_{k-1}$ be interactive mechanisms.  Their concurrent composition
\[
        \ConComp(\mathcal M_0,\ldots,\mathcal M_{k-1})
\]
is the interactive mechanism with private input $(x_0,\ldots,x_{k-1})$ and independent mechanism coins $(R_0,\ldots,R_{k-1})$ that operates as follows:

Let $e_{<s}=\{(a_{t},i_{t},m_{t})\}_{t<s}$ denote the interaction history before round $s$. The history is interpreted as follows: At round $t$, the scheduler $\mathcal{A}$ sends query $a_{t}$ to mechanism $\mathcal{M}_{i_{t}}$, and the mechanism $\mathcal{M}_{i_{t}}$ provides response $m_{t}$. We assume that the queries (and the target mechanism to send queries to) from the scheduler $\mathcal{A}$ depend on all preceding interaction history, its private input $x_{\mathcal{A}}$ and random coins $R_{\mathcal{A}}$. The responses provided by any mechanism $\mathcal{M}_{i}$ depend on its local interaction history, the current query from $\mathcal{A}$, its private input $x_{\mathcal{M}_{i}}$ and random coins $R_{\mathcal{M}_{i}}$. Precisely,
\begin{align*}
    & (a_{s}, i_{s}) = \mathcal{A}(x_{\mathcal{A}},e_{<s}, R_{\mathcal{A}}) \\
    & m_{s} = \mathcal{M}_{i_{s}}(x_{\mathcal{M}_{i_{s}}}, [e_{<s}]_{\mathcal{M}_{i_{s}}}, (a_{s},i_{s}), R_{\mathcal{M}_{i_{s}}}) \\
\end{align*}

where $[e_{<s}]_{\mathcal{M}_{i}}=\{(a_{t},i_{t},m_{t}):i_{t}=i, t<s\}$ denotes the local history of mechanism $\mathcal{M}_{i}$ before round $s$.

\end{definition}

\begin{theorem}[Concurrent composition of pure interactive DP, \citep{vadhanwang2021}]\label{thm:vw-pure-concomp}
If $\mathcal M_0,\ldots,\mathcal M_{k-1}$ are pure $\eps_0,\ldots,\eps_{k-1}$ interactive-DP mechanisms, respectively, then
\[
        \ConComp(\mathcal M_0,\ldots,\mathcal M_{k-1})
\]
is pure $\sum_{i=0}^{k-1}\eps_i$ interactive DP.
\end{theorem}

We provide the following refinement using the fact that, along a common transcript, only mechanisms that inspect the changed record can contribute to the likelihood ratio.

\begin{corollary}[Concurrent composition with transcript-wise bounded overlap]\label{cor:bounded-overlap-concomp}\leavevmode\\*
Let $\mathcal M_0,\ldots,\mathcal M_{k-1}$ be a fixed finite family of interactive mechanisms, all operating on the same global dataset $D$, and let $\mathcal A$ be a scheduler interacting, under the protocol specified by Definition \ref{def:vw-concomp}, with
\[
        \ConComp(\mathcal M_0(D),\ldots,\mathcal M_{k-1}(D)).
\]
Suppose that $\mathcal M_i$ is pure $\eps_i$ interactive DP for every $i$.

Assume that the scheduler has no access to the private dataset except through mechanism replies and that the mechanisms use independent random coins.
For a scheduler view $v$, let $\operatorname{Read}_i(v)$
denote the set of global data indices inspected by mechanism $\mathcal M_i$. 

For neighboring datasets $D\sim D'$ differing in the record with index $x^\star$, let
\[
        \operatorname{Own}_v(x^\star)
        =\{i:x^\star\in\operatorname{Read}_i(v)\}
\]
denote the set of mechanisms that inspect the data $x^{\star}$ along $v$.
Assume that
\begin{equation}\label{eq:generic-bounded-overlap}
        \sum_{i\in\operatorname{Own}_v(x^\star)}\eps_i
        \le \bar\eps
        \qquad\text{for all }v.
\end{equation}
Let $V_{D}(\mathcal{A})=\View_{\mathcal{A}}\langle \mathcal A,\ConComp(\mathcal M_0(D),\ldots,\mathcal M_{k-1}(D))\rangle$. Then, for every measurable set $G$ of scheduler views,
\begin{equation}\label{eq:bounded-overlap-conclusion}
        \mathbb{P}\{V_D\in G\}
        \le e^{\bar\eps}\mathbb{P}\{V_{D'}\in G\}.
\end{equation}
Thus the resulting scheduler-view mechanism $D\mapsto V_D(\mathcal A)$ is pure $\bar\eps$-DP. 
\end{corollary}

\begin{proof}
We fix neighbouring datasets $D\sim D'$ differing at index $x^\star$ and a scheduler $\mathcal A$. For $Z\in\{D,D'\}$, let $\mathbb P_Z$ be the probability measure on the view of $\mathcal A$ induced by its interaction with $\ConComp(\mathcal M_0(Z),\ldots,\mathcal M_{k-1}(Z))$.
Fix a realized view $v$ and let $M=M(v)$ denote the number of mechanism replies in $v$. Replaying $\mathcal A$ using its random coins $R_{\mathcal A}$ recovers the complete query--response sequence $e_{<M+1}$. Write $h_{<t}=(R_{\mathcal A},e_{<t})$. For each mechanism $\mathcal M_i$ and $Z\in\{D,D'\}$, define $\mathbb Q_{i,Z}$ as the probability measure of $\View_{\mathcal{A}}\langle \mathcal{A},\mathcal{M}_{i}(Z) \rangle$. 

We now derive the likelihood identity explicitly.
For $t\le M+1$, let
\[
        \Sigma_{t,Z}(\,\cdot\mid h_{<t})
\]
denote the conditional law of the $t$-th scheduler command from $\mathcal{A}$ on dataset $Z$. For $t\le M$, let
\[
        \mathsf K_{t,Z}(\,\cdot\mid h_{<t},(a_t,i_t))
\]
denote the conditional law of the corresponding mechanism reply from $\mathcal{M}_{i_{t}}$. The chain rule for Radon--Nikodym derivatives gives
\begin{align}
\frac{d\mathbb P_D}{d\mathbb P_{D'}}(v)
&=
\left[
\prod_{t=1}^{M+1}
\frac{d\Sigma_{t,D}(\cdot\mid h_{<t})}
     {d\Sigma_{t,D'}(\cdot\mid h_{<t})}(a_t,i_t)
\right]
\nonumber\\
&\quad\times
\prod_{t=1}^{M}
\frac{d\mathsf K_{t,D}(\cdot\mid h_{<t},(a_t,i_t))}
     {d\mathsf K_{t,D'}(\cdot\mid h_{<t},(a_t,i_t))}(m_t).
\label{eq:global-command-response-chain}
\end{align}
Since the scheduler $\mathcal A$ has no dataset input, its command is determined by the common history and its coins. Thus
\[
        \Sigma_{t,D}(\cdot\mid h_{<t})
        =\Sigma_{t,D'}(\cdot\mid h_{<t}),
        \qquad t=1,\ldots,M+1,
\]
so every command factor in~(\ref{eq:global-command-response-chain}) satisfies
\begin{equation}\label{eq:cor-command-cancellation}
        \frac{d\Sigma_{t,D}(\cdot\mid h_{<t})}
             {d\Sigma_{t,D'}(\cdot\mid h_{<t})}(a_t,i_t)
        =1.
\end{equation}
Consequently,
\begin{equation}\label{eq:global-response-only-chain}
\frac{d\mathbb P_D}{d\mathbb P_{D'}}(v)
=
\prod_{t=1}^{M}
\frac{d\mathsf K_{t,D}(\cdot\mid h_{<t},(a_t,i_t))}
     {d\mathsf K_{t,D'}(\cdot\mid h_{<t},(a_t,i_t))}(m_t).
\end{equation}

We define
\[
        K_{i,Z}(\,\cdot\mid [e_{<t}]_{\mathcal M_i},(a_t,i))
\]
to be the next-response kernel of $\mathcal M_i(Z)$ after local history $[e_{<t}]_{\mathcal M_i}$ and current local query $(a_t,i)$. By Definition~\ref{def:vw-concomp}, the mechanism random coin strings $R_0,\ldots,R_{k-1}$ are independent and each mechanism uses only its own local history. Therefore, for $Z\in\{D,D'\}$,
\begin{equation}\label{eq:global-to-local-kernel-cor}
\mathsf K_{t,Z}
 \bigl(\,\cdot\mid h_{<t},(a_t,i_t)\bigr)
=
K_{i_t,Z}
 \bigl(\,\cdot\mid [e_{<t}]_{\mathcal M_{i_t}},(a_t,i_t)\bigr).
\end{equation}

For mechanism $\mathcal M_i$, let $s_1<s_2<\dots<s_{n_i}$ denote the rounds at which the scheduler addresses $i$. Apply the chain rule to the two reference interactions defining $\mathbb Q_{i,D}$ and $\mathbb Q_{i,D'}$. Every scheduler-command factor cancels as in~(\ref{eq:cor-command-cancellation}), giving the local identity
\begin{equation}\label{eq:local-view-chain-cor}
\frac{d\mathbb Q_{i,D}}
     {d\mathbb Q_{i,D'}}(v)
=
\prod_{j=1}^{n_i}
\frac{dK_{i,D}(\cdot\mid [e_{<s_j}]_{\mathcal M_i},(a_{s_j},i))}
     {dK_{i,D'}(\cdot\mid [e_{<s_j}]_{\mathcal M_i},(a_{s_j},i))}
 (m_{s_j}).
\end{equation}
Substituting~(\ref{eq:global-to-local-kernel-cor}) into~(\ref{eq:global-response-only-chain}), and then reindexing the finite product by the pairs $(i,j)$, yields
\begin{align}
\frac{d\mathbb P_D}{d\mathbb P_{D'}}(v)
&=
\prod_{i=0}^{k-1}
\prod_{j=1}^{n_i}
\frac{dK_{i,D}(\cdot\mid [e_{<s_j}]_{\mathcal M_i},(a_{s_j},i))}
     {dK_{i,D'}(\cdot\mid [e_{<s_j}]_{\mathcal M_i},(a_{s_j},i))}
 (m_{s_j})
\nonumber\\
&=
\prod_{i=0}^{k-1}
\frac{d\mathbb Q_{i,D}}
     {d\mathbb Q_{i,D'}}(v).
\label{eq:bounded-overlap-factorization}
\end{align}
The first equality uses the isolated mechanism kernels and independent mechanism random coins from Definition~\ref{def:vw-concomp}; the second is exactly~(\ref{eq:local-view-chain-cor}).

If $i\notin\operatorname{Own}_v(x^\star)$, then $D$ and $D'$ agree on every record inspected by $\mathcal M_i$ along the prescribed path. With access to identical data and dependency on identical local history, we have $\mathbb{Q}_{i,D}$ and $\mathbb{Q}_{i,D'}$ being identical probability measures. 

If $i\in\operatorname{Own}_v(x^\star)$, pure $\eps_i$-DP of $\mathcal M_i$ gives
\[
 \frac{d\mathbb Q_{i,D}}
      {d\mathbb Q_{i,D'}}
 \le e^{\eps_i}
 \qquad
 \mathbb Q_{i,D'}\text{-almost surely}.
\]
Consequently, by substitution into $(\ref{eq:bounded-overlap-factorization})$,
\[
 \frac{d\mathbb P_D}{d\mathbb P_{D'}}(v)
 \le
 \exp\!\left(\sum_{i\in\operatorname{Own}_v(x^\star)}\eps_i\right)
 \le e^{\bar\eps}.
\]
Integrating over $G$ proves~(\ref{eq:bounded-overlap-conclusion}).
\end{proof}

\subsection{Sparse vector / AboveThreshold}

\begin{theorem}[Online AboveThreshold, \cite{dwork2014}]\label{thm:svt-tool}
Let $D$ be a dataset and let $q_1,q_2,\ldots,q_M$ be an adaptively generated stream of query functions $q_m:\mathcal D\to\mathbb R$, each with sensitivity at most $\Delta_{\rm sv}$.  The complete response stream from $\SVT$
\[
        (B(1),\ldots,B(\tau)),
        \qquad B(m)\in\{\bot,\top\},
\]
where $\tau$ is the first fire time or the last submitted query, is pure $\eps_{\rm sv}$-DP.

One standard implementation samples
\[
        \eta\sim\Lap(2\Delta_{\rm sv}/\eps_{\rm sv}),
        \qquad
        \xi_m\stackrel{\rm iid}{\sim}\Lap(4\Delta_{\rm sv}/\eps_{\rm sv}),
\]
sets the private threshold to $\theta+\eta$, and returns
\[
        B(m)=\top
        \quad\Longleftrightarrow\quad
        q_m(D)+\xi_m\ge \theta+\eta.
\]
For every $\delta\in(0,1)$, let
\[
        \alpha_{M,\delta}(\Delta_{\rm sv})
        =8\,\frac{\Delta_{\rm sv}\log(2M/\delta)}{\eps_{\rm sv}}.
\]
On the event where
\begin{equation}\label{eq:svt-noise-event-tool}
        |\eta|\le \frac{\alpha_{M,\delta}(\Delta_{\rm sv})}2,
        \qquad
        \max_{m\le M}|\xi_m|
        \le \frac{\alpha_{M,\delta}(\Delta_{\rm sv})}2,
\end{equation}
which has probability at least $1-\delta$, every submitted query satisfies
\begin{align}
        B(m)=\bot
        &\Longrightarrow q_m(D)\le \theta+\alpha_{M,\delta}(\Delta_{\rm sv}),
        \label{eq:svt-below-accuracy}\\
        B(m)=\top
        &\Longrightarrow q_m(D)\ge \theta-\alpha_{M,\delta}(\Delta_{\rm sv}).
        \label{eq:svt-fire-accuracy}
\end{align}
In particular, if a submitted query is at least $\theta+\alpha_{M,\delta}(\Delta_{\rm sv})$, the mechanism cannot answer $\bot$ to that query.
\end{theorem}

\subsection{Adversarial mode learner}

For a bandit algorithm $B$, let $\widetilde R_B(n,K,\lambda)$ denote the worst-case expected regret when $B$ is run for $n$ rounds on feedback of the form
\[
        \widetilde \ell_s(i)=\ell_s(i)+Z_s(i),
        \qquad Z_s(i)\stackrel{\rm iid}{\sim}\Lap(\lambda),
\]
while regret is measured against the underlying bounded losses $\ell_s(i)\in[0,1]$.

\begin{theorem}[\cite{asi2025}]\label{thm:asi-generic}
Let $B$ be any bandit algorithm, let $\tau\ge1$ be an integer batch length, and let $\eta\in(0,1]$.  \textsc{PrivateConversion} constructs a pure $\eta$-DP bandit algorithm $A_\tau$ satisfying
\begin{equation}\label{eq:asi-generic-conversion}
        R_{A_\tau}(n,K)
        \le
        \tau\,\widetilde R_B\!\left(\left\lfloor\frac n\tau\right\rfloor,K,\frac1{\eta\tau}\right)
        +\tau.
\end{equation}
The mechanism plays one arm throughout each fixed batch of length $\tau$, adds $\Lap(1/(\eta\tau))$ noise to the selected batch-average loss, and passes that scalar to $B$.
\end{theorem}

\begin{corollary}[Private HTINF conversion, \cite{asi2025}]\label{cor:asi-htinf}
Let $n\ge1$, $K\ge2$, and $\eta\in[1/n,1]$.  In Theorem~\ref{thm:asi-generic}, choose
\[
        B=\HTINF(\alpha=2,\sigma=\sqrt6),
        \qquad
        \tau=\left\lceil\frac1\eta\right\rceil.
\]
The resulting algorithm is pure $\eta$-DP and satisfies
\begin{equation}\label{eq:asi-htinf-explicit}
        R_{A_\tau}(n,K)
        \le
        208\sqrt{\frac{Kn}{\eta}}+\frac2\eta.
\end{equation}
In particular,
\[
        R_{A_\tau}(n,K)
        =O\!\left(\sqrt{\frac{Kn}{\eta}}+\frac1\eta\right).
\]
\end{corollary}

\section{Privacy analysis}\label{sec:privacy-analysis}

\subsection{Concurrent composition of mechanisms}
We index an EAP phase by $e=(i,\ell)$, where $\ell$ is its phase number after the elimination of arm $i$.
\begin{definition}[Batch-average loss table and chronological output]\label{def:sanitized-interface}
For a loss table $L=(\ell_{t,i})_{t\le T,i\le K}$, define
\begin{equation}\label{eq:batch-table-privacy}
        g_{r,i}(L)=\frac1b\sum_{t\in B_r}\ell_{t,i},
        \qquad r\in[H],\ i\in[K].
\end{equation}

At batch $r$, the chronological output is
\begin{equation}\label{eq:Xi-min-def}
        \Xi_r=(Y_r^A,O_r^S),
        \qquad
        \mathsf{Tr}(L)=(\Xi_1,\ldots,\Xi_H),
\end{equation}
where
\[
        Y_r^A=\BatchRelease(r, J_{r}),
\]
and $O_r^S=(O_r^{\rm act},O_r^{\rm eap})$ lists the stochastic private outputs emitted at batch $r$, defined as follows:

If stage $m$ completes at batch $r$, let $\mathcal A$ denote the active set before that stage's eliminations and define $O_r^{\rm act}=((i,m),Y_{i,m}^S)_{i\in\mathcal{A}}$, where
\begin{equation}\label{eq:active-output-privacy}
        Y_{i,m}^S=\StageRelease(C_{i,m}).
\end{equation}

Otherwise, $O_r^{\rm act}=\varnothing$.

Define $O_r^{\rm eap}=((i,\ell),j,B_{i,\ell}(j))_{i\in\mathcal{B'}}$, where $\mathcal{B}'\subseteq\mathcal{B}$ denotes the set of eliminated arms that submit a query at batch $r$ to the AboveThreshold instance in their ongoing EAP phase. $B_{i,\ell}(j)\in\{\bot,\top\}$ is the response emitted at the $j$-th audit checkpoint of the running phase $e=(i,\ell)$. If no query is submitted, $O_r^{\rm eap}=\varnothing$.

\end{definition}

Algorithm~\ref{alg:main} implements a scheduler interacting with the concurrent composition of the following finite family of potential mechanisms. Unused slots remain inactive.

Define the deterministic set of potential mechanism slots
\begin{equation}\label{eq:potential-slots}
\begin{aligned}
\mathcal Q_0={}&\{(\mathsf{Adv}_{r},r):r\in[H]\}
\cup\{(\mathsf{Agg}_{i,m},i,m):i\in[K],\ m=0,\ldots,H\}\\
&\cup\{(\mathsf{AT}_{i,\ell},i,\ell):i\in[K],\ \ell=1,\ldots,H\}.
\end{aligned}
\end{equation}
The slot mechanisms have the following interfaces:

\begin{enumerate}[label=\textbf{P\arabic*.},leftmargin=4em]
\item \emph{Adversarial batch slot.}  Slot $(\mathsf{Adv}_{r},r)$ is a mechanism to report privatized loss values at batch $r$. It has a trivial initialization space.  After activation, the scheduler submits the selected arm $J_{r}$ as the mechanism's unique ordinary query.  The slot then emits
\begin{equation}\label{eq:primitive-A}
        \mathsf{Adv}_r(L;j)=\BatchRelease(r,j).
\end{equation}

\item \emph{Active-aggregate slot.}  Slot $(\mathsf{Agg}_{i,m},i,m)$ is a mechanism to update private empirical means of active arm $i$ for stage $m$. It is initialized by the transcript-measurable message
\[
        (i,m,q_m).
\]
After activation, an ordinary query may be either a batch index $r$ or a closing description $C_{i,m}$. On an index query $r$, the primitive reads the fixed arm-$i$ batch sum
\[
        X_{r,i}=\sum_{t\in B_r}\ell_{t,i}=b g_{r,i}(L)
\]
and stores it in a hidden accumulator. The scheduler routes a batch to this slot only when $J_r=i$.  When the public queue counts show that the synchronized stage is complete, the scheduler submits the finite set $C_{i,m}$ of the first $q_m$ routed indices as a closing query description.  The mechanism then emits 
\begin{equation}\label{eq:primitive-G}
        \mathsf{Agg}_{i,m}(L)=
        \StageRelease(C_{i,m}).
\end{equation}
If the queue is discarded before a closing query, the primitive erases its hidden accumulator and emits no aggregate.

\item \emph{EAP-phase slot.}  Slot $(\mathsf{AT}_{i,\ell},i,\ell)$ is the $\SVT$ mechanism contained in the $\ell$-th phase of EAP of an eliminated arm $i$. It is initialized at phase start by
\begin{equation}\label{eq:eap-init-message}
\bigl(i,\ell,N_e,p_e,
\widetilde\ell_i^{\rm ref},
\widetilde\Delta_i,\theta_e,q_e,U_e,Q_e^{\rm AT}\bigr).
\end{equation}

It emits $B_{e}(j) \in \{\bot, \top\}$ from the AboveThreshold mechanism according to Algorithm \ref{alg:eap}.

\end{enumerate}

All action-sampling coins, batch-release noises, stage-release noises, and $\SVT$ noises are mutually independent. A potential slot is activated only when its corresponding batch, stage, or phase is reached, and an inactive slot emits no reply. The deterministic family $\mathcal Q_0$ contains every possible activation because there are at most $H$ complete batches.

The scheduler sends arm identifiers, batch indices, aggregate-closing descriptions, and query-function descriptions. These descriptions and all data-access indices are recoverable from its view by replaying according to Algorithm \ref{alg:main-full}. 

\subsection{Privacy of mechanisms}

\begin{lemma}[Uniform interactive privacy of the primitives]\label{lem:primitive-privacy}
We have the following privacy guarantees:
\begin{enumerate}[label=(\roman*)]
\item $\mathsf{Adv}_r$ is pure $\eps_A$-DP;
\item $\mathsf{Agg}_{i,m}$ is pure $\eps_S$-DP;
\item $\mathsf{AT}_{i,\ell}$ is pure $\eps_S$-DP.
\end{enumerate}
\end{lemma}

\begin{proof}
Throughout the proof, let $L$ and $L'$ be neighbouring loss tables that differ at round $t^\star$. If $bH<t^\star\le T$, Algorithm~\ref{alg:main-full} plays arm $1$ regardless of the loss value observed, and $L$ and $L'$ agree on all loss values in the complete batches $r\in[H]$. All primitive output laws are then identical. Hence assume that $t^\star\in B_{r^\star}$ for a unique $r^\star\in[H]$.

For (i), fix an arbitrary batch slot $r$ and an arbitrary arm $j$. We have
\[
\begin{aligned}
\bigl|g_{r,j}(L)-g_{r,j}(L')\bigr|
&=\left|\frac1b\sum_{t\in B_r}
        \bigl(\ell_{t,j}-\ell'_{t,j}\bigr)\right|\\
&=\frac{\mathbf 1\{r=r^\star\}}b
        \bigl|\ell_{t^\star,j}-\ell'_{t^\star,j}\bigr|\\
&\le \frac1b.
\end{aligned}
\]
Moreover,
\[
\Delta_1(g_{r,j})
=\sup_{L\sim L'}\bigl|g_{r,j}(L)-g_{r,j}(L')\bigr|
=\frac1b,
\qquad
\frac{\Delta_1(g_{r,j})}{\eps_A}=\frac1{b\eps_A}.
\]
Hence~(\ref{eq:primitive-A}) is pure $\eps_A$-DP by Theorem~\ref{thm:laplace-tool}. 

For (ii), fix an arbitrary stage $m$, an arbitrary active arm $i$, and an admissible routing and closing description $C_{i,m}$. A neighbouring change affects at most one accepted batch sum. Using the fact that each batch is accepted at most once,
\[
\begin{aligned}
\left|\sum_{r\in C_{i,m}}X_{r,i}(L)
        -\sum_{r\in C_{i,m}}X_{r,i}(L')\right|
&=\left|\sum_{r\in C_{i,m}}\sum_{t\in B_r}
        \bigl(\ell_{t,i}-\ell'_{t,i}\bigr)\right|\\
&=\mathbf 1\{r^\star\in C_{i,m}\}
        \bigl|\ell_{t^\star,i}-\ell'_{t^\star,i}\bigr|\\
&\le 1.
\end{aligned}
\]
The aggregate in~(\ref{eq:primitive-G}) adds $\Lap(1/\eps_S)$ noise and is therefore pure $\eps_S$-DP by Theorem~\ref{thm:laplace-tool}. 

For (iii), the desired conclusion follows directly from Theorem~\ref{thm:svt-tool}.
\end{proof}

\subsection{Privacy of $\Alg$}

\begin{theorem}[Pure global DP]\label{thm:privacy}
Algorithm~\ref{alg:main} is pure global $\eps_0$-DP, where $\eps_0=\min\{\eps,1\}$, and hence is pure global $\eps$-DP.
\end{theorem}

\begin{proof}
Let $L\sim L'$ differ only at original round $t^\star$. If $t^\star>bH$, then the changed record lies in the final incomplete batch. Algorithm~\ref{alg:main-full} plays the fixed arm $1$ on that batch and never submits its loss to a private primitive, so the action laws under $L$ and $L'$ are identical. Hence assume $t^\star\le bH$ and let $r^\star$ be the unique batch with $t^\star\in B_{r^\star}$.

Let $R_{\Alg}$ denote the random coins of $\Alg$. Denote the complete view of $\Alg$ by
\begin{equation}\label{eq:algorithm-scheduler-view}
        V(L)=\View\langle\Alg,\ConComp(\mathcal Q_0)\rangle
        =(R_{\Alg},\mathsf{Tr}(L)).
\end{equation}
It remains to verify the hypotheses of Corollary~\ref{cor:bounded-overlap-concomp} for this scheduler and mechanism family. We note that every mechanism $q\in\mathcal Q_0$ is either $\eps_A$-DP or $\eps_S$-DP by Lemma~\ref{lem:primitive-privacy}. The random coins are independent by the implementation of Algorithm \ref{alg:main-full}. Fix a realization of view $v$. Replaying $\Alg$ using the random coins $R_{\Alg}$ determines the selected arm $i=J_{r^\star}$. At batch $r^\star$, we have two cases:
\begin{enumerate}
    \item The algorithm has already switched to adversarial mode. In this case, the selected loss value $\ell_{t^\star,i}$ is only accessed by the mechanism $(\mathsf{Adv}_{r^\star},r^\star)$, because no mechanism for stochastic mode remains active in adversarial mode. Therefore,
    \[
        \sum_{q\in\operatorname{Own}_v(t^\star)}\eps_q=\eps_A.
    \]
    \item The algorithm remains in stochastic mode. In this case, the selected arm $i$ is either active or eliminated, not both. Therefore, its loss value $\ell_{t^\star,i}$ is accessed by $(\mathsf{Adv}_{r^\star},r^\star)$ and at most one of the following:
    \begin{enumerate}
        \item $(\mathsf{Agg}_{i,m},i,m)$, if $i$ is active and at stage $m$;
        \item $(\mathsf{AT}_{i,\ell},i,\ell)$, if $i$ is eliminated and at phase $\ell$.
    \end{enumerate}
    Active queues discard unused batches at stage boundaries, and EAP phases use disjoint calendar intervals. Thus the batch is not reused by a later stochastic slot. In either sub-case,
    \[
        \sum_{q\in\operatorname{Own}_v(t^\star)}\eps_q
        \le\eps_A+\eps_S.
    \]
\end{enumerate}
Hence, in both cases,
\[
        \sum_{q\in\operatorname{Own}_v(t^\star)}\eps_q
        \le\eps_A+\eps_S=\eps_0.
\]
Therefore, by Corollary~\ref{cor:bounded-overlap-concomp}, the complete view $V(L)$ defined in~(\ref{eq:algorithm-scheduler-view}) is pure $\eps_0$-DP.

\paragraph{Recovering the chronological transcript and the actions.}
We finally describe the post-processing explicitly. From a realization $v$ of $V(L)$, replay $\Alg$ using the scheduler coins and received replies contained in $v$. This recovers the arms $J_r$ sampled for each batch $r\in[H]$.

The action sequence is thus reconstructed by the deterministic map
\begin{equation}\label{eq:action-postprocessing-map}
 I_t(v)=
 \begin{cases}
 J_r(v),&t\in B_r,\ r\in[H],\\
 1,&bH<t\le T.
 \end{cases}
\end{equation}
Applying Theorem~\ref{thm:postprocessing-tool} to~(\ref{eq:action-postprocessing-map}) proves pure global $\eps_0$-DP. Since $\eps_0\le\eps$, $\Alg$ is also pure global $\eps$-DP.
\end{proof}

\section{Proofs of lemmas}\label{app:regret}\label{apx:regret}\label{sec:regret-lemmas}
We now give proofs of the lemmas that support the proofs of our main results. The complete regret bounds are proved after these lemmas.

\subsection{Good events}\label{subsec:good_events}

Let $\mathscr F_r$ be the sigma-field generated by the full primitive history through the end of batch $r$: actions, raw batch losses, all private releases and checkpointed AboveThreshold responses, the private coins already drawn by activated mechanisms, and all algorithmic parameters.  The fresh action-sampling coin at batch $r$ remains independent conditional on $\mathscr F_{r-1}$, so
\begin{equation}\label{eq:action-conditional-phase}
        \Pr\{J_r=i\mid\mathscr F_{r-1}\}=p_{r,i}.
\end{equation}

Let $\mathcal R_{\rm act}$ be the random set of completed active-aggregate releases.  For $a=(i,m)\in\mathcal R_{\rm act}$, let $C_a\subseteq[H]$ be its batch indices and $n_a=b|C_a|$.

For a fixed batch-average loss table, define
\[
        \bar g_{r,i}=\frac1r\sum_{s\le r}g_{s,i},
        \qquad
        G_r=\sum_{s\le r}g_{s,J_s},
        \qquad
        \Lambda_A(r)=2\sqrt{2rL_H}+2L_H.
\]
Define
\begin{equation}
\mathcal G_{\rm bsc}
=\left\{
\forall r<\tau_{\rm fb},\ \forall i\in\mathcal A_r:
|\widehat\nu^A_{r,i}-\bar g_{r,i}|\le w_A(r)
\right\}
\cap
\left\{
\forall r<\tau_{\rm fb}:
|\widehat G_r-G_r|\le\Lambda_A(r)
\right\}.
\label{eq:Gbsc-new}
\end{equation}

For a stochastic instance, define the active-aggregate concentration event
\begin{equation}\label{eq:Gact-sto-new}
\mathcal G_{\rm act}^{\rm sto}
=\bigcap_{a=(i,m)\in\mathcal R_{\rm act}}
\left\{
\left|\frac{Y_a^S}{n_a}-\mu_i\right|\le\rho(n_a)
\right\},
\end{equation}
and the raw-loss concentration event
\begin{align}
\mathcal G_{\rm raw}^{\rm sto}
= {}&
\bigcap_{r\le H,\,i\in[K]}
\left\{
\left|\sum_{s=1}^r(g_{s,i}-\mu_i)\right|
\le\sqrt{\frac{rL_H}{b}}
\right\}
\nonumber\\
&\cap
\bigcap_{r\le H}
\left\{
\left|\sum_{s=1}^r(g_{s,J_s}-\mu_{J_s})\right|
\le\sqrt{\frac{rL_H}{b}}
\right\}.
\label{eq:Graw-sto}
\end{align}
Let
\[
        p_{r,i}=\Pr(J_r=i\mid\mathscr F_{r-1}),
\]
and, for every interval $I=[s,t]\subseteq[H]$, define
\[
        N_i^{\rm pull}(I)=\sum_{r=s}^t\1\{J_r=i\},
        \qquad
        \Pi_i(I)=\sum_{r=s}^t p_{r,i}.
\]
We then define the batch-count event
\begin{equation}\label{eq:Gcount-sto}
\mathcal G_{\rm count}^{\rm sto}
=
\bigcap_{i\in[K]}
\bigcap_{1\le s\le t\le H}
\left\{
\frac12\Pi_i([s,t])-6L_H
\le N_i^{\rm pull}([s,t])
\le2\Pi_i([s,t])+6L_H
\right\}.
\end{equation}
Let $F_i^{\rm eap}(H)$ be the number of $\EAP$ fires accumulated by arm $i$ throughout the horizon, and define the fire-count event
\begin{equation}\label{eq:Gctr-sto}
        \mathcal G_{\rm ctr}^{\rm sto}
        =\bigcap_{i=1}^K\{F_i^{\rm eap}(H)<E_0\}.
\end{equation}

Finally, set
\begin{equation}\label{eq:Gcore-def}
        \mathcal G^{\rm sto}
        =\mathcal G_{\rm act}^{\rm sto}
        \cap\mathcal G_{\rm bsc}
        \cap\mathcal G_{\rm raw}^{\rm sto}
        \cap\mathcal G_{\rm count}^{\rm sto},
        \qquad
        \mathcal G^{\rm adv}=\mathcal G_{\rm bsc},
\end{equation}
\begin{equation}\label{eq:Gsafe-def}
        \mathcal G_{\rm safe}^{\rm sto}
        =\mathcal G^{\rm sto}\cap\mathcal G_{\rm ctr}^{\rm sto}.
\end{equation}

\subsection{Lemmas}

\begin{lemma}\label{lem:agg}
Let $U_1,\ldots,U_n\in[0,1]$ be independent with common mean $\mu$, and $Z\sim\Lap(1/\eps_S)$.  For all $u>0$,
\[
\Prb\left\{
\left|\frac{\sum_{s=1}^nU_s+Z}{n}-\mu\right|
>
\sqrt{\frac{u}{2n}}+\frac{u}{\eps_Sn}
\right\}
\le 3e^{-u} .
\]
\end{lemma}

\begin{proof}
Let $\bar U_n=n^{-1}\sum_sU_s$.  Hoeffding gives
\[
        \Prb\{|\bar U_n-\mu|>a\}\le 2e^{-2na^2}.
\]
With $a=\sqrt{u/(2n)}$,
\[
        \Prb\{|\bar U_n-\mu|>\sqrt{u/(2n)}\}\le2e^{-u}.
\]
For $Z\sim\Lap(1/\eps_S)$,
\[
        \Prb\{|Z|>u/\eps_S\}=e^{-u}.
\]
Hence, by
\[
        \left|\frac{\sum_sU_s+Z}{n}-\mu\right|
        \le |\bar U_n-\mu|+|Z|/n,
\]
the claim follows.
\end{proof}

\begin{lemma}\label{lem:adaptive-agg}
Fix a stochastic instance and a potential active-aggregate slot $a=(i,m)$ with quota $q_m$.  Let $\sigma_a$ be the batch at which its active stage starts, and let
\[
        \tau_{a,1}<\cdots<\tau_{a,q_m}
\]
be the successive batches in that stage at which arm $i$ is pulled, on the event that the stage completes. If the slot releases
\[
        Y_a^S=b\sum_{k=1}^{q_m}g_{\tau_{a,k},i}+Z_a,
        \qquad Z_a\sim\Lap(1/\eps_S),
\]
then, for every $u>0$,
\begin{equation}\label{eq:adaptive-agg-tail}
\Pr_\nu\!\left(
 a\text{ completes and }
 \left|\frac{Y_a^S}{bq_m}-\mu_i\right|>
 \sqrt{\frac{u}{2bq_m}}+\frac{u}{\eps_Sbq_m}
 \right)
 \le3e^{-u}.
\end{equation}
\end{lemma}

\begin{proof}
For each batch $r$, let
\[
        \mathscr P_r=\sigma(\mathscr F_{r-1},J_r)
\]
be the pre-batch sigma-field: it contains the complete history through batch $r-1$ and the current action, but not the losses in the fresh batch $B_r$.  For the fixed slot $a=(i,m)$, let $Q_{a,r-1}$ be the number of batch indices assigned to $a$ before batch $r$, with $Q_{a,r-1}=0$ before activation.  Define
\[
 \begin{aligned}
 A_{a,r}
 &=\1\{a\text{ is the current active slot before batch }r\}\\
 &\qquad\cdot\1\{Q_{a,r-1}<q_m\}\1\{J_r=i\}.
 \end{aligned}
\]
Thus $A_{a,r}$ is $\mathscr P_r$-measurable, vanishes before activation and after the slot closes, and selects exactly the first $q_m$ arm-$i$ batches assigned to $a$; later queue overshoots, if any, have indicator zero.

Under the stochastic model, the potential losses in $B_r$ are independent of $\mathscr P_r$, and the $b$ variables $(\ell_{t,i})_{t\in B_r}$ are independent, $[0,1]$-valued, and have common mean $\mu_i$.  Hence Hoeffding's lemma gives, for every $\lambda\in\mathbb R$,
\begin{align}
\mathbb E_\nu\!\left[
 e^{\lambda(g_{r,i}-\mu_i)}
 \middle|\mathscr P_r
\right]
&=
\prod_{t\in B_r}
\mathbb E_\nu\!\left[
 e^{(\lambda/b)(\ell_{t,i}-\mu_i)}
\right]
\nonumber\\
&\le
\prod_{t\in B_r}e^{\lambda^2/(8b^2)}
=
e^{\lambda^2/(8b)}.
\label{eq:adaptive-agg-prebatch-mgf}
\end{align}
Because $A_{a,r}\in\{0,1\}$ is $\mathscr P_r$-measurable, (\ref{eq:adaptive-agg-prebatch-mgf}) implies
\begin{equation}
\mathbb E_\nu\!\left[
 \exp\!\left\{
 \lambda A_{a,r}(g_{r,i}-\mu_i)
 -\frac{\lambda^2}{8b}A_{a,r}
 \right\}
 \middle|\mathscr P_r
\right]
\le1.
\label{eq:adaptive-agg-predictable-mgf}
\end{equation}
Define
\[
        S_{a,n}=\sum_{r=1}^{n}A_{a,r}(g_{r,i}-\mu_i),
        \qquad
        N_{a,n}=\sum_{r=1}^{n}A_{a,r},
\]
and, for fixed $\lambda\in\mathbb R$,
\[
        M_{a,n}(\lambda)
        =\exp\!\left\{
        \lambda S_{a,n}-\frac{\lambda^2}{8b}N_{a,n}
        \right\},
        \qquad M_{a,0}(\lambda)=1.
\]
Using the tower property and (\ref{eq:adaptive-agg-predictable-mgf}),
\begin{align*}
\mathbb E_\nu[M_{a,n}(\lambda)\mid\mathscr F_{n-1}]
&=M_{a,n-1}(\lambda)
\mathbb E_\nu\!\left[
 \mathbb E_\nu\!\left[
 e^{\lambda A_{a,n}(g_{n,i}-\mu_i)-\lambda^2A_{a,n}/(8b)}
 \middle|\mathscr P_n
 \right]
 \middle|\mathscr F_{n-1}
\right]
\\
&\le M_{a,n-1}(\lambda).
\end{align*}
Therefore $(M_{a,n}(\lambda))_{n=0}^{H}$ is a nonnegative supermartingale and
$\mathbb E_\nu M_{a,H}(\lambda)\le1$.

On the event that $a$ completes,
\[
        N_{a,H}=q_m,
        \qquad
        S_{a,H}
        =\sum_{k=1}^{q_m}(g_{\tau_{a,k},i}-\mu_i).
\]
Consequently, for every $x>0$ and $\lambda>0$, Markov's inequality gives
\begin{align*}
&\Pr_\nu\!\left(
 a\text{ completes and }
 \sum_{k=1}^{q_m}(g_{\tau_{a,k},i}-\mu_i)\ge x
\right)
\\
&\qquad\le
\exp\!\left\{-\lambda x+\frac{q_m\lambda^2}{8b}\right\}.
\end{align*}
Optimizing at $\lambda=4bx/q_m$ yields
\[
\Pr_\nu\!\left(
 a\text{ completes and }
 \sum_{k=1}^{q_m}(g_{\tau_{a,k},i}-\mu_i)\ge x
\right)
\le
\exp\!\left\{-\frac{2bx^2}{q_m}\right\}.
\]
Applying the same argument to $-S_{a,H}$ and taking
$x=\sqrt{q_m u/(2b)}$ gives
\begin{equation}
\Pr_\nu\!\left(
 a\text{ completes and }
 \left|\frac1{q_m}\sum_{k=1}^{q_m}g_{\tau_{a,k},i}-\mu_i\right|
 >\sqrt{\frac{u}{2bq_m}}
\right)
\le2e^{-u}.
\label{eq:adaptive-agg-raw-tail}
\end{equation}

Finally, the slot-specific noise is independent of the loss process and satisfies
\[
        \Pr\{|Z_a|>u/\eps_S\}=e^{-u}.
\]
Since
\[
\left|\frac{Y_a^S}{bq_m}-\mu_i\right|
\le
\left|\frac1{q_m}\sum_{k=1}^{q_m}g_{\tau_{a,k},i}-\mu_i\right|
+\frac{|Z_a|}{bq_m}
\]
on the completion event, a union bound with (\ref{eq:adaptive-agg-raw-tail}) proves (\ref{eq:adaptive-agg-tail}).
\end{proof}

\begin{lemma}[Online AboveThreshold accuracy event]\label{lem:svt}
Consider one EAP phase with at most $M$ sequential prefix queries $D(1),\ldots,D(M)$, each of sensitivity at most $\Delta_{\rm sv}$.  Implement the online mechanism of Theorem~\ref{thm:svt-tool} with threshold noise $\eta$ and query noises $(\xi_m)_{m\le M}$.  Define
\begin{equation}\label{eq:phase-svt-noise-good}
\mathcal E^{\rm svt}_{M,\delta}
=
\left\{
|\eta|\le\frac{\alpha_{M,\delta}(\Delta_{\rm sv})}{2},
\quad
\max_{m\le M}|\xi_m|
\le\frac{\alpha_{M,\delta}(\Delta_{\rm sv})}{2}
\right\},
\end{equation}
where
\[
        \alpha_{M,\delta}(\Delta_{\rm sv})
        =8\frac{\Delta_{\rm sv}\log(2M/\delta)}{\eps_S}.
\]
Then
\[
        \Pr\{\mathcal E^{\rm svt}_{M,\delta}\}\ge1-\delta.
\]
On this event, for every query actually submitted before the phase terminates,
\begin{align}
        B(m)=\bot
        &\Longrightarrow D(m)\le\theta+\alpha_{M,\delta}(\Delta_{\rm sv}),
        \label{eq:online-below-accuracy}\\
        B(m)=\top
        &\Longrightarrow D(m)\ge\theta-\alpha_{M,\delta}(\Delta_{\rm sv}).
        \label{eq:online-fire-accuracy}
\end{align}

\end{lemma}

\begin{proof}
The two Laplace tails and a union bound give
\begin{align*}
\Pr\!\left\{|\eta|>\alpha/2\right\}
&=\exp\!\left(-\frac{\alpha\eps_S}{4\Delta_{\rm sv}}\right)
\le \delta/2,\\
\Pr\!\left\{\max_{m\le M}|\xi_m|>\alpha/2\right\}
&\le M\exp\!\left(-\frac{\alpha\eps_S}{8\Delta_{\rm sv}}\right)
=\delta/2,
\end{align*}
where $\alpha=8\Delta_{\rm sv}\log(2M/\delta)/\eps_S$.  Hence the noise event has probability at least $1-\delta$.

If $B(m)=\bot$, then $D(m)+\xi_m<\theta+\eta$, so on the noise event
\[
        D(m)<\theta+\eta-\xi_m
        \le\theta+|\eta|+|\xi_m|
        \le\theta+\alpha.
\]
If $B(m)=\top$, the inequality is reversed and
\[
        D(m)\ge\theta+\eta-\xi_m
        \ge\theta-|\eta|-|\xi_m|
        \ge\theta-\alpha.
\]
This proves (\ref{eq:online-below-accuracy})--(\ref{eq:online-fire-accuracy}).
\end{proof}

\begin{lemma}\label{lem:freedman}
Let $(M_u,\mathcal F_u)_{u=0}^t$ be a martingale with
\[
        M_0=0,
        \qquad
        X_s=M_s-M_{s-1},\quad s=1,\ldots,t .
\]
Suppose that there are nonnegative predictable quantities $v_s,c_s$ for $s=1,\ldots,t$ such that, for every integer $q\ge2$,
\begin{equation}\label{eq:freedman-moment-condition}
        \E[|X_s|^q\mid\mathcal F_{s-1}]
        \le \frac{q!}{2}v_s c_s^{q-2},
        \qquad s=1,\ldots,t .
\end{equation}
Let
\begin{equation}\label{eq:freedman-deterministic-bounds}
        \bar V_t\ge \sum_{s=1}^t v_s,
        \qquad
        \bar C_t\ge \max_{1\le s\le t} c_s
\end{equation}
be deterministic bounds.  Then, for every $x>0$,
\begin{equation}\label{eq:freedman-two-sided-bound}
        \Prb\bigl\{|M_t|>2\sqrt{\bar V_t x}+2\bar C_t x\bigr\}\le 2e^{-x}.
\end{equation}
In addition, for any finite index set $\mathfrak I$ and martingales $(M_j)_{j\in\mathfrak I}$ with thresholds $B_j(x)=2\sqrt{\bar V_{j}x}+2\bar C_{j}x$, we have
\begin{equation}\label{eq:freedman-union-bound}
        \Prb\bigl\{\exists j\in\mathfrak I: |M_j|>B_j(x)\bigr\}\le 2|\mathfrak I|e^{-x}.
\end{equation}
In particular, choosing $x=\log(2|\mathfrak I|/\beta)$ makes the failure probability at most $\beta$.
\end{lemma}

\begin{proof}
Fix $s$ and let $|\theta|c_s<1$.  The exponential power series is absolutely integrable under \textup{(\ref{eq:freedman-moment-condition})}: indeed,
\[
\sum_{q=2}^{\infty}\frac{|\theta|^q}{q!}
\E[|X_s|^q\mid\mathcal F_{s-1}]
\le
\frac{\theta^2v_s}{2}\sum_{q=2}^{\infty}(|\theta|c_s)^{q-2}<\infty .
\]
Since $\E[X_s\mid\mathcal F_{s-1}]=0$,
\begin{align*}
\E[e^{\theta X_s}\mid\mathcal F_{s-1}]
&=1+\sum_{q=2}^{\infty}\frac{\theta^q}{q!}\E[X_s^q\mid\mathcal F_{s-1}]\\
&\le 1+\sum_{q=2}^{\infty}\frac{|\theta|^q}{q!}\E[|X_s|^q\mid\mathcal F_{s-1}]\\
&\le 1+\frac{\theta^2v_s}{2}\sum_{q=2}^{\infty}(|\theta|c_s)^{q-2}\\
&=1+\frac{\theta^2v_s}{2(1-|\theta|c_s)}\\
&\le \exp\!\left(\frac{\theta^2v_s}{2(1-|\theta|c_s)}\right).
\end{align*}
Take $0<\theta<1/\bar C_t$.  Since $c_s\le \bar C_t$ for $s\le t$,
\begin{equation}\label{eq:freedman-conditional-mgf}
        \E[e^{\theta X_s}\mid\mathcal F_{s-1}]
        \le
        \exp\!\left(\frac{\theta^2v_s}{2(1-\theta\bar C_t)}\right).
\end{equation}
Define, for $0\le u\le t$,
\begin{equation}\label{eq:freedman-exponential-process}
        W_u=
        \exp\!\left(\theta M_u-\frac{\theta^2\sum_{s=1}^u v_s}{2(1-\theta\bar C_t)}\right).
\end{equation}
For $u=0$, the convention gives
\[
        W_0=\exp(0)=1 .
\]
Moreover, by \textup{(\ref{eq:freedman-conditional-mgf})},
\[
\E[W_u\mid\mathcal F_{u-1}]
= W_{u-1}
\exp\!\left(-\frac{\theta^2v_u}{2(1-\theta\bar C_t)}\right)
\E[e^{\theta X_u}\mid\mathcal F_{u-1}]
\le W_{u-1}.
\]
Thus $(W_u)_{u\le t}$ is a nonnegative supermartingale.  Taking expectations and iterating,
\[
        \E W_t\le \E W_{t-1}\le\cdots\le \E W_0=1 .
\]
Markov's inequality gives, for every $a>0$,
\begin{equation}\label{eq:freedman-markov-bound}
        \Prb\{M_t\ge a\}
        \le
        \exp\!\left(-\theta a+\frac{\theta^2\bar V_t}{2(1-\theta\bar C_t)}\right).
\end{equation}
Set
\begin{equation}\label{eq:freedman-tail-threshold}
        a=2\sqrt{\bar V_t x}+2\bar C_t x.
\end{equation}
If $\bar V_t=0$, then $v_s=0$ for all $s\le t$, and the $q=2$ case of \textup{(\ref{eq:freedman-moment-condition})} gives $X_s=0$ almost surely for all $s\le t$; the tail bound is then trivial.  Assume henceforth that $\bar V_t>0$ and take
\[
        \theta=\frac{\sqrt{x}}{\sqrt{\bar V_t}+\bar C_t\sqrt{x}}.
\]
Then $0<\theta<1/\bar C_t$ when $\bar C_t>0$; the case $\bar C_t=0$ follows by taking $\theta=\sqrt{x/\bar V_t}$.  For $\bar C_t>0$,
\begin{align*}
        \theta a
        &=\frac{\sqrt{x}}{\sqrt{\bar V_t}+\bar C_t\sqrt{x}}
          \bigl(2\sqrt{\bar V_t x}+2\bar C_t x\bigr)
          =2x,\\
        1-\theta\bar C_t
        &=\frac{\sqrt{\bar V_t}}{\sqrt{\bar V_t}+\bar C_t\sqrt{x}},\\
        \frac{\theta^2\bar V_t}{2(1-\theta\bar C_t)}
        &=\frac{x\bar V_t}{2(\sqrt{\bar V_t}+\bar C_t\sqrt{x})^2}
          \frac{\sqrt{\bar V_t}+\bar C_t\sqrt{x}}{\sqrt{\bar V_t}}\\
        &=\frac{x\sqrt{\bar V_t}}{2(\sqrt{\bar V_t}+\bar C_t\sqrt{x})}
          \le \frac{x}{2}.
\end{align*}
Substituting in \textup{(\ref{eq:freedman-markov-bound})} gives
\begin{equation}\label{eq:freedman-upper-tail-bound}
        \Prb\{M_t\ge 2\sqrt{\bar V_t x}+2\bar C_t x\}
        \le e^{-3x/2}\le e^{-x}.
\end{equation}
The same argument applied to $-M_t$ gives the lower-tail bound, because \textup{(\ref{eq:freedman-moment-condition})} is unchanged when $X_s$ is replaced by $-X_s$.  Therefore
\begin{equation}\label{eq:freedman-two-sided-proof}
        \Prb\bigl\{|M_t|>2\sqrt{\bar V_t x}+2\bar C_t x\bigr\}\le 2e^{-x}.
\end{equation}
Finally, for a finite index set $\mathfrak I$,
\begin{equation}\label{eq:freedman-union-proof}
        \Prb\bigl\{\exists j\in\mathfrak I: |M_j|>B_j(x)\bigr\}
        \le
        \sum_{j\in\mathfrak I}\Prb\{|M_j|>B_j(x)\}
        \le 2|\mathfrak I|e^{-x}.
\end{equation}
Choosing $x=\log(2|\mathfrak I|/\beta)$ yields \textup{(\ref{eq:freedman-union-bound})}.  
\end{proof}

\begin{lemma}\label{lem:max-freedman}
Let $(S_n,\mathcal F_n)_{n=0}^N$ be a martingale with $S_0=0$ and increments
$X_n=S_n-S_{n-1}$ satisfying $|X_n|\le1$.  Define the predictable quadratic-variation process by
\[
        V_0=0,
        \qquad
        V_n=\sum_{j=1}^n\mathbb E[X_j^2\mid\mathcal F_{j-1}],
        \qquad n=1,\ldots,N.
\]
Suppose that
\[
        V_N\le v\quad\text{almost surely},
\]
where $v\ge0$ is deterministic.  Then, for every $x>0$,
\begin{equation}\label{eq:max-freedman}
        \Pr\left\{\max_{n\le N}S_n\ge x\right\}
        \le
        \exp\left(-\frac{x^2}{2(v+x/3)}\right).
\end{equation}
\end{lemma}

\begin{proof}
If $v=0$, then $V_N=0$ almost surely.  Since every summand in $V_N$ is nonnegative,
$\mathbb E[X_n^2\mid\mathcal F_{n-1}]=0$ for every $n$, so $X_n=0$ almost surely and the claim is immediate.  Hence assume $v>0$.  For $0<\lambda<3$, the elementary inequality
\[
        e^{\lambda z}
        \le 1+\lambda z+
        \frac{\lambda^2z^2}{2(1-\lambda/3)},
        \qquad |z|\le1,
\]
implies
\[
        \mathbb E[e^{\lambda X_n}\mid\mathcal F_{n-1}]
        \le
        \exp\left(
        \frac{\lambda^2\mathbb E[X_n^2\mid\mathcal F_{n-1}]}
        {2(1-\lambda/3)}
        \right).
\]
Consequently,
\[
        W_n=\exp\left(
        \lambda S_n-
        \frac{\lambda^2}{2(1-\lambda/3)}V_n
        \right),
        \qquad n=0,\ldots,N,
\]
is a nonnegative supermartingale with $W_0=1$.  Let
\[
        \tau=\inf\{n\le N:S_n\ge x\},
        \qquad \inf\varnothing=N+1.
\]
On $\{\tau\le N\}$, we have $S_\tau\ge x$ and, because $(V_n)$ is nondecreasing,
$V_\tau\le V_N\le v$.  Moreover, $\tau\wedge N\le N$ is a bounded stopping time.  Optional stopping for the nonnegative supermartingale $(W_n)$ therefore gives
\begin{align*}
        1=W_0
        &\ge \mathbb E[W_{\tau\wedge N}] \\
        &\ge \mathbb E\!\left[W_\tau\mathbf 1\{\tau\le N\}\right] \\
        &\ge
        \exp\left(
        \lambda x-
        \frac{\lambda^2v}{2(1-\lambda/3)}
        \right)
        \Pr\{\tau\le N\}.
\end{align*}
Rearranging and using
$\{\tau\le N\}=\{\max_{n\le N}S_n\ge x\}$ yields
\[
        \Pr\left\{\max_{n\le N}S_n\ge x\right\}
        \le
        \exp\left(
        -\lambda x+
        \frac{\lambda^2v}{2(1-\lambda/3)}
        \right).
\]
Finally, choose $\lambda=x/(v+x/3)\in(0,3)$.  Then
\[
        -\lambda x+
        \frac{\lambda^2v}{2(1-\lambda/3)}
        =-\frac{x^2}{2(v+x/3)},
\]
which proves (\ref{eq:max-freedman}).
\end{proof}

\begin{lemma}[Probability of the core good events]\label{lem:good-events}
We have
\begin{equation}\label{eq:Gcore-prob}
        \Pr_\nu((\mathcal G^{\rm sto})^c)\le\beta/2,
        \qquad
        \Pr_L((\mathcal G^{\rm adv})^c)\le\beta/2.
\end{equation}
\end{lemma}

\begin{proof}
For active aggregates, enumerate the deterministic set of potential slots $(i,m)$ with $i\in[K]$ and $m=0,\ldots,H$.  Lemma~\ref{lem:adaptive-agg} with $u=L_H$ gives, for each slot,
\[
\Pr_\nu\!\left(
(i,m)\text{ completes and violates }\mathcal G_{\rm act}^{\rm sto}
\right)\le3e^{-L_H}.
\]
Therefore a union bound over at most $K(H+1)$ potential slots gives
\[
        \Pr_\nu((\mathcal G_{\rm act}^{\rm sto})^c)
        \le3K(H+1)e^{-L_H}.
\]

For the calendar estimator, let $\mathcal A_s^-$ denote the active set immediately before the action is drawn in batch $s$. This set is $\mathscr F_{s-1}$-measurable. Fix a deterministic pair $(r,i)$ and define the stopped martingale
\[
M^{\rm stop}_{r,i}
=\sum_{s=1}^r
\1\{s<\tau_{\rm fb},\ i\in\mathcal A_s^-\}
\left(
\frac{\1\{J_s=i\}Y_s^A}{p_{s,i}}-g_{s,i}
\right).
\]
The activity indicator is $\mathscr F_{s-1}$-measurable.  Conditional on the past, the bracketed increment has mean zero; when the indicator is one, its conditional moments satisfy \textup{(\ref{eq:freedman-moment-condition})} with
\[
        v_s=8/p_{s,i},\qquad c_s=4/p_{s,i},
\]
and $p_{s,i}\ge1/(2K)$.  When the indicator is zero, take $v_s=c_s=0$.  Hence Lemma~\ref{lem:freedman} applies with deterministic bounds $\bar V_r=16Kr$ and $\bar C_r=8K$.  On the event $r<\tau_{\rm fb}$ and $i\in\mathcal A_r$, the arm has been active throughout all earlier controller batches, so
\[
        M^{\rm stop}_{r,i}
        =\widehat L^A_{r,i}-\sum_{s\le r}g_{s,i}.
\]
A union bound over the $KH$ deterministic pairs $(r,i)$ therefore yields
\begin{equation}\label{eq:LA-conc-explicit}
        \left|\widehat L^A_{r,i}-\sum_{s\le r}g_{s,i}\right|
        \le8\sqrt{KrL_H}+16KL_H
        \le r w_A(r)
\end{equation}
for all relevant $(r,i)$, with probability at least $1-2KH e^{-L_H}$.
Similarly, define
\[
        M_r^{G,\rm stop}
        =\sum_{s=1}^r\1\{s<\tau_{\rm fb}\}Z_s^A.
\]
This is a stopped martingale; Lemma~\ref{lem:freedman} applies with $v_s=2,c_s=1$ when the indicator is one and zero otherwise.  On $r<\tau_{\rm fb}$ it equals $\widehat G_r-G_r$.  A union bound over $r\le H$ gives
\begin{equation}\label{eq:Ghat-conc-explicit}
        |\widehat G_r-G_r|
        \le2\sqrt{2rL_H}+2L_H=\Lambda_A(r)
\end{equation}
with probability at least $1-2H e^{-L_H}$.  Hence
\[
        \Pr_L(\mathcal G_{\rm bsc}^c)
        \le2KH e^{-L_H}+2H e^{-L_H}.
\]

For the raw stochastic losses, one batch average satisfies, conditionally on the past,
\[
        \mathbb E\!
        \left[e^{\lambda(g_{r,i}-\mu_i)}\mid\mathscr F_{r-1}\right]
        \le e^{\lambda^2/(8b)}.
\]
Define
\[
        S_{n,i}=\sum_{s=1}^n(g_{s,i}-\mu_i),
        \qquad S_{0,i}=0.
\]
Iterating the one-batch bound gives, for every $\lambda\in\mathbb R$,
\begin{align*}
\mathbb E[e^{\lambda S_{n,i}}]
\le e^{n\lambda^2/(8b)}.
\end{align*}
Consequently, for every $x>0$ and $\lambda>0$, Markov's inequality gives
\[
\Pr_\nu\{S_{r,i}\ge x\}
\le
\exp\!\left\{-\lambda x+\frac{r\lambda^2}{8b}\right\}.
\]
Optimizing at $\lambda=4bx/r$ yields
\[
        \Pr_\nu\{S_{r,i}\ge x\}
        \le \exp\!\left\{-\frac{2bx^2}{r}\right\}.
\]
Applying the same calculation to $-S_{r,i}$, taking a union bound over the two tails, and substituting $x=\sqrt{rL_H/b}$ gives
\[
        \Pr_\nu\left\{
        \left|\sum_{s=1}^r(g_{s,i}-\mu_i)\right|>
        \sqrt{\frac{rL_H}{b}}
        \right\}\le2e^{-2L_H},
\]
for each fixed pair $(r,i)$.  The same one-batch moment-generating-function bound holds with $i=J_r$ after conditioning additionally on $J_r$, because $J_r$ is selected before batch $r$ is generated; the identical argument therefore applies to every played-loss prefix.  Union-bounding over $KH+H$ prefixes gives
\[
        \Pr_\nu((\mathcal G_{\rm raw}^{\rm sto})^c)
        \le2(KH+H)e^{-2L_H}.
\]

For the count event, fix an arm $i$ and an interval $I=[a,c]\subseteq[H]$.  Write
\[
X_n=\1\{J_n=i\},
\qquad
\pi_n=\mathbb E[X_n\mid\mathscr F_{n-1}],
\]
and, for $n=a-1,\ldots,c$, define
\[
N_n=\sum_{u=a}^nX_u,
\qquad
P_n=\sum_{u=a}^n\pi_u,
\qquad
M_n(\lambda)=\exp\{\lambda N_n-(e^\lambda-1)P_n\},
\]
with empty sums at $n=a-1$, so $M_{a-1}(\lambda)=1$.  Conditional on $\mathscr F_{n-1}$, the variable $X_n$ is Bernoulli with mean $\pi_n$, and hence
\[
\mathbb E[e^{\lambda X_n}\mid\mathscr F_{n-1}]
=1+\pi_n(e^\lambda-1)
\le \exp\{\pi_n(e^\lambda-1)\}.
\]
The last inequality is $1+x\le e^x$ with $x=\pi_n(e^\lambda-1)$.  It follows that
\begin{align*}
\mathbb E[M_n(\lambda)\mid\mathscr F_{n-1}]
&=M_{n-1}(\lambda)e^{-(e^\lambda-1)\pi_n}
\mathbb E[e^{\lambda X_n}\mid\mathscr F_{n-1}]\\
&\le M_{n-1}(\lambda).
\end{align*}
Thus $(M_n(\lambda))_{n=a-1}^c$ is a nonnegative supermartingale and, by iteration, $\mathbb E M_c(\lambda)\le M_{a-1}(\lambda)=1$.  At the right endpoint, abbreviate $N=N_c=N_i^{\rm pull}(I)$ and $P=P_c=\Pi_i(I)$.  With $\lambda=\log2$,
\[
M_c(\log2)=\exp\{(\log2)N-P\}.
\]
On the event $N\ge2P+6L_H$,
\[
(\log2)N-P
\ge(2\log2-1)P+6(\log2)L_H
\ge6(\log2)L_H,
\]
because $2\log2-1>0$.  Markov's inequality therefore gives
\[
        \Pr\{N\ge2P+6L_H\}
        \le e^{-6(\log2)L_H}\mathbb E M_c(\log2)
        \le e^{-6(\log2)L_H}\le e^{-4L_H}.
\]
With $\lambda=-\log2$, one has
\[
M_c(-\log2)=\exp\{-(\log2)N+P/2\}.
\]
On $N\le P/2-6L_H$, the exponent is at least
\[
\frac{1-\log2}{2}P+6(\log2)L_H
\ge6(\log2)L_H;
\]
if $P/2-6L_H<0$, the event is empty.  The same Markov argument gives
\[
        \Pr\{N\le P/2-6L_H\}\le e^{-4L_H}.
\]
There are exactly $KH(H+1)/2$ arm--interval pairs.  Accounting for both tails and using $H+1\le2H$ when $H\ge1$ gives
\[
        \Pr_\nu((\mathcal G_{\rm count}^{\rm sto})^c)
        \le KH(H+1)e^{-4L_H}
        \le2KH^2e^{-4L_H}.
\]
For $H=0$, the interval family is empty and the same conclusion is immediate.

Substituting $e^{-L_H}=\beta/(18KT^2)$ and $H\le T$ into the displayed failure bounds gives
\[
\begin{aligned}
\Pr_\nu((\mathcal G^{\rm sto})^c)
&\le 3K(H+1)e^{-L_H}+2KH e^{-L_H}+2H e^{-L_H}\\
&\quad+2(KH+H)e^{-2L_H}+2KH^2e^{-4L_H}
\le\beta/2,
\end{aligned}
\]
and
\[
        \Pr_L((\mathcal G^{\rm adv})^c)
        \le2KH e^{-L_H}+2H e^{-L_H}
        \le\beta/2.
\]
\end{proof}

\begin{lemma}\label{lem:elim-calibration}
Assume $\mathcal G_{\rm act}^{\rm sto}$ and let $i$ be suboptimal with gap $\Delta_i>0$.  If $i$ is eliminated at active stage $m_i$, then
\begin{equation}\label{eq:stage-scale-calibration}
        \frac{\Delta_i}{8}<d_{m_i}<\frac{\Delta_i}{2},
\end{equation}
and the stored EAP gap satisfies
\begin{equation}\label{eq:Delta-tilde-calibration}
        \frac{7\Delta_i}{16}<\widetilde\Delta_i\le\frac{\Delta_i}{2}.
\end{equation}
The optimal arm is never eliminated on $\mathcal G_{\rm act}^{\rm sto}$.
\end{lemma}

\begin{proof}
The quota definition gives
\[
        \rho(bq_m)
        \le d_m\left(288^{-1/2}+288^{-1}\right)
        \le d_m/16.
\]
Hence, after the stage-$m$ release,
\begin{equation}\label{eq:stage-CI-bounds}
        \operatorname{lcb}_j\le\mu_j\le\operatorname{ucb}_j,
        \qquad
        \operatorname{lcb}_j\ge\mu_j-d_m/8,
        \qquad
        \operatorname{ucb}_j\le\mu_j+d_m/8
\end{equation}
for every active arm $j$.  Clipping preserves the first containment because it is monotone and fixes every $\mu_j\in[0,1]$.

Let $i^\star$ be optimal.  If it is active, then
\[
        u_m^{\rm elim}=\min_{j\in\calA}\operatorname{ucb}_j\ge\mu_\star,
        \qquad
        \operatorname{lcb}_{i^\star}\le\mu_\star,
\]
so it cannot satisfy the elimination inequality.  Induction over stages proves that $i^\star$ is never eliminated.

If $d_m\le\Delta_i/4$, then (\ref{eq:stage-CI-bounds}) gives
\[
        \widehat\mu_{i,m}-\widehat\mu_{i^\star,m}
        \ge\Delta_i-d_m/8>0,
\]
so $i\ne j_m$.  Moreover,
\[
\begin{aligned}
        \operatorname{lcb}_i-u_m^{\rm elim}
        &\ge
        (\mu_i-d_m/8)-(\mu_\star+d_m/8)\\
        &=\Delta_i-d_m/4
        \ge15\Delta_i/16
        >2d_m.
\end{aligned}
\]
Thus $i$ is eliminated when the first stage with $d_m\le\Delta_i/4$ completes.

At the actual elimination stage,
\[
        2d_{m_i}<\operatorname{lcb}_i-u_{m_i}^{\rm elim}
        \le\mu_i-\mu_\star=\Delta_i,
\]
so $d_{m_i}<\Delta_i/2$.  Elimination cannot occur at stage $0$, because $d_0=1$ and all gaps are at most one. Since $i$ survived the preceding completed stage, $d_{m_i-1}>\Delta_i/4$, and therefore $d_{m_i}>\Delta_i/8$.  Finally,
\[
        2\widetilde\Delta_i
        =\operatorname{lcb}_i-u_{m_i}^{\rm elim}
        \ge\Delta_i-d_{m_i}/4
        >7\Delta_i/8,
\]
while the preceding upper bound gives $2\widetilde\Delta_i\le\Delta_i$.  This proves (\ref{eq:Delta-tilde-calibration}).
\end{proof}

\begin{lemma}\label{lem:count-consequences}
Before switching to adversarial mode or reaching the horizon, the following statements hold.

\begin{enumerate}[label=\textup{(\roman*)}]
\item On $\mathcal G_{\rm count}^{\rm sto}$, let $s_m$ be the first batch of an active stage $m$. For every prefix $[s_m,r]$ of that stage, including an unfinished prefix, and every arm $i$ active throughout that prefix,
\begin{equation}\label{eq:stage-batch-count}
        N_i^{\rm pull}([s_m,r])\le4q_m+30L_H.
\end{equation}

\item Every activated EAP phase $e$ of arm $i$ contains at most
\begin{equation}\label{eq:phase-audit-count}
        N_e^{\rm audit}\le U_e\le5(M_i+1)
\end{equation}
audited batches, deterministically.

\item Let $F_i(r)$ be the number of fires of arm $i$ before a prefix ending at $r$, and let $C_i(r)$ be the number of phases activated by that prefix.  Then
\begin{equation}\label{eq:eap-phase-count-with-fires}
        C_i(r)\le a_{\max}(H)+2F_i(r)+1.
\end{equation}
Consequently, before the $E_0$-th fire its index is at most $a_{\max}(H)+2E_0$, and on $\mathcal G_{\rm ctr}^{\rm sto}$,
\begin{equation}\label{eq:eap-phase-count-safe}
        C_i(H)\le P_H=a_{\max}(H)+2E_0+1.
\end{equation}
\end{enumerate}
\end{lemma}

\begin{proof}
Every active stage starts with empty queues because the unused overshoot is discarded at the preceding stage boundary.  During a fixed stage all active arms have the same conditional sampling probability. For part~\textup{(i)}, the stage contains at least two active arms, so its quota-completion rule remains enabled.  Fix any prefix $[s_m,r]$ of stage $m$.  If the stage has not completed by $r$, at least one active arm has fewer than $q_m$ batches on this prefix; if $r$ is the completion batch, the last deficient arm has exactly $q_m$ batches.  Let $P_m(r)$ be the common predictable mass of an active arm on $[s_m,r]$.  The lower side of (\ref{eq:Gcount-sto}) applied to that deficient arm gives
\[
        P_m(r)/2-6L_H\le q_m,
        \qquad\text{hence}\qquad P_m(r)\le2q_m+12L_H.
\]
The upper side of (\ref{eq:Gcount-sto}), now applied to any active arm $i$, yields
\[
        N_i^{\rm pull}([s_m,r])\le2P_m(r)+6L_H\le4q_m+30L_H.
\]
This proves \textup{(i)}.

For \textup{(ii)}, the algorithm forces a fire as soon as the audit counter reaches $U_e$.  Since $m_e=p_eN_e\le M_i+1$,
\[
        U_e=\lceil4m_e\rceil
        \le4(M_i+1)+1
        \le5(M_i+1).
\]

For \textup{(iii)}, write $a_\ell$ for the level of the $\ell$-th phase, so that $N_\ell=2^{a_\ell}N_i^{\rm init}$.  Let $C_{\ell-1}$ be the number of preceding clean phases and let $F'_{\ell-1}$ be the number of preceding fires strictly above the floor.  The update rule gives
\[
        a_\ell=C_{\ell-1}-F'_{\ell-1}.
\]
Before level $a$ can first be activated, a clean phase must have completed at every level $0,\ldots,a-1$.  These disjoint phases consume at least
\[
        N_i^{\rm init}\sum_{j=0}^{a-1}2^j\ge2^a-1
\]
calendar batches, so $a_\ell\le a_{\max}(H)$.  If $F_{\ell-1}$ counts all preceding fires, including floor fires, then
\begin{align*}
        \ell-1
        &=C_{\ell-1}+F_{\ell-1}\\
        &=a_\ell+F'_{\ell-1}+F_{\ell-1}\\
        &\le a_{\max}(H)+2F_{\ell-1}.
\end{align*}
This proves both phase-count conclusions.
\end{proof}

\begin{definition}\label{def:eap-filtration}
Fix a potential slot $e=(i,\ell)$.  Let $A_e$ be the event that, at the beginning of a stochastic-controller batch, slot $e$ becomes the current phase of arm $i$ and receives its first calendar batch.  On $A_e$, let $\sigma_e\le H$ be that batch and set
\[
        \mathcal H_e^-:=\mathscr F_{\sigma_e-1},
        \qquad
        \bar N_e:=\min\{N_e,H-\sigma_e+1\}.
\]

Define
\[
        Q_e^{\rm AT}:=2+\left\lceil\frac{U_e}{q_e}\right\rceil.
\]
At phase initialization draw fresh independent noises
\[
        \eta_e\sim\Lap\!\left(\frac2{b\eps_S}\right),
        \qquad
        \xi_{e,1},\ldots,\xi_{e,Q_e^{\rm AT}}
        \stackrel{\rm iid}{\sim}\Lap\!\left(\frac4{b\eps_S}\right),
\]
and define
\[
        \mathcal H_e^+:=\mathcal H_e^-\vee
        \sigma(\eta_e,\xi_{e,1},\ldots,\xi_{e,Q_e^{\rm AT}}),
        \qquad
        \mathcal N_e^{\rm AT}:=|\eta_e|+\max_{j\le Q_e^{\rm AT}}|\xi_{e,j}|.
\]
For $1\le\kappa\le \bar N_e$, let
\[
        r_{e,\kappa}=\sigma_e+\kappa-1,
        \qquad
        \mathcal F^+_{e,0}=\mathcal H_e^+,
        \qquad
        \mathcal F^+_{e,\kappa}=\mathcal H_e^+\vee\mathscr F_{r_{e,\kappa}}.
\]
Let $\rho_e$ be the first local batch at which the phase returns $\top$ or reaches the overflow audit count $U_e$.  Let $\zeta_e$ be the first external termination time, with value $\infty$ if none occurs.  Set
\begin{equation}\label{eq:eap-actual-stop}
        \tau_e=\min\{\rho_e,\bar N_e,\zeta_e\}.
\end{equation}

On $A_e^c$, use the convention $\sigma_e=H+1$, $\mathcal H_e^-=\mathcal H_e^+=\mathscr F_H$, and set all slot variables, including $N_e,\bar N_e,m_e,p_e,q_e,U_e,Q_e^{\rm AT},\tau_e,$ and $\mathcal N_e^{\rm AT}$, to zero. 
\end{definition}

\begin{lemma}\label{lem:eap-stochastic-fire}
Fix a potential EAP phase $e=(i,\ell)$.  Conditional on $\mathcal H_e^-$, suppose that the phase is activated and its frozen reference satisfies
\[
        \widetilde\ell_i^{\rm ref}\le\mu_i.
\]
Then
\begin{equation}\label{eq:conditional-eap-fire}
        \Pr_\nu\{e\text{ fires}\mid\mathcal H_e^-\}
        \le\rho_0=\frac1{256}.
\end{equation}
\end{lemma}

\begin{proof}
Condition on $\mathcal H_e^-$ and abbreviate
\[
        a=\widetilde\ell_i^{\rm ref},\qquad
        \delta=\widetilde\Delta_i,\qquad
        m=p_eN_e,
\]
\[
        q=\left\lceil\frac{\delta m}{64}\right\rceil,
        \qquad U=\lceil4m\rceil,
        \qquad \theta=\frac{\delta m}{4}.
\]
The invariant and quota definition imply
\[
        b\delta^2m\ge C_M,\qquad
        b\eps_S\delta m\ge C_M\Lambda_i,
        \qquad m\ge\frac{C_M}{\delta},
        \qquad \Lambda_i=1+\log\frac{512}{\delta}.
\]
In particular,
\[
        q\le\frac{\delta m}{32},\qquad U\le5m,
        \qquad Q_e^{\rm AT}\le\frac{512}{\delta}\le e^{\Lambda_i-1}.
\]

For every audit that actually occurs, let $r_j$ be its batch and put $Z_j=a-g_{r_j,i}$.  Since $a\le\mu_i$, by Hoeffding's lemma,
\[
        \mathbb E_\nu[e^{\lambda Z_j}\mid\mathscr{F}_{r_{j}-1}]
        \le e^{\lambda^2/(8b)},\qquad \lambda>0.
\]
The associated exponential supermartingale and Ville's inequality give, with $x=\delta m/8$,
\begin{align*}
\Pr_\nu\!\left\{
\max_{n\le U}\sum_{j=1}^nZ_j\ge x
\middle|\mathcal H_e^-
\right\}
&\le\inf_{\lambda>0}
\exp\!\left(-\lambda x+\frac{U\lambda^2}{8b}\right)\\
&=\exp\!\left(-\frac{2bx^2}{U}\right)
\le\exp\!\left(-\frac{b\delta^2m}{160}\right).
\end{align*}

The AboveThreshold noises satisfy, by Lemma~\ref{lem:svt},
\[
\Pr\!\left\{\eta_e<-\frac{\delta m}{32}\right\}
\le\frac12e^{-b\eps_S\delta m/64},
\]
and
\[
\Pr\!\left\{
\max_{j\le Q_e^{\rm AT}}\xi_{e,j}>\frac{\delta m}{32}
\right\}
\le\frac{Q_e^{\rm AT}}{2}e^{-b\eps_S\delta m/128}.
\]
Outside these noise events and the preceding raw-residual event, every submitted query is at most $5\delta m/32$, whereas the noisy threshold is at least $7\delta m/32$; hence AboveThreshold cannot emit $\top$.

For overflow, extend the audit indicators after phase termination by fresh independent Bernoulli$(p_e)$ variables up to the scheduled length $N_e$, and let $S$ be their total. While the phase remains active, its audit probability conditional on the full preceding history is exactly $p_e$; the appended indicators have the same property. Thus, conditional on $\mathcal H_e^-$, one has $S\sim\operatorname{Binom}(N_e,p_e)$ with mean $m=p_eN_e$. Moreover, $N_e^{\rm audit}\le S$ pathwise. For any $\lambda>0$, the exponential Markov inequality gives
\begin{align*}
\Pr_\nu\{N_e^{\rm audit}\ge U\mid\mathcal H_e^-\}
&\le \Pr_\nu\{S\ge U\mid\mathcal H_e^-\}\\
&\le e^{-\lambda U}\mathbb E_\nu[e^{\lambda S}\mid\mathcal H_e^-]\\
&=e^{-\lambda U}(1-p_e+p_e e^\lambda)^{N_e}\\
&\le\exp\!\left(-\lambda U+m(e^\lambda-1)\right),
\end{align*}
where the last inequality uses $1+y\le e^y$. Taking $\lambda=\log4$ and using $U=\lceil4m\rceil\ge4m$ yields
\begin{align*}
\Pr_\nu\{N_e^{\rm audit}\ge U\mid\mathcal H_e^-\}
&\le\exp(-U\log4+3m)\\
&\le\exp\!\left(-(4\log4-3)m\right)\\
&\le e^{-m},
\end{align*}
since $4\log4-3>1$.
Consequently,
\[
\Pr_\nu\{e\text{ fires}\mid\mathcal H_e^-\}
\le e^{-b\delta^2m/160}
+\frac12e^{-b\eps_S\delta m/64}
+\frac{Q_e^{\rm AT}}{2}e^{-b\eps_S\delta m/128}
+e^{-m}.
\]
Using $C_M=2048$ and $Q_e^{\rm AT}\le e^{\Lambda_i-1}$ makes the right-hand side at most $1/256$.
\end{proof}

\begin{lemma}\label{lem:eap-counter-safety}\label{lem:no-false-eap}
With $E_0=\lceil2L_H\rceil$ and $\rho_0=1/256$,
\begin{equation}\label{eq:eap-counter-failure}
        \Pr_\nu\!\left(
        (\mathcal G_{\rm ctr}^{\rm sto})^c
        \cap\mathcal G_{\rm act}^{\rm sto}
        \right)
        \le K(3e\rho_0)^{E_0}
        \le\frac{\beta}{2}.
\end{equation}
\end{lemma}

\begin{proof}
For an eliminated arm $i$, let
\[
        \mathcal B_i^{\rm ref}
        =\{\widetilde\ell_i^{\rm ref}\le\mu_i\}.
\]
This event is measurable at elimination, and $\mathcal G_{\rm act}^{\rm sto}$ implies $\mathcal B_i^{\rm ref}$ whenever arm $i$ is eliminated.

By Lemma~\ref{lem:count-consequences}, if the $E_0$-th fire occurs, it occurs among the first
\[
        n_0=a_{\max}(H)+2E_0\le3E_0
\]
activated phase slots.  Here $a_{\max}(H)\le E_0$ follows directly from $H\le T$, $K\ge2$, $T\ge K$, $\beta=T^{-1}$, and the definitions of $a_{\max}(H),L_H,E_0$.  Put the fire indicator equal to zero for an inactive slot.  Lemma~\ref{lem:eap-stochastic-fire} and repeated conditioning show that, for every fixed set of $E_0$ slots, the probability that all those slots fire, jointly with $\mathcal B_i^{\rm ref}$, is at most $\rho_0^{E_0}$.  Therefore
\[
\Pr_\nu\{E_i\ge E_0,\mathcal B_i^{\rm ref}\}
\le\binom{n_0}{E_0}\rho_0^{E_0}
\le\left(\frac{en_0\rho_0}{E_0}\right)^{E_0}
\le(3e\rho_0)^{E_0}.
\]
A union bound over arms proves the first inequality.  Since $3e/256<e^{-1}$ and $E_0\ge2L_H$,
\[
        K(3e\rho_0)^{E_0}
        \le Ke^{-2L_H}
        \le\frac\beta2.
\]
\end{proof}

\begin{lemma}\label{lem:envelope-order}
The quantity $\mathfrak B_H$ in (\ref{eq:prefix-envelope-def}) satisfies
\begin{equation}\label{eq:envelope-order}
        \mathfrak B_H=O(L_H^2\sqrt{KH}).
\end{equation}
\end{lemma}

\begin{proof}
From (\ref{eq:quota}),
\[
        d_mq_m
        \le d_m+288L_H\left(\frac1{bd_m}+\frac1{b\eps_S}\right).
\]
For $m\le m(\alpha)$,
\[
        \sum_m d_m\le2,
        \qquad
        \sum_m d_m^{-1}=O(\alpha^{-1}),
        \qquad
        m(\alpha)+1=O(L_H),
\]
because $\log(1/\alpha)=O(\log(\max\{H,2\}))=O(L_H)$ on the grid and $b\eps_S\ge1$.  Therefore
\[
        \mathfrak A_H(\alpha)
        =O\left(\frac{L_H}{b\alpha}+L_H^2\right).
\]
Since $P_H=O(L_H)$, $\Lambda_\alpha=O(L_H)$ on $\mathcal D_H$, and $b\eps_S\ge1$,
\[
        \mathfrak E_H(\alpha)
        =O\left(
        \frac{L_H}{b\alpha}
        +\frac{L_H^2}{b\eps_S}+L_H
        \right)
        =O\left(\frac{L_H}{b\alpha}+L_H^2\right).
\]
Choose a grid point within a factor of two of $\min\{1,\sqrt{K/H}\}$.  Then
\[
        \mathfrak B_H
        \le O\left(L_H^2\sqrt{KH}+KL_H^2\right).
\]
If $H\ge K$, the second term is at most $L_H^2\sqrt{KH}$; if $H<K$, the defining truncation gives $\mathfrak B_H\le H\le\sqrt{KH}$.  This proves (\ref{eq:envelope-order}).
\end{proof}

\begin{lemma}\label{lem:prefix-regret}
On
\[
        \mathcal G_{\rm act}^{\rm sto}
        \cap\mathcal G_{\rm count}^{\rm sto}
        \cap\mathcal G_{\rm ctr}^{\rm sto},
\]
for every batch $r$ before switching to adversarial mode,
\begin{equation}\label{eq:prefix-pseudo-regret}
        \sum_{s=1}^r\Delta_{J_s}\le\mathfrak B_H.
\end{equation}
\end{lemma}

\begin{proof}
Fix $\alpha\in\mathcal D_H$.  Batches allocated to arms with $\Delta_i\le\alpha$ contribute at most $H\alpha$.

Consider an arm with $\Delta_i>\alpha$. An optimal arm remains active, so every active stage containing $i$ has at least two active arms. By Lemma~\ref{lem:elim-calibration}, every active stage in which it is pulled has $\Delta_i<8d_m$.  Lemma~\ref{lem:count-consequences} therefore gives
\[
\begin{aligned}
\Delta_iN_i^{\rm act}(r)
&\le\sum_{m\le m(\alpha)}8d_m(4q_m+30L_H)\\
&\le\mathfrak A_H(\alpha).
\end{aligned}
\]
After elimination, (\ref{eq:Delta-tilde-calibration}) gives
$\widetilde\Delta_i>7\Delta_i/16$.  On
$\mathcal G_{\rm ctr}^{\rm sto}$, Lemma~\ref{lem:count-consequences}
and the hard audit cap give
\[
        N_i^{\rm audit}(r)
        \le5P_H(M_i+1).
\]
For $\Delta_i>\alpha$,
\[
\begin{aligned}
\Delta_i(M_i+1)
&\le2+C_M\left(
\frac{\Delta_i}{b\widetilde\Delta_i^2}
+\frac{\Delta_i\Lambda_i}{b\eps_S\widetilde\Delta_i}
+\frac{\Delta_i}{\widetilde\Delta_i}
\right)\\
&\le2+C_M\left(
\frac{256}{49b\alpha}
+\frac{16\Lambda_\alpha}{7b\eps_S}
+\frac{16}{7}
\right).
\end{aligned}
\]
Consequently,
\[
        \Delta_iN_i^{\rm audit}(r)
        \le\mathfrak E_H(\alpha).
\]
Summing the active and audit contributions over at most $K$ large-gap arms yields
\[
        \sum_{s=1}^r\Delta_{J_s}
        \le H\alpha+K\{\mathfrak A_H(\alpha)+\mathfrak E_H(\alpha)\}.
\]
Taking the minimum over $\alpha\in\mathcal D_H$ and using the trivial bound by $H$ proves (\ref{eq:prefix-pseudo-regret}).
\end{proof}

\begin{lemma}\label{lem:bsc-stochastic-safety}
On
\[
        \mathcal G_{\rm act}^{\rm sto}
        \cap\mathcal G_{\rm bsc}
        \cap\mathcal G_{\rm raw}^{\rm sto}
        \cap\mathcal G_{\rm count}^{\rm sto}
        \cap\mathcal G_{\rm ctr}^{\rm sto},
\]
the running benchmark satisfies, for every pre-switch batch $r$,
\begin{equation}\label{eq:benchmark-stochastic-bounds}
        \mu_\star\le u_r\le\mu_\star+\frac{49}{16}w_A(r),
\end{equation}
and all three tests in $\BSC(r)$ pass.
\end{lemma}

\begin{proof}
For every active arm,
\[
        |\widehat\nu^A_{r,i}-\mu_i|
        \le w_A(r)+\sqrt{\frac{L_H}{br}}
        \le\frac{17}{16}w_A(r).
\]
The pull-based confidence interval contains $\mu_i$.  Moreover,
\[
        \widehat\nu^A_{r,i}+2w_A(r)
        \ge\mu_i+\frac{15}{16}w_A(r),
\]
so every batch-wise UCB candidate, and hence every running batch-wise UCB, is at least $\mu_i$.  Since every historical pull-based or batch-wise candidate used in the running minimum is at least the mean of its arm, $u_r\ge\mu_\star$.  The optimal arm remains active by Lemma~\ref{lem:elim-calibration}, and its current calendar candidate gives
\[
        u_r\le\widehat\nu^A_{r,i^\star}+2w_A(r)
        \le\mu_\star+\frac{49}{16}w_A(r),
\]
which proves (\ref{eq:benchmark-stochastic-bounds}).

The coherence test passes because
\[
        \widehat\nu^A_{r,i}
        \in[\mu_i-17w_A(r)/16,\mu_i+17w_A(r)/16]
        \subseteq
        [\operatorname{lcb}_i-2w_A(r),
        \operatorname{ucb}_i+2w_A(r)].
\]
For the active-comparator test,
\[
        r u_r-\widehat L^A_{r,i}
        =r(u_r-\widehat\nu^A_{r,i})
        \le\frac{66}{16}r w_A(r)
        <\Lambda_{\rm cmp}(r).
\]
Finally,
\begin{align*}
        \widehat G_r-r u_r
        &=(\widehat G_r-G_r)
        +\sum_{s=1}^r(g_{s,J_s}-\mu_{J_s})
        +\sum_{s=1}^r\Delta_{J_s}
        +r(\mu_\star-u_r)\\
        &\le \Lambda_A(r)+\sqrt{\frac{rL_H}{b}}+\mathfrak B_H
        =\Gamma_r,
\end{align*}
where Lemma~\ref{lem:prefix-regret} controls the third term and $u_r\ge\mu_\star$ makes the last term nonpositive.  Thus the cumulative test also passes.
\end{proof}

\begin{theorem}[Low probability of false switch in stochastic environment]\label{thm:stochastic-safety}
For the stochastic safety event in~(\ref{eq:Gsafe-def}),
\begin{equation}\label{eq:Gsafe-prob}
        \Pr_\nu(\mathcal G_{\rm safe}^{\rm sto})\ge1-\beta,
\end{equation}
and on $\mathcal G_{\rm safe}^{\rm sto}$ the algorithm never enters adversarial mode:
\begin{equation}\label{eq:no-switch-on-safe}
        \kappa_{\rm sw}=H+1.
\end{equation}
\end{theorem}

\begin{proof}
Lemma~\ref{lem:good-events} and Lemma~\ref{lem:eap-counter-safety} give
\[
\begin{aligned}
\Pr_\nu((\mathcal G_{\rm safe}^{\rm sto})^c)
&\le\Pr_\nu((\mathcal G^{\rm sto})^c)
+\Pr_\nu\!\left(
(\mathcal G_{\rm ctr}^{\rm sto})^c
\cap\mathcal G_{\rm act}^{\rm sto}
\right)\\
&\le\beta.
\end{aligned}
\]
On $\mathcal G_{\rm safe}^{\rm sto}$, suppose that a first switching batch exists.  It cannot be an EAP switch, by $\mathcal G_{\rm ctr}^{\rm sto}$.  Immediately before a possible BSC switch, all EAP counters are below $E_0$, so Lemmas~\ref{lem:prefix-regret} and \ref{lem:bsc-stochastic-safety} imply that the BSC call returns \textsf{pass}.  This is a contradiction.  Hence $\kappa_{\rm sw}=H+1$.
\end{proof}

\begin{lemma}\label{lem:bsc-lift}
On $\mathcal G_{\rm bsc}$, if $\BSC(r)$ returns \textsf{pass}, then for every $i\in\mathcal A_r$,
\begin{align}
        \bar g_{r,i}&\in
        [\operatorname{lcb}_i-3w_A(r),
        \operatorname{ucb}_i+3w_A(r)],
        \label{eq:true-bsc-active}\\
        r u_r-\sum_{s\le r}g_{s,i}
        &\le6r w_A(r),
        \label{eq:true-bsc-comparator}\\
        G_r-r u_r
        &\le\mathfrak B_H+2\Lambda_{\rm noise}(r).
        \label{eq:true-bsc-cum}
\end{align}
\end{lemma}

\begin{proof}
The coherence claim follows by adding the realized importance-weighted estimation error $w_A(r)$ to the private interval test.  The active-comparator test and (\ref{eq:LA-conc-explicit}) give
\[
        r u_r-\sum_{s\le r}g_{s,i}
        \le5r w_A(r)+r w_A(r).
\]
The cumulative test gives $\widehat G_r-r u_r\le\mathfrak B_H+\Lambda_{\rm noise}(r)$, and $|\widehat G_r-G_r|\le\Lambda_A(r)\le\Lambda_{\rm noise}(r)$, proving (\ref{eq:true-bsc-cum}).
\end{proof}

\begin{lemma}\label{lem:eap-margin}
When an arm $i$ is eliminated by Algorithm~\ref{alg:activeupdate},
\begin{equation}\label{eq:eap-margin-proved}
        \widetilde\ell_i^{\rm ref}-\widetilde v_i
        \ge\frac98\widetilde\Delta_i.
\end{equation}
\end{lemma}

\begin{proof}
The algorithm stores
\[
        2\widetilde\Delta_i
        =\operatorname{lcb}_i-u_m^{\rm elim},
        \qquad
        \widetilde\ell_i^{\rm ref}=\operatorname{lcb}_i.
\]
After removing the eliminated arms it updates the running benchmark by a minimum, so $\widetilde v_i=u_r\le u_m^{\rm elim}$.  Therefore
\[
        \widetilde\ell_i^{\rm ref}-\widetilde v_i
        \ge\operatorname{lcb}_i-u_m^{\rm elim}
        =2\widetilde\Delta_i\ge\frac98\widetilde\Delta_i.
\]
\end{proof}

\begin{lemma}\label{lem:private-eap-phase}
Fix an activated EAP phase $e=(i,\ell)$ and a fixed oblivious batch-average loss table, and abbreviate
\[
        p=p_e,\quad N=N_e,\quad \bar N=\bar N_e,\quad
        m=pN,\quad
        \Delta=\widetilde\Delta_i,\quad
        a=\widetilde\ell_i^{\rm ref},\quad
        v=\widetilde v_i,\quad
        \tau=\tau_e.
\]
Suppose
\begin{equation}\label{eq:eap-margin-assumption}
        a-v\ge \frac98\Delta.
\end{equation}
Then we have
\begin{equation}\label{eq:eap-phase-size-condition}
        \mathbb E[\mathcal N_e^{\rm AT}\mid\mathcal H_e^-]+q_e
        \le \frac18\Delta m.
\end{equation}
Define 
\begin{equation}\label{eq:phase-contribution-def}
        R_e
        =\sum_{\kappa=1}^{\tau}
        \bigl(v-g_{r_{e,\kappa},i}\bigr).
\end{equation}

It satisfies
\begin{equation}\label{eq:eap-phase-main}
        \mathbb E[R_e\mid\mathcal H_e^-]
        \le
        \frac38\Delta N
        -\frac98\Delta\,\mathbb E[\tau\mid\mathcal H_e^-].
\end{equation}
\end{lemma}

\begin{proof}
For local time $\kappa$, define
\[
        A_\kappa=\1\{J_{r_{e,\kappa}}=i\},
        \qquad
        h_\kappa=a-g_{r_{e,\kappa},i},
        \qquad
        Q_n=\sum_{\kappa=1}^{n}A_\kappa h_\kappa,
        \qquad 0\le n\le \bar N.
\]
Because the loss table is oblivious, $h_\kappa$ is predictable once the phase start is fixed.  Also $a,g_{r,i}\in[0,1]$, so $|h_\kappa|\le1$.

Since $m\ge M_i\ge C_M/\Delta$, one has $m\ge1$ and
\[
        Q_e^{\rm AT}\le3+\frac{4m+1}{\Delta m/64}
        \le\frac{512}{\Delta}.
\]
For $Z\sim\Lap(s)$, $\mathbb E|Z|=s$ and
$\mathbb E\max_{j\le Q}|Z_j|\le s(1+\log(2Q))$.  Consequently, with $\Lambda_e=1+\log(512/\Delta)$,
\begin{equation}\label{eq:eap-noise-mean}
        \mathbb E[\mathcal N_e^{\rm AT}\mid\mathcal H_e^-]
        \le\frac{8\Lambda_e}{b\eps_S}.
\end{equation}
Moreover,
\[
        q_e\le\frac{\Delta m}{64}+1,
        \qquad
        \Delta m\ge C_M,
        \qquad
        \Delta m\ge\frac{C_M\Lambda_e}{b\eps_S}.
\]
For $C_M=2048$ these inequalities prove (\ref{eq:eap-phase-size-condition}).

We next control the stopped prefix pathwise.  After a $\bot$ checkpoint, the raw accumulator is at most $\theta_e+\mathcal N_e^{\rm AT}$.  Before the next checkpoint fewer than $q_e$ new audits occur, and a first checkpoint contains at most $q_e$ audits.  Therefore
\begin{equation}\label{eq:Qstop}
        Q_\tau
        \le \theta_e+\mathcal N_e^{\rm AT}+q_e.
\end{equation}

Now define the stopped-difference process, for $n=0,\ldots,\bar N$,
\begin{equation}\label{eq:eap-stopped-martingale}
        M_n
        =\sum_{\kappa=1}^{n}
        \1\{\tau\ge\kappa\}(A_\kappa-p)h_\kappa,
        \qquad M_0=0.
\end{equation}
By Definition~\ref{def:eap-filtration}, on $\{\tau\ge\kappa\}$ the phase is active and
\[
        \mathbb E[A_\kappa\mid\mathcal F^+_{e,\kappa-1}]=p.
\]
Consequently,
\begin{align*}
\mathbb E[M_\kappa-M_{\kappa-1}\mid\mathcal F^+_{e,\kappa-1}]
&=\1\{\tau\ge\kappa\}h_\kappa
  \mathbb E[A_\kappa-p\mid\mathcal F^+_{e,\kappa-1}]\\
&=0.
\end{align*}
Thus $(M_n)_{n=0}^{\bar N}$ is a bounded martingale.  Conditional on $\mathcal H_e^+$, the available horizon $\bar N$ is deterministic.  At that terminal index,
\[
        M_{\bar N}
        =Q_\tau-p\sum_{\kappa=1}^{\tau}h_\kappa.
\]
Taking conditional expectation given $\mathcal H_e^+$ gives
\begin{equation}\label{eq:optional-eap}
        \mathbb E[Q_\tau\mid\mathcal H_e^+]
        =p\,\mathbb E\!\left[
        \sum_{\kappa=1}^{\tau}(a-g_{r_{e,\kappa},i})
        \,\middle|\,\mathcal H_e^+\right].
\end{equation}
This is the finite-horizon stopped-martingale identity.  The martingale is stopped at the actual phase duration, while the threshold and phase-size condition continue to use the scheduled length $N$; a shorter available horizon can only reduce the number of possible increments.

Average (\ref{eq:optional-eap}) over the phase noises and combine it with (\ref{eq:Qstop}) and (\ref{eq:eap-phase-size-condition}):
\[
\mathbb E\!\left[
\sum_{\kappa=1}^{\tau}(a-g_{r_{e,\kappa},i})
\,\middle|\,\mathcal H_e^-\right]
\le
\frac{\theta_e+\mathbb E[\mathcal N_e^{\rm AT}\mid\mathcal H_e^-]+q_e}{p}
\le\frac38\Delta N.
\]
Finally,
\[
        R_e
        =\sum_{\kappa=1}^{\tau}(a-g_{r_{e,\kappa},i})+(v-a)\tau,
\]
and (\ref{eq:eap-margin-assumption}) gives $v-a\le-9\Delta/8$.  This proves (\ref{eq:eap-phase-main}).
\end{proof}

\begin{lemma}\label{lem:eap-telescope}
Fix an arm $i$. For each deterministic index $\ell\in[H]$, let $e_\ell=(i,\ell)$ be its potential EAP slot. Let
\[
        C_i=\sum_{\ell=1}^{H}\1_{A_{e_\ell}}
\]
be the number of activated phases. For an activated phase, let $R_\ell$ be defined in (\ref{eq:phase-contribution-def}), $N_\ell$ its scheduled length, and $\tau_\ell$ its actual duration; for an inactive slot set $R_\ell=N_\ell=\tau_\ell=0$.  Suppose (\ref{eq:eap-margin-assumption}) holds.  Let $N_i^{\rm init}$ be the floor phase length and $\Delta=\widetilde\Delta_i$, with both set to zero if arm $i$ is never eliminated. Then
\begin{equation}\label{eq:eap-telescope-bound}
        \mathbb E\!\left[\sum_{\ell=1}^{C_i}R_\ell\right]
        \le\frac98E_0\mathbb E\!\left[\Delta N_i^{\rm init}\1\{C_i\ge1\}\right].
\end{equation}
In particular,
\begin{equation}\label{eq:eap-telescope-unconditional}
        \mathbb E\!\left[\sum_{\ell=1}^{C_i}R_\ell\right]
        \le3E_0\mathbb E\!\left[\Delta N_i^{\rm init}\1\{C_i\ge1\}\right].
\end{equation}
\end{lemma}

\begin{proof}
The contribution vanishes on paths with $C_i=0$. For every deterministic $\ell\le H$, write
\[
        \mathcal H_\ell^-=\mathcal H_{e_\ell}^-,
        \qquad
        \Phi_\ell=\frac34\Delta N_\ell,
\]
where the inactive-slot values are those of Definition~\ref{def:eap-filtration}; in particular $R_\ell=N_\ell=\tau_\ell=\Phi_\ell=0$ when $A_{e_\ell}$ fails.  Define the clean, fire, floor-fire, and terminal events to be empty for an inactive slot.  Since $A_{e_\ell}=\{\ell\le C_i\}$ and $A_{e_\ell}\in\mathcal H_{e_\ell}^-$ by Definition~\ref{def:eap-filtration}, the indicator $\1\{\ell\le C_i\}$ is $\mathcal H_\ell^-$-measurable.  For each activated phase, Lemma~\ref{lem:private-eap-phase} gives
\begin{equation}\label{eq:eap-cond-main}
        \mathbb E[R_\ell\mid\mathcal H_\ell^-]
        \le
        \frac38\Delta N_\ell
        -\frac98\Delta\,\mathbb E[\tau_\ell\mid\mathcal H_\ell^-].
\end{equation}

Classify a phase by whether a subsequent EAP phase for arm $i$ receives at least one batch.  Let $C_\ell$ be the event that the phase completes cleanly and the subsequent phase starts, let $F_\ell$ be the event that the phase fires and the subsequent phase starts, and let $T_\ell$ be the complementary terminal event.  Thus $T_\ell$ includes horizon termination, a switch triggered by another certificate, a fire that raises the error counter to $E_0$, and every tie in which no next phase starts.  Fire has precedence over clean at a scheduled endpoint.  Hence $C_\ell,F_\ell,T_\ell$ are disjoint and form a partition.  Let
\[
        F_\ell^0=F_\ell\cap\{N_\ell=N_i^{\rm init}\}.
\]
On $C_\ell$, $N_{\ell+1}=2N_\ell$; on a nonterminal fire above the floor, $N_{\ell+1}=N_\ell/2$; on a nonterminal fire at the floor, $N_{\ell+1}=N_\ell$; and on $T_\ell$ set $\Phi_{\ell+1}=0$.  Therefore
\begin{align}
\mathbb E[\Phi_{\ell+1}-\Phi_\ell\mid\mathcal H_\ell^-]
&=\frac34\Delta N_\ell\Pr(C_\ell\mid\mathcal H_\ell^-)
 -\frac38\Delta N_\ell\Pr(F_\ell\setminus F_\ell^0\mid\mathcal H_\ell^-)\nonumber\\
&\quad
 -\frac34\Delta N_\ell\Pr(T_\ell\mid\mathcal H_\ell^-).
\label{eq:eap-potential-exp}
\end{align}
Moreover,
\[
        \mathbb E[\tau_\ell\mid\mathcal H_\ell^-]
        \ge N_\ell\Pr(C_\ell\mid\mathcal H_\ell^-).
\]
Using $\Pr(C_\ell)+\Pr(F_\ell\setminus F_\ell^0)+\Pr(F_\ell^0)+\Pr(T_\ell)=1$ in (\ref{eq:eap-cond-main})--(\ref{eq:eap-potential-exp}) yields
\begin{equation}\label{eq:eap-cond-potential}
\begin{aligned}
&\mathbb E[R_\ell+\Phi_{\ell+1}-\Phi_\ell\mid\mathcal H_\ell^-]\\
&\quad\le
\frac38\Delta N_i^{\rm init}\Pr(F_\ell^0\mid\mathcal H_\ell^-)
-\frac38\Delta N_\ell\Pr(T_\ell\mid\mathcal H_\ell^-)\\
&\quad\le
\frac38\Delta N_i^{\rm init}\Pr(F_\ell^0\mid\mathcal H_\ell^-).
\end{aligned}
\end{equation}

Using these deterministic potential-slot variables, take expectations in (\ref{eq:eap-cond-potential}) and sum over the deterministic range $\ell=1,\ldots,H$.  The tower property gives
\begin{align*}
&\mathbb E\!\left[
\sum_{\ell=1}^{C_i}
(R_\ell+\Phi_{\ell+1}-\Phi_\ell)
\right]\\
&\qquad\le
\frac38\mathbb E\!\left[
\Delta N_i^{\rm init}\sum_{\ell=1}^{C_i}\1_{F_\ell^0}
\right].
\end{align*}
The potentials telescope:
\[
        \sum_{\ell=1}^{C_i}(\Phi_{\ell+1}-\Phi_\ell)
        =\Phi_{C_i+1}-\Phi_1=-\Phi_1,
        \qquad \Phi_{C_i+1}=0.
\]
Every floor fire increments the EAP error counter, and a switch occurs after at most $E_0$ fires, so
\[
        \sum_{\ell=1}^{C_i}\1_{F_\ell^0}\le E_0.
\]
Since $\Phi_1=(3/4)\Delta N_i^{\rm init}\1\{C_i\ge1\}$ and $E_0\ge1$,
\begin{align*}
\mathbb E\!\left[
\sum_{\ell=1}^{C_i}R_\ell
\right]
&\le \mathbb E[\Phi_1]
 +\frac38E_0\mathbb E\!\left[\Delta N_i^{\rm init}\1\{C_i\ge1\}\right]\\
&\le \frac98E_0\mathbb E\!\left[\Delta N_i^{\rm init}\1\{C_i\ge1\}\right].
\end{align*}
This proves (\ref{eq:eap-telescope-bound}), and the looser (\ref{eq:eap-telescope-unconditional}) follows immediately.
\end{proof}

\begin{lemma}\label{lem:eap-initial-scale}
If $\mathcal G_{\rm act}^{\rm sto}$ holds and a suboptimal arm $i$ is eliminated in a stochastic instance, then
\begin{equation}\label{eq:eap-Ninit-sto}
        b\Delta_i(M_i+1)
        \le O\!\left(
        \frac1{\Delta_i}
        +\frac{1+\log(1/\Delta_i)}{\eps_0}
        \right).
\end{equation}
For arbitrary oblivious losses with $H\ge K$,
\begin{equation}\label{eq:eap-Ninit-adv}
        \widetilde\Delta_i N_i^{\rm init}
        \le O\!\left(\sqrt{KH}\right).
\end{equation}
\end{lemma}

\begin{proof}
In the stochastic case, Lemma~\ref{lem:elim-calibration} gives
$7\Delta_i/16<\widetilde\Delta_i\le\Delta_i/2$.  Moreover,
\begin{equation}\label{eq:Mi-upper-explicit}
        M_i
        \le1+C_M\left(
        \frac1{b\widetilde\Delta_i^2}
        +\frac{\Lambda_i}{b\eps_S\widetilde\Delta_i}
        +\frac1{\widetilde\Delta_i}
        \right).
\end{equation}
The calibration also gives
\[
        \Lambda_i=1+\log\frac{512}{\widetilde\Delta_i}
        \le1+\log\frac{8192}{7\Delta_i}
        =O(1+\log(1/\Delta_i)).
\]
Using $\eps_S=\eps_0/2$ and $b\le3/\eps_0$,
\begin{align*}
        b\Delta_i(M_i+1)
        &\le O(b\Delta_i)
        +C_M\left(
        \frac{\Delta_i}{\widetilde\Delta_i^2}
        +\frac{\Lambda_i\Delta_i}{\eps_S\widetilde\Delta_i}
        +\frac{b\Delta_i}{\widetilde\Delta_i}
        \right)\\
        &\le O\!\left(
        \frac1{\Delta_i}
        +\frac{1+\log(1/\Delta_i)}{\eps_0}
        \right).
\end{align*}
This proves (\ref{eq:eap-Ninit-sto}).

Write $\delta=\widetilde\Delta_i$ and
\begin{align*}
        M_i^{(0)}&=C_M\left(
        \frac1{b\delta^2}
        +\frac{\Lambda_i}{b\eps_S\delta}\right),\\
        M_i^{(1)}&=\frac{C_M}{\delta}+1,
        \qquad M_i\le M_i^{(0)}+M_i^{(1)}.
\end{align*}
At an actual elimination, the eliminating stage completed, so $q_{m_i}\le H$.  (\ref{eq:quota}) gives
\[
        d_{m_i}^2\ge\frac{288L_H}{bH}\ge\frac{288L_H}{T}.
\]
Since $\delta>d_{m_i}$, it follows that $\Lambda_i=O(\log T)=O(L_H)$.  Comparing the two terms in (\ref{eq:quota}) with those in $M_i^{(0)}$ therefore gives an absolute constant $c_0>0$ such that
\begin{equation}\label{eq:ni-lower-M0}
        n_i^{\rm elim}\ge q_{m_i}\ge c_0M_i^{(0)}.
\end{equation}
Furthermore, $b\eps_S\ge1$ and
$\sup_{0<\delta\le1}\delta[1+\log(512/\delta)]<8$, so
\begin{equation}\label{eq:Delta-M0-scale-explicit}
        \delta^2M_i^{(0)}
        =C_M\left(\frac1b+
        \frac{\delta\Lambda_i}{b\eps_S}\right)=O(1),
        \qquad
        \delta\sqrt{M_i^{(0)}}=O(1).
\end{equation}
The initialization satisfies
\begin{equation}\label{eq:pinit-two-lower-bounds}
        p_i^{\rm init}\ge \frac12\sqrt{\frac{n_i^{\rm elim}}{KH}},
        \qquad
        p_i^{\rm init}\ge \frac1{4K}.
\end{equation}
Using $N_i^{\rm init}\le1+M_i/p_i^{\rm init}$ and (\ref{eq:ni-lower-M0}),
\begin{align*}
        \delta N_i^{\rm init}
        &\le1+
        2\delta M_i^{(0)}\sqrt{\frac{KH}{n_i^{\rm elim}}}
        +4K\delta M_i^{(1)}\\
        &\le1+
        \frac{2}{\sqrt{c_0}}\delta\sqrt{M_i^{(0)}}\sqrt{KH}
        +O(K)\\
        &=O(\sqrt{KH}),
\end{align*}
where (\ref{eq:Delta-M0-scale-explicit}) and $H\ge K$ were used.  If $H<K$, the total batch-level regret is at most $H\le\sqrt{KH}$, so this scale lemma is unnecessary.  This proves (\ref{eq:eap-Ninit-adv}).
\end{proof}

\section{Proofs of Theorem \ref{main:regret}}\label{sec:regret-proofs}

\subsection{Stochastic regret}

\begin{theorem}[Stochastic regret]\label{thm:sto}
For every stochastic instance with a unique optimal arm,
\begin{equation}\label{eq:sto-sum-form}
        R_T^{\rm sto}(\Alg,\nu)
        \le
        O\!\left(
        L_H\sum_{i:\Delta_i>0}
        \left[
        \frac1{\Delta_i}
        +\frac{1+\log(1/\Delta_i)}{\eps_0}
        \right]
        \right).
\end{equation}
In particular,
\begin{equation}\label{eq:sto-min-form}
        R_T^{\rm sto}(\Alg,\nu)
        \le O\!\left(
        L_H\sum_{i:\Delta_i>0}
        \frac{1+\log(1/\Delta_i)}
        {\min\{\Delta_i,\eps_0\}}
        \right).
\end{equation}
\end{theorem}

\begin{proof}
Let $\kappa_{\rm sw}$ be the switch-declaration batch in (\ref{eq:switch-declaration-time}).  For every suboptimal arm $i$, decompose its round-wise pull count as
\begin{equation}\label{eq:stochastic-count-decomposition}
        N_i^{\rm pull}(T)=N_i^{\rm act}+N_i^{\rm audit}+N_i^{\rm adv}+N_i^{\rm rem},
\end{equation}
where $N_i^{\rm act}$ and $N_i^{\rm audit}$ count original-round pulls contained in complete pre-switch batches in which $i$ is respectively active or eliminated, $N_i^{\rm adv}$ counts pulls in complete adversarial mode batches, and $N_i^{\rm rem}$ counts pulls in the final incomplete batch.

On $\mathcal G_{\rm safe}^{\rm sto}$, Theorem~\ref{thm:stochastic-safety} gives $\kappa_{\rm sw}=H+1$, and therefore
\begin{equation}\label{eq:no-fallback-count-on-safe}
        N_i^{\rm adv}=0.
\end{equation}
We next bound the first two terms of (\ref{eq:stochastic-count-decomposition}) on this event.

For the active part, an arm with no active pull has zero contribution and needs no bound. Otherwise, define $\bar m_i$ to be the largest active-stage index in which arm $i$ is pulled before the horizon. Lemma~\ref{lem:elim-calibration} shows that a completed stage with $d_m\le\Delta_i/4$ would eliminate $i$, hence
\[
        d_{\bar m_i-1}>\Delta_i/4,
        \qquad d_{\bar m_i}>\Delta_i/8.
\]
Therefore every stage in which $i$ is active and pulled satisfies $d_m>\Delta_i/8$, and
\[
        \bar m_i+1=O\!\left(\log\frac1{\Delta_i}\right).
\]
On the safety event, the optimal arm is always active, so every stage in which a suboptimal arm is pulled has at least two active arms. The prefix form of Lemma~\ref{lem:count-consequences} therefore applies also to its final unfinished stage, and gives at most $4q_m+30L_H$ batches allocated to it in every such stage.  Hence
\begin{align}
N_i^{\rm act}
&\le b\sum_{m=0}^{\bar m_i}(4q_m+30L_H)\nonumber\\
&\le O\!\left(
L_H\left[\Delta_i^{-2}+\eps_S^{-1}\Delta_i^{-1}\right]
\right).
\label{eq:active-count-sto-safe}
\end{align}

Consequently,
\begin{equation}\label{eq:active-regret-sto-safe}
        \Delta_iN_i^{\rm act}
        \le O\!\left(
        L_H\left[\Delta_i^{-1}+\eps_0^{-1}\right]
        \right).
\end{equation}

For the audit part, EAP fires may occur on the stochastic safety event, but every counter remains below $E_0$.  Lemma~\ref{lem:count-consequences} gives at most $P_H=O(L_H)$ activated phases for arm $i$.  Every phase $(i,\ell)$ satisfies
\[
        U_{i,\ell}\le5(M_i+1).
\]
Thus
\begin{align}
        \Delta_iN_i^{\rm audit}
        &\le5b\Delta_iP_H(M_i+1)\nonumber\\
        &\le O\!\left(
        L_H\left[
        \frac1{\Delta_i}
        +\frac{1+\log(1/\Delta_i)}{\eps_0}
        \right]
        \right),
\label{eq:audit-regret-sto-safe}
\end{align}
where Lemma~\ref{lem:eap-initial-scale} controls $b\Delta_i(M_i+1)$.

The final incomplete original-round batch contributes at most $b$ total pseudo-regret. This term is absorbed by the sum in~(\ref{eq:sto-sum-form}), since each suboptimal-arm summand is at least $L_H/\eps_0$ and $b\le3/\eps_0$. Indeed, uniqueness of the optimal arm and $K\ge2$ ensure at least one suboptimal arm, and for every such arm, since $0<\Delta_i\le1$,
\[
        \frac1{\min\{\Delta_i,\eps_0\}}\ge1,
        \qquad
        \frac1{\min\{\Delta_i,\eps_0\}}\ge\frac1{\eps_0}.
\]
Therefore
\[
        b=\left\lceil\frac2{\eps_0}\right\rceil
        \le1+\frac2{\eps_0}
        \le\frac3{\min\{\Delta_i,\eps_0\}}.
\]
Combining (\ref{eq:no-fallback-count-on-safe}), (\ref{eq:active-regret-sto-safe}), and (\ref{eq:audit-regret-sto-safe}),
\begin{equation}\label{eq:sto-regret-on-safe}
\sum_{i:\Delta_i>0}\Delta_iN_i^{\rm pull}(T)
\le
O\!\left(
L_H\sum_{i:\Delta_i>0}
\left[
\frac1{\Delta_i}
+\frac{1+\log(1/\Delta_i)}{\eps_0}
\right]
\right)
\quad\text{on }\mathcal G_{\rm safe}^{\rm sto}.
\end{equation}
On the complement of the safety event, total pseudo-regret is at most $T$.  Theorem~\ref{thm:stochastic-safety} gives
$\Pr_\nu((\mathcal G_{\rm safe}^{\rm sto})^c)\le\beta$.  Thus (\ref{eq:sto-sum-form}) follows after taking expectations in (\ref{eq:sto-regret-on-safe}).  Finally,
\[
        \frac1x+\frac{1+\log(1/x)}y
        \le\frac{2[1+\log(2/x)]}{\min\{x,y\}},
        \qquad 0<x,y\le1,
\]
with $(x,y)=(\Delta_i,\eps_0)$ proves (\ref{eq:sto-min-form}).
\end{proof}

\subsection{Adversarial regret}

\begin{lemma}\label{lem:batch}
Let $R_H^{\rm batch}$ be the expected batch-level regret on the induced losses $g_{r,i}$.  Then
\[
        R_T(\Alg;L)\le bR_H^{\rm batch}+b .
\]
\end{lemma}

\begin{proof}
For any fixed comparator $i$ and complete batch $B_r$,
\[
\sum_{t\in B_r}(\ell_{t,J_r}-\ell_{t,i})
=b(g_{r,J_r}-g_{r,i}).
\]
Summing over complete batches gives equality on the first $bH$ rounds.  The remaining $T-bH<b$ rounds contribute at most $b$.
\end{proof}

\begin{lemma}[Post-switch regret guarantee]\label{lem:htinf}
Condition on any history $\mathscr F_{\tau_{\rm fb}-1}$ immediately before \textsc{PrivateConversion} starts.  If the remaining complete suffix contains $h$ batches, then for every fixed comparator arm $i\in[K]$,
\begin{equation}\label{eq:htinf-suffix-fixed-comparator}
\mathbb E_L\!\left[
\sum_{s=1}^{h}
\bigl(g_{\tau_{\rm fb}+s-1,J_s}-g_{\tau_{\rm fb}+s-1,i}\bigr)
\middle|\mathscr F_{\tau_{\rm fb}-1}
\right]
\le208\sqrt{Kh}+2.
\end{equation}
The bound is understood as zero when $h=0$.
\end{lemma}

\begin{proof}
Fix the stated history.  Because the adversary is oblivious, the remaining loss vectors are then a deterministic suffix, and \textsc{PrivateConversion} uses fresh randomness.  If $h=0$ there is nothing to prove.  Suppose $h\ge1$ and set
\[
        n=bh.
\]
\textsc{PrivateConversion} in the adversarial mode of $\Alg$ is exactly Algorithm~1 of \citet{asi2025} with privacy parameter $\eta=\eps_A$, batch length
\[
        \tau=b=\left\lceil\frac1{\eps_A}\right\rceil,
\]
and base learner $\HTINF(2,\sqrt6)$.  Moreover, $\eps_A\le1$ and
\[
        n=bh\ge b\ge\frac1{\eps_A},
\]
so $\eps_A\in[1/n,1]$ and Corollary~\ref{cor:asi-htinf} applies conditionally.  Its regret against the best fixed suffix arm is at most
\begin{equation}\label{eq:asi-suffix-original}
        208\sqrt{\frac{Kbh}{\eps_A}}+\frac2{\eps_A}.
\end{equation}
For any fixed arm $i$, regret against arm $i$ is no larger than regret against the best fixed suffix arm.  Since every complete adversarial mode batch repeats one action for $b$ rounds,
\[
\sum_{t\in B_{\tau_{\rm fb}+s-1}}
(\ell_{t,J_s}-\ell_{t,i})
=b\bigl(g_{\tau_{\rm fb}+s-1,J_s}-g_{\tau_{\rm fb}+s-1,i}\bigr).
\]
Dividing (\ref{eq:asi-suffix-original}) by $b$ and using $b\eps_A\ge1$ gives
\[
\begin{aligned}
\mathbb E_L\!\left[
\sum_{s=1}^{h}
(g_{\tau_{\rm fb}+s-1,J_s}-g_{\tau_{\rm fb}+s-1,i})
\middle|\mathscr F_{\tau_{\rm fb}-1}
\right]
&\le208\sqrt{\frac{Kh}{b\eps_A}}+\frac2{b\eps_A}\\
&\le208\sqrt{Kh}+2.
\end{aligned}
\]
This proves (\ref{eq:htinf-suffix-fixed-comparator}). 
\end{proof}

\begin{definition}[Pre-switch regret decomposition]\label{def:pre-switch-components}
Let $h$ be a pre-switch batch and let $i$ be a comparator.  If $i$ is never eliminated by time $h$, set $\tau_i=h+1$.  If it is eliminated, let $\tau_i$ be the elimination batch and let $\widetilde v_i$ be its frozen benchmark.  Define
\begin{align}
        R_{\rm learn}(h)&=G_h-hu_h,\label{eq:Rlearn-def}\\
        R_{\rm act}(h,i)&=
        \begin{cases}
        h u_h-\sum_{r\le h}g_{r,i}, & \tau_i>h,\\[1mm]
        \tau_i u_{\tau_i}-\sum_{r\le \tau_i}g_{r,i}, & \tau_i\le h,
        \end{cases}\label{eq:Ract-def}\\
        R_{\rm eap}(h,i)&=
        \1\{\tau_i\le h\}\sum_{r=\tau_i+1}^{h}(\widetilde v_i-g_{r,i}).\label{eq:Reap-def}
\end{align}
\end{definition}

\begin{lemma}\label{lem:pre-switch}
For every fixed oblivious batch-average loss table $L$ and every comparator arm $i$,
\begin{equation}\label{eq:pre-switch-bound}
        \mathbb E_L\left[
        \1_{\mathcal G^{\rm adv}}
        \sum_{r<\tau_{\rm fb}}(g_{r,J_r}-g_{r,i})
        \right]
        \le
        O\!\left(L_H^2\sqrt{KH}\right)+1.
\end{equation}
\end{lemma}

\begin{proof}
Let
\[
        h_{\rm cert}=\min\{\kappa_{\rm sw}-1,H\},
        \qquad
        \chi_{\rm trig}=\1\{\kappa_{\rm sw}\le H\}.
\]
All BSC calls through $h_{\rm cert}$ have returned \textsf{pass}.  If a switch is declared, batch $\kappa_{\rm sw}$ is the switch-triggering batch and no passed certificate is asserted there.  Hence, pathwise,
\begin{equation}\label{eq:trigger-batch-split}
\sum_{r<\tau_{\rm fb}}(g_{r,J_r}-g_{r,i})
=
\sum_{r=1}^{h_{\rm cert}}(g_{r,J_r}-g_{r,i})
+
\chi_{\rm trig}(g_{\kappa_{\rm sw},J_{\kappa_{\rm sw}}}-g_{\kappa_{\rm sw},i}),
\end{equation}
and the last term is at most one because all batch-average losses lie in $[0,1]$.

If $h_{\rm cert}=0$, only this trigger charge remains.  Assume $h_{\rm cert}\ge1$.  On $\mathcal G^{\rm adv}$, Lemma~\ref{lem:bsc-lift} applied at the last passed batch $h_{\rm cert}$ gives
\begin{equation}\label{eq:Rlearn-bound-new}
        G_{h_{\rm cert}}-h_{\rm cert}u_{h_{\rm cert}}
        \le \mathfrak B_H+2\Lambda_{\rm noise}(h_{\rm cert}).
\end{equation}
We now bound the comparator part
\[
        h_{\rm cert}u_{h_{\rm cert}}
        -\sum_{r=1}^{h_{\rm cert}}g_{r,i}.
\]

If arm $i$ is active at $h_{\rm cert}$, then the active-comparator certificate passed at that batch and
\begin{equation}\label{eq:active-comparator-at-last-pass}
        h_{\rm cert}u_{h_{\rm cert}}
        -\sum_{r=1}^{h_{\rm cert}}g_{r,i}
        \le6h_{\rm cert}w_A(h_{\rm cert}).
\end{equation}

Suppose instead that $i$ was eliminated at batch $\tau_i\le h_{\rm cert}$. The last batch at which $i$ was certainly active and the BSC certificate passed is $\tau_i-1$.  Since $(u_r)$ is non-increasing and $u_r,g_{r,i}\in[0,1]$, for $\tau_i\ge2$,
\begin{align}
\tau_i u_{\tau_i}-\sum_{r=1}^{\tau_i}g_{r,i}
&=(\tau_i-1)u_{\tau_i}-\sum_{r<\tau_i}g_{r,i}
  +(u_{\tau_i}-g_{\tau_i,i})\nonumber\\
&\le(\tau_i-1)u_{\tau_i-1}-\sum_{r<\tau_i}g_{r,i}+1\nonumber\\
&\le6(\tau_i-1)w_A(\tau_i-1)+1.
\label{eq:elimination-batch-certificate-fix}
\end{align}
For $\tau_i=1$, the left side is at most one, so the same conclusion holds with the first term omitted.

By definition, $\widetilde v_i=u_{\tau_i}$.  Monotonicity gives $u_{h_{\rm cert}}\le\widetilde v_i$, and therefore
\begin{align}
 h_{\rm cert}u_{h_{\rm cert}}-\sum_{r=1}^{h_{\rm cert}}g_{r,i}
&\le
 \tau_i u_{\tau_i}-\sum_{r=1}^{\tau_i}g_{r,i}
 +\sum_{r=\tau_i+1}^{h_{\rm cert}}(\widetilde v_i-g_{r,i}).
\label{eq:act-eap-decomp-new}
\end{align}
The actual EAP phase intervals cover every batch in
$\{\tau_i+1,\ldots,h_{\rm cert}\}$.  On a switching path, the last terminal phase may additionally contain the switch-triggering batch $\kappa_{\rm sw}=h_{\rm cert}+1$.  Since each summand belongs to $[-1,1]$,
\begin{equation}\label{eq:eap-prefix-vs-full-phases}
\sum_{r=\tau_i+1}^{h_{\rm cert}}
(\widetilde v_i-g_{r,i})
\le
\sum_{\ell=1}^{C_i}R_\ell+1.
\end{equation}
Lemmas~\ref{lem:eap-margin}, \ref{lem:private-eap-phase}, \ref{lem:eap-telescope}, and \ref{lem:eap-initial-scale} therefore imply
\[
        \mathbb E_L\!\left[
        \sum_{r=\tau_i+1}^{h_{\rm cert}}
        (\widetilde v_i-g_{r,i})
        \right]
        \le O\!\left(L_H\sqrt{KH}\right)+1.
\]
The sum is bounded below by $-H$, so
\[
\mathbb E_L\!\left[
\1_{\mathcal G^{\rm adv}}
\sum_{r=\tau_i+1}^{h_{\rm cert}}
(\widetilde v_i-g_{r,i})
\right]
\le O\!\left(L_H\sqrt{KH}\right)+1
+H\Pr_L((\mathcal G^{\rm adv})^c).
\]

Combining (\ref{eq:trigger-batch-split})--(\ref{eq:act-eap-decomp-new}), using
\[
        \mathfrak B_H=O(L_H^2\sqrt{KH}),
        \qquad
        \Lambda_{\rm noise}(H)+Hw_A(H)
        =O(L_H\sqrt{KH})
\]
when $H\ge K$ and the trivial bound $H\le\sqrt{KH}$ when $H<K$, proves (\ref{eq:pre-switch-bound}).  The failure-probability terms are absorbed because Lemma~\ref{lem:good-events} gives probability at most $\beta/2$ and the algorithm fixes $\beta=T^{-1}$.
\end{proof}

\begin{theorem}[Adversarial regret]\label{thm:adv}
For every oblivious loss table $L$, let $\eps_0=\min\{\eps,1\}$.  Then
\[
        R_T(\Alg;L)
        \le
        O\!\left(
        L_H^2\sqrt{\frac{KT}{\eps_0}}
        +\frac1{\eps_0}
        \right).
\]
Consequently the same upper bound holds for $R_T^{\rm adv}(\Alg)$.  In the usual privacy regime $0<\eps\le1$, this is
$O(L_H^2\sqrt{KT/\eps}+1/\eps)$.
\end{theorem}

\begin{proof}
Let $i^\star\in\arg\min_{i\in[K]}\sum_{t=1}^T\ell_{t,i}$.  The stochastic mode period consists of batches $r<\tau_{\rm fb}$, and the adversarial mode consists of batches $r\ge\tau_{\rm fb}$.  Thus
\begin{align}
R_H^{\rm batch}
={}&\mathbb E\!\left[
\sum_{r<\tau_{\rm fb}}(g_{r,J_r}-g_{r,i^\star})
\right]
+
\mathbb E\!\left[
\sum_{r=\tau_{\rm fb}}^H(g_{r,J_r}-g_{r,i^\star})
\right].
\label{eq:adv-two-part-decomp}
\end{align}

For the first term, split according to the good event $\mathcal G^{\rm adv}$:
\begin{align}
&\mathbb E\!\left[
\sum_{r<\tau_{\rm fb}}(g_{r,J_r}-g_{r,i^\star})
\right]\nonumber\\
&\quad=
\mathbb E\!\left[
\1_{\mathcal G^{\rm adv}}
\sum_{r<\tau_{\rm fb}}(g_{r,J_r}-g_{r,i^\star})
\right]
+
\mathbb E\!\left[
\1_{(\mathcal G^{\rm adv})^c}
\sum_{r<\tau_{\rm fb}}(g_{r,J_r}-g_{r,i^\star})
\right]\nonumber\\
&\quad\le
O\!\left(L_H^2\sqrt{KH}\right)+1
+H\Pr_L((\mathcal G^{\rm adv})^c)\nonumber\\
&\quad\le O\!\left(L_H^2\sqrt{KH}\right)+1,
\label{eq:adv-pre-unconditional}
\end{align}
where Lemma~\ref{lem:pre-switch} controls the good-event term, the stochastic mode batch regret is trivially at most $H$ on every path, and Lemma~\ref{lem:good-events} gives $\Pr_L((\mathcal G^{\rm adv})^c)\le\beta/2$.

 Conditional on the history $\mathscr F_{\tau_{\rm fb}-1}$, its random length
\[
        h=H-\tau_{\rm fb}+1
\]
is known, and $i^\star$ is a fixed comparator determined by the oblivious loss table.  Lemma~\ref{lem:htinf} gives
\[
\mathbb E_L\!\left[
\sum_{r=\tau_{\rm fb}}^H(g_{r,J_r}-g_{r,i^\star})
\middle|\mathscr F_{\tau_{\rm fb}-1}
\right]
\le208\sqrt{Kh}+2.
\]
Taking expectation and using $h\le H$ yields
\begin{equation}\label{eq:adv-suffix-unconditional}
\mathbb E_L\!\left[
\sum_{r=\tau_{\rm fb}}^H(g_{r,J_r}-g_{r,i^\star})
\right]
\le208\sqrt{KH}+2.
\end{equation}

Combining (\ref{eq:adv-two-part-decomp}), (\ref{eq:adv-pre-unconditional}), and (\ref{eq:adv-suffix-unconditional}),
\[
        R_H^{\rm batch}
        \le O\!\left(L_H^2\sqrt{KH}\right)+1.
\]
Lemma~\ref{lem:batch} gives
\[
        R_T(\Alg;L)
        \le bR_H^{\rm batch}+b
        \le O\!\left(L_H^2b\sqrt{KH}+b\right).
\]
Since $H\le T/b$ and
\[
        b=\left\lceil\frac2{\eps_0}\right\rceil
        \le1+\frac2{\eps_0}
        \le\frac3{\eps_0},
\]
we have
\[
        b\sqrt{KH}\le\sqrt{bKT}
        \le\sqrt{\frac{3KT}{\eps_0}},
        \qquad b\le\frac3{\eps_0}.
\]
This proves the theorem. 
\end{proof}

\section{Stochastic regret of \textsc{PrivateConversion}} \label{apx:storeg}

In this section, we show that \textsc{PrivateConversion} attains a logarithmic stochastic regret and discuss that it does not undermine the value of our algorithm.

\begin{lemma}\label{lem:storeg}
For $1/T\le\epsilon\le1$, \textsc{PrivateConversion} initialized with \textsc{HTINF} satisfies the stochastic pseudo-regret bound

\[R_T^{\mathrm{sto}}=O\left(\frac{\log T}{\epsilon}\sum_{i\neq i^\star}\frac{1}{\Delta_i}+\frac{1}{\epsilon}\right).\]

\end{lemma}

\begin{proof}
Set $b=\lceil1/\epsilon\rceil$ and $H=\lfloor T/b\rfloor$. For each complete batch $B_r$, define
\[Y_{r,i}=\bar\ell_{r,i}+Z_{r,i},\qquad \bar\ell_{r,i}=\frac1b\sum_{t\in B_r}\ell_{t,i},\qquad Z_{r,i}\sim\operatorname{Lap}(\frac{1}{b\epsilon}).\]
Since the noise has mean zero, its arm means and gaps are preserved:
\[\mathbb E[Y_{r,i}]=\mu_i,\qquad \mathbb E[Y_{r,i}]-\mathbb E[Y_{r,i^\star}]=\Delta_i.\]
Let $\lambda=\frac{1}{b\epsilon}\le1$. The second moments satisfy
\[\mathbb E[Y_{r,i}^2]=\mathbb E[\bar\ell_{r,i}^2]+2\lambda^2\le6.\]
Moreover, conditional on any batch mean $\bar\ell_{r,i}\in[0,1]$, Lemma 19 of \citet{asi2025} gives
\[\mathbb E[(\bar\ell_{r,i}+Z_{r,i})\mathbf{1}\{|\bar\ell_{r,i}+Z_{r,i}|>M\}]\ge0\]
for every $M\ge0$. Averaging over the batch mean establishes truncated non-negativity.
Thus the noisy batch losses satisfy the assumptions of Theorem 4.1 of \citet{huang2022} with the parameters $\alpha=2$ and $\sigma=\sqrt6$. Consequently, application of the theorem yields
\[\widetilde R_H^{\mathrm{sto}}:=\mathbb E\left[\sum_{r=1}^H\Delta_{J_r}\right]=O\left(\log(H+1)\sum_{i\ne i^\star}\frac1{\Delta_i}\right),\]
Each batch-level selection of arm $i$ incurs $b\Delta_i$ original-round pseudo-regret. The incomplete final batch contributes less than $b$. Therefore,
\[R_T^{\mathrm{sto}}\le b\widetilde R_H^{\mathrm{sto}}+b=O\left(\frac{\log T}{\epsilon}\sum_{i\ne i^\star}\frac1{\Delta_i}+\frac1\epsilon\right),\]
using $b\le2/\epsilon$ and $H\le T$.

\end{proof}

From Lemma \ref{lem:storeg}, we could see that \textsc{PrivateConversion} in our experiments indeed has a logarithmic stochastic regret as achieved by $\Alg$ and \textsc{AdaP-UCB}. However, the dependency on the sub-optimality gaps and the privacy parameter takes the scale of $(\frac{1}{\Delta_{i}\epsilon}+\frac{1}{\epsilon^{2}})$. In the case where $\epsilon$ is large, such as $\epsilon=\frac{1}{2}$ or $1$, where we can treat it as a hidden constant, the stochastic bound derived for \textsc{PrivateConversion} reduces to $O(\sum_{i\neq i^{\star}}\frac{\log T}{\Delta_{i}})$, where for $\Alg$, it reduces to $O(\sum_{i\neq i^{\star}}\frac{\log T \log \Delta_{i}^{-1}}{\Delta_{i}})$. The additional dependence on $ \log \Delta_{i}^{-1}$ still persists. Therefore, for larger values of $\epsilon$, \textsc{PrivateConversion} has a performance comparable to \textsc{AdaP-UCB}, and $\Alg$ appears less competitive, as shown by the stochastic experiments of $\epsilon=\{\frac{1}{16}, \frac{1}{2}, 1\}$ plotted in Figure~\ref{fig:experiments-all}. This argument is consistent because when $\epsilon$ becomes small, the performance of \textsc{PrivateConversion} quickly deteriorates and $\Alg$ takes advantage over it, as shown by the stochastic experiments of $\epsilon=\{\frac{1}{512}, \frac{1}{256}, \frac{1}{128}\}$ plotted in Figure~\ref{fig:experiments-all}. This happens as the effect of factor $\frac{1}{\epsilon^{2}}$ outweighs the factor $\log \Delta_{i}^{-1}$ as $\epsilon$ becomes small. Since our algorithm matches the best known stochastic guarantee up to a logarithmic factor of an inverse-gap instead of an inverse-square factor on privacy parameter, it will take advantage in more challenging scenarios such as tasks with strong privacy constraint due to extremely sensitive data. Therefore, $\Alg$ is still theoretically and practically meaningful and not undermined by the stochastic guarantee of this version of \textsc{PrivateConversion}.

\clearpage
\section{Regret at all six privacy levels}\label{app:experiments-all}

\begin{figure}[H]
    \centering
    \includegraphics[width=\linewidth]{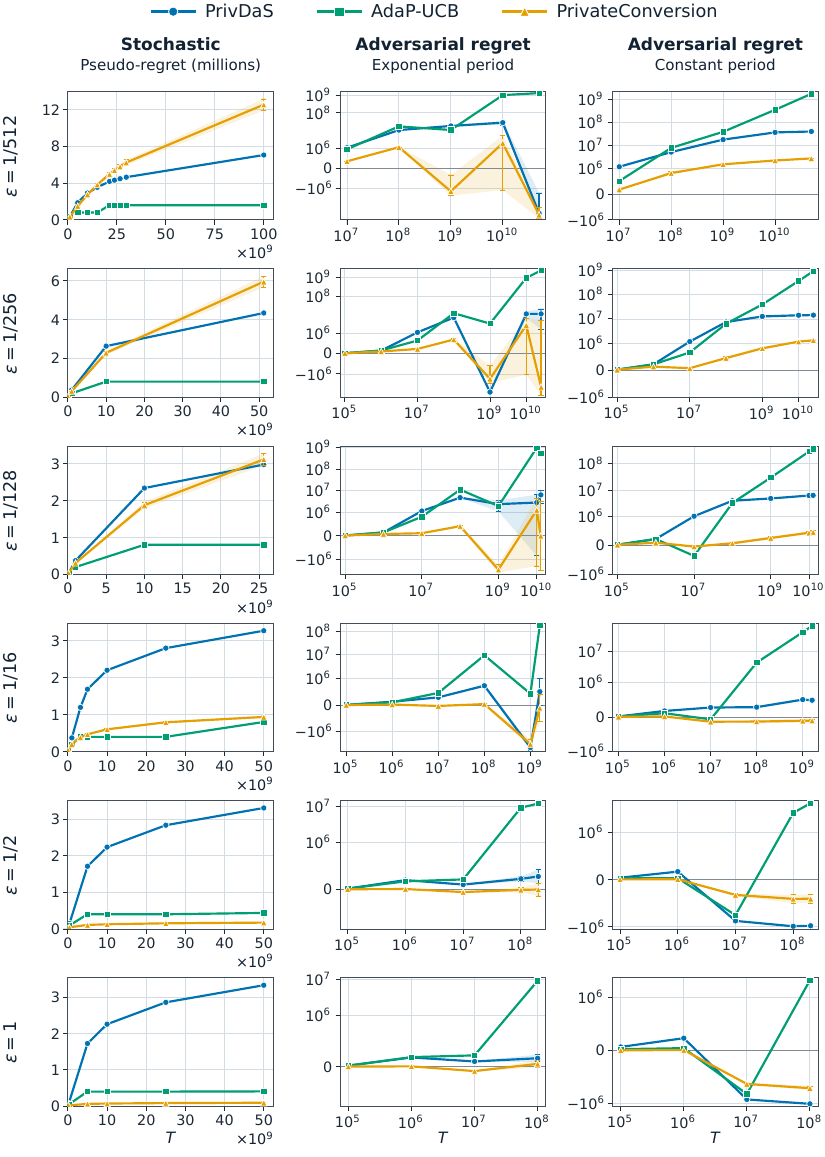}
    \caption{Full results for the experiments in Section~\ref{sec:experiments}. Each point is the mean over 200 independent trials. Shading and error bars indicate $\pm 1$ standard error. The stochastic panels use linear axes. The adversarial panels use a logarithmic horizon axis and a symmetric logarithmic regret axis to show both positive and negative values.}
    \label{fig:experiments-all}
\end{figure}

\section{Future work}\label{sec:future_work}
In this section, we discuss several aspects of interesting future work to be explored further.

\paragraph{Adaptation to intermediate environments.}
Stochastic bandits with adversarial corruptions provide a natural setting
between the two regimes considered in our guarantees. Non-private
best-of-both-worlds analyses can exploit limited corruption to obtain
intermediate regret bounds \citep{zimmert2021}. Our adversarial guarantee
already applies to corrupted loss sequences that remain bounded and
oblivious, but it does not quantify an improvement when the corruption is
small. An interesting future direction is therefore a private regret guarantee that
adapts to the amount of corruption, without requiring this quantity as an
input. A difficulty for the present framework is that a temporary departure
from stochastic behavior can trigger an irreversible switch, after which
the present analysis provides only the adversarial guarantee.
Corruption-tolerant certificates or carefully controlled restarts may
address this issue, provided that their privacy costs and regret are
analyzed under an explicit corruption model and comparator.

\paragraph{Heavy-tailed losses.}
Extending the framework beyond bounded losses is another direction, motivated
by existing work on heavy-tailed best-of-both-worlds bandits
\citep{huang2022,cheng2024}. Under suitable moment assumptions, one could
investigate private robust estimators or clipped aggregates together with
stochasticity certificates that account for estimation error and truncation
bias. This extension requires both statistical and privacy control: a
finite-moment assumption alone does not bound the worst-case sensitivity of
the raw sums used by our Laplace mechanisms. Moreover, unbounded losses
invalidate the deterministic bound of \(T\) on regret over exceptional
events, so that part of the expected-regret analysis would also need to be
replaced. A useful goal is to characterize how the attainable regret depends
jointly on the tail parameters, suboptimality gaps, and privacy level.

\paragraph{More responsive updates and practical calibration.}
The time required to complete an active stage or an auditing phase can be
substantial even when the asymptotic regret guarantees are favorable. This
motivates investigating arm-specific update schedules, adaptive auditing
rules, and tighter finite-sample calibration of the release and detection
mechanisms. For example, allowing an arm's statistics to be updated without
waiting for every active arm to complete a common stage could reduce the
delay before elimination. Such changes require new justification: update
and stopping decisions must respect the privacy analysis, and the resulting
sampling process must preserve both stochastic safety and adversarial
detection guarantees. 

\end{document}